\documentclass[11pt,letterpaper]{article}
\usepackage[margin=1in]{geometry}
\usepackage{amsmath,amssymb,amsthm}
\usepackage[round,authoryear]{natbib}
\usepackage[hidelinks,pdfusetitle]{hyperref}

\newtheorem{theorem}{Theorem}
\newtheorem{lemma}[theorem]{Lemma}
\newtheorem{corollary}[theorem]{Corollary}
\newenvironment{namedproof}[1]{\begin{proof}[#1]}{\end{proof}}
\usepackage{mathtools,booktabs,multirow,tikz,microtype,xurl}
\providecommand{\doi}[1]{\href{https://doi.org/#1}{\mbox{doi: \urlstyle{rm}\nolinkurl{#1}}}}
\usepackage[algo2e,ruled]{algorithm2e}
\newcommand{\papertitle}{Optimal Sample Complexity \mbox{for Streaming Entropy Estimation}}
\hypersetup{pdftitle={\papertitle},
  bookmarksnumbered=true}
\numberwithin{equation}{section}
\counterwithin{theorem}{section}
\newtheorem{paperdefinition}[theorem]{Definition}
\newtheorem{fact}[theorem]{Fact}
\newcommand{\E}{\mathbb E}
\newcommand{\ind}{\mathbf 1}
\newcommand{\Var}{\operatorname{Var}}
\newcommand{\TV}{\operatorname{TV}}
\newcommand{\Bin}{\operatorname{Bin}}
\newcommand{\Ber}{\operatorname{Ber}}
\newcommand{\FI}{\mathcal J}
\newcommand{\paragraphhead}[1]{\par\smallskip\noindent\textbf{#1}\enspace\ignorespaces}

\makeatletter
\newcommand{\resultanchor}{%
  \ifdefined\MakeLinkTarget
    \MakeLinkTarget*{result.\thetheorem}%
  \else
    \hypertarget{result.\thetheorem}{}%
    \edef\@currentHref{result.\thetheorem}%
  \fi}
\makeatother

\title{\papertitle}
\author{%
  Zicheng Lyu\\
  Fudan University\\
  Shanghai, China\\
  \texttt{lyuzicheng@gmail.com}
  \and
  Zengfeng Huang\thanks{Corresponding author.} \\
  Fudan University\\
  Shanghai Innovation Institute\\
  Shanghai, China \\
  \texttt{huangzf@fudan.edu.cn}%
}
\date{}
\begin{document}
\maketitle
\begin{abstract}
We study streaming estimation of Shannon entropy from independent samples on a
known $k$-symbol alphabet. At fixed small error $\varepsilon$, previous estimators
used $O_\varepsilon(k)$ samples and $O(\log(k/\varepsilon))$ bits~\citep{ABIS2019,AMNW2022}.
With $S\ge C_0\log(k/\varepsilon)$ bits of working memory, the optimal sample
complexity for additive error $\varepsilon$ and success probability at least $2/3$ is
\[
 \Theta\!\left(
 \frac{(1+\log k)^2+k/(S+1)}{\varepsilon^2}
 +\frac{k}{\varepsilon[1+\log\min\{S+1,k\}]}
 \right).
\]
Here $k\ge2$, $0<\varepsilon\le1/48$, and the constants are absolute.
At fixed small $\varepsilon$, the sharp rate with logarithmic memory is
$\Theta_\varepsilon(k/\log\log k)$, disproving the linear lower bound
conjectured by \citet{AMNW2022}. Attaining the unrestricted rate
$\Theta_\varepsilon(k/\log k)$~\citep{VV2011,WY2016} requires polynomially many
bits, answering a question of \citet{ABIS2019}.
Our estimator extrapolates from counts of distinct symbols in short prefixes to estimate
the contribution of rare symbols. For the rare-symbol lower bound, we match
moments to make short streams identical in law and bound the information
an $S$-bit state can retain over longer streams.
\end{abstract}

\section{Introduction}\label{sec:introduction}

Estimating the Shannon entropy $H(p)$ of an unknown distribution $p$ from
independent and identically distributed (i.i.d.) samples is a classical
problem~\citep{Basharin1959,Paninski2004,JVHW2015}. On a known alphabet of size $k$,
the optimal sample complexity at fixed small error $\varepsilon$ is
$\Theta_\varepsilon(k/\log k)$ with unrestricted memory~\citep{VV2011,WY2016}.

The sum $H(p)=\sum_{i:p_i>0}p_i\log(1/p_i)$ is an average over $i\sim p$.
A streaming algorithm can estimate $\log(1/p_i)$ from recurrences of a
sampled symbol $i$ and then discard $i$. It repeats the procedure with
newly sampled symbols and averages the results.
With $O(\log(k/\varepsilon))$ bits, \citet{ABIS2019} used this idea to obtain
an $O_\varepsilon(k)$ sample bound. \citet{AMNW2022} improved the dependence
on $\varepsilon$ to $O(k\varepsilon^{-2}\log^4(1/\varepsilon))$ samples
with the same memory. Both bounds are linear in $k$ at fixed error.

\begin{center}
\itshape
What is the optimal sample complexity of streaming entropy estimation\\
on $k$ symbols with additive error $\varepsilon$ and $S$ bits of working memory?
\end{center}

We give matching upper and lower bounds. At fixed small $\varepsilon$,
the optimal sample complexity with logarithmic memory is
$\Theta_\varepsilon(k/\log\log k)$. This disproves the $\Omega(k/\varepsilon^2)$ conjecture of
\citet{AMNW2022} for $O(\log(k/\varepsilon))$ bits.

\subsection{Problem formulation and main result}\label{sec:model}

Let $k\ge2$ and $S\ge0$ be integers, and let $\varepsilon>0$.

\paragraphhead{Entropy estimation.}
Let $\Delta_k$ be the set of distributions on $[k]=\{1,\ldots,k\}$.
The Shannon entropy of $p\in\Delta_k$ is $H(p)=\sum_{i:p_i>0}p_i\log(1/p_i)$.
Given $X_{1:N}\sim p^{\otimes N}$ for unknown $p$, we seek an estimate
$\widehat H$ satisfying
\begin{equation}\label{lower:guarantee}
 \Pr_p\!\left(\bigl|\widehat H-H(p)\bigr|\le\varepsilon\right)
 \ge\tfrac23
 \quad\text{for every }p\in\Delta_k .
\end{equation}
Probability is over samples and algorithmic randomness. Logs are natural, with $0\log0=0$.

\begin{samepage}
\paragraphhead{Streaming algorithms.}
An $S$-bit streaming algorithm reads $X_{1:N}$ once and retains a state
$M_t\in\mathcal M$ with $|\mathcal M|\le2^S$. Its private random tape
$\Xi=(\zeta_0,\ldots,\zeta_N,\zeta_{\mathrm{out}})$ consists of independent
uniform random variables on $[0,1]$, independent of the samples. At a fixed horizon $N$,
\begin{equation}\label{model:updates}
 M_0=f_0(\zeta_0),\quad M_t=f(M_{t-1},X_t,\zeta_t)\quad(t\in[N]),\quad
 \widehat H=f_{\mathrm{out}}(M_N,\zeta_{\mathrm{out}}).
\end{equation}
The same update $f$ is used at every step. Any counters and random bits
retained between samples occupy space in $M_t$. The maps may depend on
$k,\varepsilon,S,N$ and are common to all $p\in\Delta_k$.
\par\end{samepage}

\begin{paperdefinition}[Sample complexity]\phantomsection\label{def:sample-complexity}
For each $N$, let $\widehat H$ range over the outputs of $S$-bit streaming
algorithms on $[k]$ at the fixed horizon $N$.
The sample complexity is
\[
 N^*(k,\varepsilon,S)
 =\inf\!\left\{N\in\mathbb Z_{\ge0} :
   \exists\,\widehat H,\quad
   \inf_{p\in\Delta_k}\Pr_p\!\left(\bigl|\widehat H-H(p)\bigr|\le\varepsilon\right)
   \ge\tfrac23\right\},
\]
with $\inf\varnothing=+\infty$.
\end{paperdefinition}

\paragraphhead{Notation.}
Write $N^*=N^*(k,\varepsilon,S)$, $s=S+1$, $L_k=1+\log k$, and
$L_s=1+\log\min\{s,k\}$. We use $\lesssim$ and $\gtrsim$ for bounds
up to constant factors and $\asymp$ for both directions. Implicit
constants are absolute unless a subscript indicates dependence.

\begin{theorem}[Optimal sample complexity with bounded memory]\resultanchor\label{consequences:frontier}
Let $\varepsilon_0=1/48$. For an absolute constant $C_0>0$,
whenever $0<\varepsilon\le\varepsilon_0$ and $S\ge C_0\log(k/\varepsilon)$,
\begin{equation}\label{consequences:envelope}
 N^*\asymp\frac{L_k^2}{\varepsilon^2}+\frac{k}{s\varepsilon^2}
        +\frac{k}{\varepsilon L_s}.
\end{equation}
The lower bound holds for every $S\ge0$.
\end{theorem}

Suppose $C_0\log(k/\varepsilon)\le S\le k$. At fixed small error,
$N^*\asymp_\varepsilon k/\log S$. For $\varepsilon=k^{-\beta}$ with fixed
$\beta>0$, we have $N^*\asymp k/(s\varepsilon^2)$ for polylogarithmic $S$.
Increasing memory from order $\log k$ to order $\log^2 k$ thus saves at most
a constant factor at fixed error and a factor of order $\log k$ at
polynomially small error (Table~\ref{tab:overview}).

\begin{table}[!ht]
\centering
\small
\setlength{\tabcolsep}{3pt}
\renewcommand{\arraystretch}{1.15}
\begin{tabular*}{\linewidth}{@{\extracolsep{\fill}}llll@{}}
\toprule
Reference & Error $\varepsilon$ & Memory $S$ (bits) & Sample complexity\\
\midrule
\citet{WY2016} & fixed & unrestricted & $\Theta_\varepsilon(k/\log k)$\\
\citet{ABIS2019} & $(0,\varepsilon_0]$ & $O(\log(k/\varepsilon))$
 & $O(k\varepsilon^{-3}\log^2(1/\varepsilon))$\\
\citet{AMNW2022} & $(0,\varepsilon_0]$ & $O(\log(k/\varepsilon))$
 & $O(k\varepsilon^{-2}\log^4(1/\varepsilon))$\\
\midrule
\multirow{3}{*}{This work (Theorem~\ref{consequences:frontier})}
 & $(0,\varepsilon_0]$ & $\ge C_0\log(k/\varepsilon)$
 & $\Theta\!\left(\dfrac{L_k^2+k/s}{\varepsilon^2}+\dfrac{k}{\varepsilon L_s}\right)$\\
\cmidrule(l){2-4}
 & fixed & $\lceil C_0\log(k/\varepsilon)\rceil$
 & $\Theta_\varepsilon(k/\log\log k)$\\
 & $k^{-\beta}$ & $\lceil C_0\log(k/\varepsilon)\rceil$ & $\Theta_\beta(k/(\varepsilon^2\log k))$\\
\bottomrule
\end{tabular*}
\caption{Sample complexity of entropy estimation. The last two rows give the rates with logarithmic
memory as $k\to\infty$ for fixed $\varepsilon\in(0,\varepsilon_0]$ and fixed $\beta>0$, respectively.}\label{tab:overview}
\end{table}

\subsection{Technique overview}\label{sec:technique-overview}

Let $D_t$ count the distinct symbols in the first $t$ samples and write
$d_t=\E_p D_t$. A discovery occurs when a symbol first appears.
Conditional on $X_{t+1}$, the probability of a discovery at time $t+1$
is $(1-V)^t$, where $V=p_{X_{t+1}}$. Expanding $-\log V$ gives
\[
 d_{t+1}-d_t=\E[(1-V)^t],\qquad
 H(p)=\E[-\log V]=\sum_{t\ge1}\frac{d_{t+1}-d_t}{t}.
\]

\subsubsection*{Upper bound}
\paragraphhead{Extrapolating from short prefixes.}
Equivalently, $H(p)=-1+\sum_{t\ge2}d_t/[t(t-1)]$~\citep{Zhang2012,CWJ2013}.
Call the sum through $B$ the base sum. Dropping the tail requires
$B=\Omega(k/\varepsilon)$ for uniform bias at most $\varepsilon$.

The same probabilities govern discoveries before and after $B$.
Partition prefix lengths into intervals of width $B/J$. If one interval
misses a symbol with probability $y$, the first $m$ intervals contain it
with probability $1-y^m$. Moving the tail weights to the right endpoints
gives a first approximation in terms of these functions for $m>J$.
The first $J$ functions span all polynomials of degree at most $J$
vanishing at $1$. We can therefore estimate a polynomial approximation
of the weighted tail from the first $J$ endpoints. Chebyshev
approximation~\citep{WBS2014} gives total bias $O(k/(BJ))$.

\paragraphhead{Choosing the extrapolation degree.}
Taking $B\asymp k/(\varepsilon J)$ saves a factor of $J$ in block length.
The signed correction can amplify noise. Its weights have absolute sum
at most $6^J/B$. With up to $r$ hash tables, we can estimate each count
with standard deviation $O(k/\sqrt r)$.
Even for correlated counts, the correction therefore has standard deviation
$O(k6^J/(B\sqrt r))=O(\varepsilon J6^J/\sqrt r)$.
Thus $J6^J\lesssim\sqrt r$ permits $J\asymp L_s$ for $r\asymp\min\{s,k\}$.
Sharing samples among prefixes of comparable length limits the cost of
the correction to $O(B)$ samples. The base sum determines how many
additional blocks each scale needs.

\subsubsection*{Lower bounds}
\paragraphhead{Total tail mass.}
Give one symbol mass $1-t$ and let $q$ be the conditional law on the tail.
Then $H(p)=h_2(t)+tH(q)$, where $h_2$ is binary entropy. At fixed $q$,
the number of tail samples is sufficient for $t$. A uniform tail
on $k-1$ symbols~\citep{WY2016} amplifies fluctuations of order $1/\sqrt N$
near $t=1/4$ into entropy uncertainty of order $L_k/\sqrt N$, even with
unrestricted memory.

\paragraphhead{Rare symbols with matching moments.}
At fixed $t$, the number of tail samples reveals nothing about $q$.
For large $k$, draw $k-2$ independent weights with law $\mu$ and mean one.
Given the weights, each tail sample reports the first hit in a fresh row
of independent trials, one per column, or $0$ if all miss. Reaching a
column is independent of its weight $w$, and the hit probability there
is proportional to $w$. Thus, averaging over weights and conditioning on
a nonzero report $i$, the reported weight has the size-biased law
$w\,\mu(dw)$. The term $-\log w$ in $\log(1/q_i)$ then has mean
$-\E[W\log W]$ for $W\sim\mu$.

Following \citet{WY2016}, we match $h+1$ moments of $W$ while separating
$\E[W\log W]$ by a constant. The typical entropies $H(q)$ then differ by a
constant, yet any $h+1$ specified reports agree jointly in law. The probability
of each hit pattern on these rows is a polynomial of degree at most $h+1$
in each weight.
If the laws differ only on $[0,A]$, matching moments cancels any
degree-$h$ approximation to $w\log w$. Its best uniform error is $O(A/h^2)$,
so a constant gap requires $A\gtrsim h^2$. We attain this order with
maximum hit probability $\pi_*\asymp h^2/k$. For $m$ tail samples,
each column has at most $m\pi_*$ expected hits. Its two laws remain
exponentially close in $h$ for $m\pi_*\le ch$ with $c>0$ sufficiently small.
This allows $m\asymp h/\pi_*\asymp k/h$ tail samples.

Evidence accumulates only through dependence between new hits and
the stored history. We reveal the indices and data of columns drawn
from a common component. The remaining rows are independent under prior~0.
Under prior~1, the mutual information between the state and the next row
bounds the increase in Kullback--Leibler (KL) divergence between state laws.
All columns share one $S$-bit state. The resulting KL bound decays
exponentially in $h$ and grows at most linearly in $\min\{S,k\}$,
so $h\asymp L_s$ suffices.
Giving the tail mass $t\asymp\varepsilon$ scales the gap by $t$ and leaves
only $Nt$ tail samples in expectation. Thus $N\gtrsim k/(\varepsilon L_s)$.

\paragraphhead{Within-pair correlations.}
Split each of $d\asymp k$ equally likely pairs in proportions $(1\pm a)/2$,
with independent random orientations $Z_i$~\citep{Paninski2008,DGKR2019}.
Let $I_u$ and $B_u\in\{-1,1\}$ be the pair index and side of sample $u$.
Averaging over the orientations makes each side fair, but for $u\ne v$,
$\E_a[B_uB_v\mid I_u,I_v]=a^2\ind_{\{I_u=I_v\}}$.
The algorithm forms its state $M$ before it knows the next pair index.
For any fixed random tape, independence gives
$\sum_i\mathsf I(Z_i;M)\le H(M)\le S\log2$.
On average, this gives at most $(S\log2)/d$ nats ($S/d$ bits) about the
orientation of the next pair.

To bound the Fisher information in the final state, we give the decoder
the indices and orientations after the pass. We construct orthogonal
substitutes for the score terms and project their sum only once.
Each block of at most $d$ samples contributes $O(S)$ information.
When $\varepsilon<L_s/s$, the rare-symbol bound forces $N\gtrsim k$,
so $O(S\lceil N/d\rceil)=O(SN/k)$. Resolving an order-$\varepsilon$
shift near $a=1/2$ then requires $N\gtrsim k/(s\varepsilon^2)$.

\section{Related work}\label{sec:related-work}

\paragraphhead{Entropy estimation in streams.}
\citet{ABIS2019} count recurrences of a sampled symbol, and \citet{AMNW2022}
measure waiting times. We count distinct symbols at several prefix lengths.
With time-invariant updates, \citet{BOS2025} show that asymptotic estimation
at fixed small error requires $\Omega(k)$ states. We require accuracy
at a prescribed finite horizon. For empirical entropy,
\citet{CCM2010} give an insertion-only streaming algorithm, and
\citet{HNO2008} extrapolate in the order of Tsallis entropy to handle deletions.
\citet{CLM2010} relate empirical estimates to threshold tests for population entropy.
\citet{CMVW2016} study the sample--memory tradeoff for collision probability on stochastic streams.

\paragraphhead{Discovery probabilities and extrapolation.}
With unrestricted memory, sublinear samples suffice for consistency~\citep{Paninski2004}.
The frequency profile suffices for the optimal fixed-error rate~\citep{VV2011}.
Polynomial estimators approximate individual entropy contributions~\citep{JVHW2015,WY2016}.
Conditional on the profile, the mean prefix count is linear in its
entries~\citep[Eq.~(13)]{Hurlbert1971}. We apply the discovery identity
of \citet{Zhang2012} directly to prefix counts. Earlier estimators predict the tail from
singletons and doubletons~\citep{CWJ2013} or fit the decay of the weighted
discovery probabilities $(d_{t+1}-d_t)/t$~\citep{ZG2013}. In unseen-species prediction, \citet{OSW2016} bound the variance of the
prediction error using the largest absolute coefficient. Since our prefix
counts share samples, we bound the standard deviation of the correction
using the $\ell_1$ norm of its coefficients
(Section~\ref{sec:estimator-resources}).

\paragraphhead{Lower bounds under memory constraints.}
On $d$ pairs with Paninski's perturbation of amplitude $a$~\citep{Paninski2008},
uniformity testing in one pass requires $NS=\Omega(d/a^2)$
and, for $N<d^{0.9}$ and $S\ge N^2/d^{0.9}$, $NS=\Omega(d\log d/a^4)$
\citep[Theorem~23]{DGKR2019}. For $\ell$ passes over the same samples,
\citet[Theorem~1.1]{LiLyu2025} prove $\ell NS=\widetilde\Omega(d/a^2)$.
Near uniformity, the entropy loss is quadratic in $a$, yielding
$NS=\Omega(k/\varepsilon)$~\citep[p.~3]{AMNW2022}. We vary $a$ near $1/2$,
where entropy has a nonzero derivative.
Combining~\eqref{lower:disclosed-fi} with the rare-symbol bound gives
$NS=\Omega(k/\varepsilon^2)$.

\citet{HLPS2019} bound Fisher information about correlation in i.i.d.\
binary pairs under communication constraints. Here all samples from the same
pair share a hidden sign. The observed score is a conditional mean~\citep[Lemma~1]{BHO2020}.
To bound its variance, we construct orthogonal substitutes for the
individual score terms before conditioning on the final observation.

\citet{WY2016} use moment matching to hide rare-symbol counts. We bound
the KL divergence that an $S$-bit state can accumulate across symbols.

\section{Entropy estimation by weighted distinct counts}\label{discrete:section}
We approximate entropy by a weighted sum of expected distinct counts
and estimate the sum on independent blocks of different lengths.
\begin{theorem}[Streaming upper bound]\resultanchor\label{discrete:main}
For $r\in[k]$ and $0<\varepsilon<1$, Algorithm~\ref{alg:weighted-counts} (Appendix~\ref{app:bit-budget})
satisfies~\eqref{lower:guarantee} using at most $r$ hash tables, with sample and memory budgets
\begin{align}
 N&\lesssim \frac{L_k^2+k/r}{\varepsilon^2}
          +\frac{k}{\varepsilon(1+\log r)},\label{discrete:bound}\\
 S&\lesssim r+\log(k/\varepsilon).\label{discrete:space}
\end{align}
\end{theorem}
\subsection{Approximating entropy from finite prefixes}\label{sec:prefix-approximation}
\begin{fact}[Discovery identity, {\citealp{Zhang2012,CWJ2013}}]\phantomsection\label{fact:discovery}
For i.i.d.\ $X_i\sim p\in\Delta_k$, let $D_t=|\{X_1,\ldots,X_t\}|$ and $d_t=\E_pD_t$.
For every integer $B\ge1$,
\begin{equation}\label{uni:curve}
 H(p)=\sum_{t\ge1}\frac{d_{t+1}-d_t}{t}
     =-1+\sum_{t=2}^{B}\frac{d_t}{t(t-1)}
        +\underbrace{\sum_{t>B}\frac{d_t}{t(t-1)}}_{\mathcal R(p,B)}.
\end{equation}
\end{fact}
We approximate the tail $\mathcal R(p,B)$ using the expected counts at $J$
equally spaced prefixes of length at most $B$.

\begin{lemma}[Prefix weights for entropy approximation]\resultanchor\label{uni:weights}
Let $B,J$ be powers of two with $1\le J\le B/2$, and let $\Delta=B/J$.
There are correction coefficients $c_1,\ldots,c_J\in\frac1{(J+1)!}\mathbb Z$
depending only on $J$, with $\sum_\ell c_\ell=1$ and $\sum_\ell|c_\ell|\le6^J$.
For all $p\in\Delta_k$, the prefix weights $w_2,\ldots,w_B$ satisfy
\begin{equation}\label{uni:w}
 w_t:=\frac1{t(t-1)}+\frac1B\sum_{\ell=1}^Jc_\ell\ind_{\{t=\ell \Delta\}},
 \quad
 \left|-1+\sum_{t=2}^B w_t d_t-H(p)\right|\le\frac{2k}{B(J+1)}.
\end{equation}
\end{lemma}
\begin{namedproof}{Proof sketch.}
Partition prefix lengths into intervals of width $\Delta$. Each tail interval
has weight at most $1/[B(J+1)]$. Since the increases in $d_t$ sum to at most
$k-d_B$, moving all weights to the right endpoints costs at most $(k-d_B)/[B(J+1)]$ in bias.

Put $y_i=(1-p_i)^\Delta$. Since $d_{n\Delta}=\sum_i(1-y_i^n)$, the right endpoints give
$B^{-1}\sum_i\Psi_J(y_i)$ with $\Psi_J(y)=J\sum_{n>J}(1-y^n)/[n(n-1)]$.
Summing gives $-J(1-y)\log(1-y)$ plus a polynomial of degree at most $J$.
Thus the best uniform degree-$J$ error on $[0,1]$ satisfies
$E_J(\Psi_J)=J E_J(x\mapsto x\log x)$.
Endpoint-corrected Chebyshev truncation gives
$\|\Psi_J-P_J\|_\infty\le1/(J+1)$ for $P_J(y)=\sum_\ell c_\ell(1-y^\ell)$.
Substituting $\sum_i P_J(y_i)=\sum_\ell c_\ell d_{\ell \Delta}$ adds at most
$k/[B(J+1)]$ to the bias. The \hyperref[proof:prefix]{full proof in Appendix~\ref*{app:chebyshev}}
also bounds the coefficients.
\end{namedproof}
\hypertarget{signed-prefix-weights}{}The bias bound permits $B\asymp k/(\varepsilon J)$.
A discovery at time $t$ contributes to $D_t,\ldots,D_B$. Since $D_1=1$ and
$\sum_\ell c_\ell=1$, the discovery weights $\lambda_t$ satisfy
\[
 -1+\sum_{n=2}^B w_nD_n=\sum_{t=2}^B\lambda_t(D_t-D_{t-1}),\qquad
 \lambda_t=\sum_{n=t}^B w_n=\frac1{t-1}-\frac1B\sum_{\ell:\,\ell \Delta<t}c_\ell .
\]
For $2\le t\le\Delta$, a discovery retains its original weight $1/(t-1)$.
For $k\ge3$ and $0<\varepsilon\le\varepsilon_0$, any fixed affine estimate
from exact prefix counts with all $\lambda_t\ge0$ requires $B=\Omega(k/\varepsilon)$
for uniform bias at most $\varepsilon$ (Appendix~\ref{app:single-block-cost}).
Thus, to attain this accuracy with $B=o(k/\varepsilon)$, our construction
must have $\lambda_t<0$ for at least one $t>\Delta$.

\subsection{Estimating the weighted prefix counts}\label{sec:estimator-resources}
\begin{figure}[!htb]
\centering
\begin{tikzpicture}[x=1cm,y=1cm,font=\small,inner sep=1pt]
  % The same counter runs across the whole sample line.
  \draw[black!65] (0,1.15) -- (0,1.28) -- (4.85,1.28) -- (4.85,1.15);
  \node[above] at (2.425,1.31) {prefix used for $\widehat D_t$};
  \foreach \x/\lab in {0/1,1.02/\cdots,2.05/a,2.82/{a+1},3.81/\cdots,
                         4.85/t,5.85/\cdots,6.85/{2a}}
    \node at (\x,.93) {$\lab$};
  \draw[line width=.7pt] (0,.62) -- (6.85,.62);
  \foreach \x in {0,2.05}
    \draw[fill=white,line width=.7pt] (\x,.62) circle (2.2pt);
  % Every second-half prefix contributes to this block's weighted sum.
  \foreach \x in {2.82,4.85,6.85}{
    \draw[black!65] (\x,.62) -- (\x,0);
    \fill (\x,.62) circle (2.4pt);
  }
  \draw[->,black!75] (2.82,0) -- (9.64,0) -- (9.64,.58);
  \node[below] at (4.84,-.07) {weight by $w_t$ and sum};
  % The indicated block is one term of the scale average.
  \foreach \x/\lab in {7.85/{Y_{a,1}},8.75/\cdots,9.64/{Y_{a,j}},
                        10.53/\cdots,11.51/{Y_{a,n_a}}}
    \node at (\x,.87) {$\lab$};
  \draw[black!65] (7.57,1.15) -- (7.57,1.28) -- (11.88,1.28) -- (11.88,1.15);
  \node[above] at (9.725,1.31) {$n_a^{-1}\sum_{j=1}^{n_a}Y_{a,j}$};
\end{tikzpicture}
\caption{The counter reads all $2a$ samples. Filled dots mark the prefixes used in $Y_a$.}
\label{fig:block-algorithm}
\end{figure}
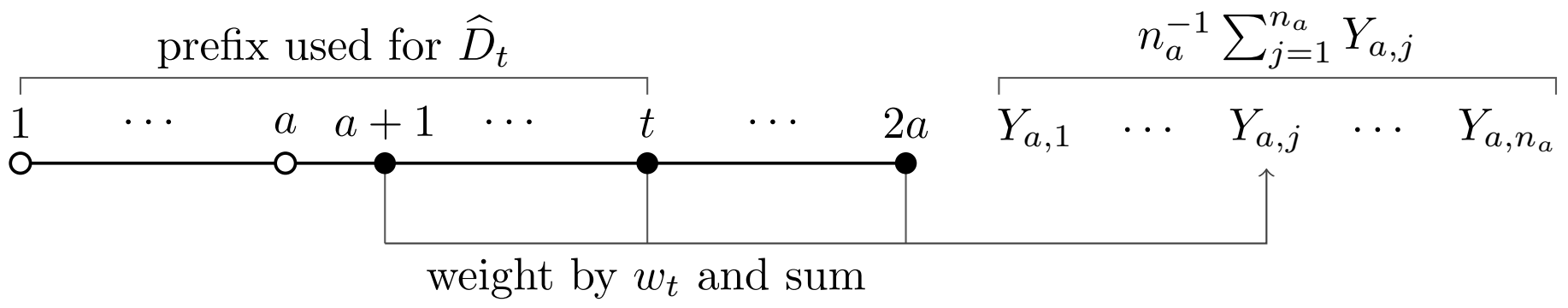

To estimate the sum in Lemma~\ref{uni:weights}, we reuse samples across nearby
prefix lengths. We process scales $a=1,2,4,\ldots,B/2$ in sequence.
Each block of length $2a$ supplies all counts for $a<t\le2a$ (Figure~\ref{fig:block-algorithm}).
At each prefix, $\widehat D_t$ is the mean of $b_a$ table readouts.
Averaging the weighted sums over $n_a$ independent blocks per scale gives the unrounded estimate
\begin{equation}\label{uni:block-estimate}
 Y_a=\sum_{t=a+1}^{2a}w_t\widehat D_t,\qquad
 H^\circ=-1+\sum_a\frac1{n_a}\sum_{j=1}^{n_a}Y_{a,j},
\end{equation}
where $Y_{a,j}$ denotes the contribution of block $j$ at scale $a$.

\paragraphhead{Counting distinct symbols.}
Put $K=2^{\lceil\log_2 k\rceil}$ and $U_a=\min\{2a,K\}$.
We start at rate $1/U_a$ to sample short prefixes more densely
than at $1/K$ while retaining only $D_t/U_a\le1$ symbols in expectation.

Each table assigns every symbol a uniform rank in $\{0,\ldots,K-1\}$,
fixed within a block. Starting at $\tau=1/U_a$, it retains distinct
symbols of rank below $K\tau$. On overflow, it halves $\tau$ and filters
until at most three entries remain~\citep{Flajolet1990}. A table with $m$
entries returns $m/\tau$.

Halving $U_a$ costs one extra bit per rank, so we use fewer tables
on short prefixes, setting $b_a=\min\{U_a,\lceil r\sqrt{U_a/K}\rceil\}$.
Given the count at a fixed rate, the
two halves of the rank interval have equal expected counts. This
symmetry preserves the mean under adaptive halving, giving
$\E[\widehat D_t\mid X_{1:t}]=D_t$ (Lemma~\ref{uni:threshold-counter}).
Thus $H^\circ$ has the bias in Lemma~\ref{uni:weights}.

\paragraphhead{Variance.}
\hypertarget{proof.block-budget}{}\hypertarget{stable-prefix-budget}{}%
Increasing $b_a$ reduces only counting noise. Increasing $n_a$ also
reduces sampling variance. By Lemma~\ref{uni:threshold-counter},
the average of $\widehat D_t$ over $n_a$ blocks has standard deviation
at most $2U_a/\sqrt{b_a n_a}$. To control the signed correction, we take
$n_a\ge64$, making this bound at most $K/(4\sqrt r)$ since $U_a^2/b_a\le K^2/r$.

Within a block, prefix counts can be strongly correlated. The base weights
on $(a,2a]$ sum to $1/(2a)$, so the $L^2$ triangle inequality bounds the
standard deviation of the averaged base sum at scale $a$ by $e_a/\sqrt{a n_a}$,
where $e_a=U_a/\sqrt{a b_a}$. Adding independent base variances across
scales and applying the triangle inequality to the correction gives
\begin{equation}\label{uni:block-variance}
 \operatorname{sd}_p(H^\circ)\le
 \underbrace{\left(\sum_a\frac{e_a^2}{a n_a}\right)^{1/2}}_{\text{base sum}}
 +\underbrace{\frac{K}{4B\sqrt r}\sum_{\ell=1}^J|c_\ell|}_{\text{signed correction}} .
\end{equation}

\paragraphhead{\hypertarget{blocks-per-scale}{Sample complexity.}}
\hypertarget{sec:counter-tuning}{}Choose $J\asymp1+\log r$ and $B\asymp k/(\varepsilon J)$
with $J6^J\le8\sqrt r$ and $B\ge32K/(\varepsilon J)$
(Appendix~\ref{app:integer-allocation}). With $64$ blocks per scale,
the correction term in~\eqref{uni:block-variance} is at most
$\varepsilon J6^J/(128\sqrt r)\le\varepsilon/16$.
These $128(B-1)$ samples also serve the base sum.

To make the base standard deviation at most $\varepsilon/16$ at minimum
cost, Cauchy--Schwarz gives the continuous allocation
$n_a\propto e_a/a$ in~\eqref{uni:block-variance}.
Our choice of $b_a$ gives $e_a\lesssim 1+\sqrt{K/r}(a/K)^{1/4}$ for $a<K$
and $e_a=\sqrt{K/r}(K/a)^{1/2}$ for $a\ge K$. Thus the constant term
sums to $O(L_k)$, while the two geometric sums cost only $O(\sqrt{K/r})$.
Rounding up the block counts and adding the $64$ blocks per scale yields
\[
 B\le N=\sum_a 2a n_a\lesssim B+
 \frac{L_k+\sqrt{k/r}}{\varepsilon^2}\sum_a e_a
 \lesssim B+\frac{L_k^2+k/r}{\varepsilon^2}.
\]
This gives~\eqref{discrete:bound} since $J\asymp1+\log r$. At fixed small
error and $r\asymp\log k$, $(L_k^2+k/r)/\varepsilon^2=o(B)$, so
$N\asymp B\asymp_\varepsilon k/\log\log k$.

\paragraphhead{Working memory.}
The algorithm stores its loop counters and privately generated hash seeds
in $O(\log(k/\varepsilon))$ bits. Six field elements per block generate
pairwise independent cubic hash functions.
Within each table, the ranks are three-wise independent. A retained rank
is below $K/U_a$ and has at most three preimages, so two extra bits
identify the symbol or mark an empty slot.
Since $b_a\le1+r\sqrt{U_a/K}$, $b_a(1+\log(K/U_a))=O(r+\log K)$.
Reusing memory across blocks gives
\[
 S\lesssim
 \underbrace{\max_a b_a(1+\log(K/U_a))}_{\text{tables}}
 +\underbrace{J^2\log(J+1)}_{\text{coefficients}}
 +\underbrace{\log(k/\varepsilon)}_{\text{seeds and registers}}
 \lesssim r+\log(k/\varepsilon).
\]
Rounding each update down on a fixed grid costs at most $\varepsilon/16$
in total. Together with the bias and variance bounds, this gives~\eqref{lower:guarantee}
by Chebyshev's inequality (see the \hyperref[proof:upper]{full proof in Appendix~\ref*{app:implementation}}).

\section{Sample lower bounds}\label{lower:section}

Fix $0<\varepsilon\le\varepsilon_0$. If two entropies differ by more than
$2\varepsilon$, choosing the one closer to an estimate satisfying~\eqref{lower:guarantee}
succeeds with probability at least $2/3$. Suppose the estimate is decoded
from $O$ by the same rule at both endpoints of a regular path $(P_a)$ of
laws of $O$. Testing and Fisher information then give (Appendix~\ref{app:tail-mass-proof})
\begin{equation}\label{lower:test-tv}
 \tfrac13\le\TV(P_{a_0},P_{a_1})\le\tfrac12\int_{a_0}^{a_1}\sqrt{\FI_a(O)}\,da .
\end{equation}

\subsection{Estimating the total tail mass}\label{lower:heavy-atom}

For any fixed tail law $q$, the number of tail samples has law $\Bin(N,t)$
and is sufficient for the tail mass $t$. A uniform tail thus maximizes
$H(q)$ on its support without making $t$ easier to estimate.

\begin{paperdefinition}[Uniform and paired tails]\phantomsection\label{def:uniform-tail}
Give symbol $\star$ mass $1-t$ and split the remaining mass $t\in[0,1]$
according to $q$, so $p=(1-t,tq)$. When $q$ is uniform on $m\in[k-1]$
symbols, write $p=p_{m,t}$. Then $H(p_{m,t})=h_2(t)+t\log m$.
For a tail of $d$ pairs with signs $z_i\in\{-1,1\}$, take $q=q_{a,z}$ with
\[
 q_{a,z}(i,b)=\frac{1+az_i b}{2d},\qquad
 H(p)=h_2(t)+t[\log d+\varphi(a)],\qquad \varphi(a)=h_2((1+a)/2).
\]
Here $i\in[d]$, $b\in\{-1,1\}$, $|a|\le1/2$, and $2d+\ind_{\{t<1\}}\le k$.
\end{paperdefinition}
Take $m=k-1$ as in \citet{WY2016}. Near $t=1/4$,
$\partial_t H(p_{m,t})\asymp L_k$, whereas the full sample has Fisher
information $N/[t(1-t)]\asymp N$. Applying~\eqref{lower:test-tv} to a shift
of order $\varepsilon/L_k$ gives the bound
(\hyperref[proof:mass]{Appendix~\ref*{app:tail-mass-proof}}).
\begin{lemma}[Logarithmic sensitivity of entropy to the tail mass]\resultanchor\label{lower:mass-lemma}
Any estimator satisfying~\eqref{lower:guarantee} needs
$N\gtrsim L_k^2/\varepsilon^2$ samples even with unrestricted memory.
\end{lemma}

\subsection{Estimating how mass is split among symbols}\label{lower:within-groups}

Each test fixes $t$ and compares two priors on $q$ that agree on the law of
one sample. Only dependence across samples distinguishes the priors.

\begin{theorem}[Memory-dependent sample lower bounds]\resultanchor\label{lower:memory}
Any $S$-bit streaming estimator satisfying~\eqref{lower:guarantee}
requires $N\gtrsim k/(\varepsilon L_s)+k/(s\varepsilon^2)$ samples.
\end{theorem}
\begin{namedproof}{Proof sketch.}
When the second term is larger, the first already forces $N\gtrsim k$.
We use this fact in the paired test. Assume $k$ is large and $S\ge1$
(\hyperref[proof:memory]{full proof in Appendix~\ref*{app:lower-bounds}}).

\paragraphhead{(i) Rare symbols with matching moments.}
Set $g=k-2$ and $\eta=1/(4g)$. Under prior $j$, draw i.i.d.\ mean-one
weights $W_i\sim\mu_j$. Given the weights, generate $m$ rows of independent
hits with probabilities $\pi_i=\eta W_i$. Reporting the first hit or $0$ if
none yields a normalized law $q$ without coupling the columns.
\begin{equation}\label{lower:group-report}
 q_i=\pi_i\prod_{\ell<i}(1-\pi_\ell)\quad(1\le i\le g),\qquad q_0=\prod_{\ell=1}^g(1-\pi_\ell).
\end{equation}
\emph{Entropy separation.}
Reaching $i$ is independent of $W_i$, so
$\E_j H(q)=\sum_i(1-\eta)^{i-1}\E_j h_2(\eta W_i)$.
The linear term in $h_2(\eta W)/\eta=W\log(e/\eta)-W\log W+O(\eta W^2)$
cancels. The priors match $h+1$ moments ($h\asymp L_s$) but differ in
$\E[W\log W]$ by over $1/4$. Lemma~\ref{small:tail-test} gives intervals $\mathcal I_0,\mathcal I_1$ more than
$2\varepsilon_0$ apart with $\Pr_j(H(q)\in\mathcal I_j)\ge39/40$.

For $\sigma=\mu_1-\mu_0$ supported on $[0,A]$,
\hyperlink{scalar-sharpness}{rescaling} the approximation in Appendix~\ref{app:chebyshev} gives
\begin{equation}\label{lower:moment-range}
 \left|\int w\log w\,d\sigma\right|\le 2A E_h(x\mapsto x\log x)
 =\frac{2A}{h}E_h(\Psi_h)\le\frac{2A}{h(h+1)}.
\end{equation}
Thus $A\gtrsim h^2$. We attain $A=(32h)^2$, so~\eqref{lower:moment-range}
with $h=J$ gives $E_J(\Psi_J)\asymp1/J$.

\emph{Information accumulated across symbols.}
Give the algorithm all $m$ rows. Hits in a column share a weight, so
even under prior~0 they are dependent. A shared atom of mass $\omega=1/(2w_*)$
at $w_*=2A$ supplies a product law $P_*=\Ber(\pi_*)^{\otimes m}$ with $\pi_*=\eta w_*\asymp h^2/k$.
For $m\le m_0=\lfloor h/(128\pi_*)\rfloor\asymp k/h$, Lemma~\ref{small:column} gives the column laws
\[
 L_0=(1-\omega)L_0^{\mathrm{com}}+\omega P_*,\qquad
 L_1=(1-\omega)L_0^{\mathrm{com}}+\omega Q_*,\qquad
 \|Q_*/P_*-1\|_\infty\le\tfrac12 e^{-2h/3}.
\]
Condition on the tape, component labels, and columns from $L_0^{\mathrm{com}}$.
The remaining histories $Y_i^-$ determine $M$. The next row $Y$ has the
same law under both priors and is independent of $M$ under prior~0.
By the chain rule, appending $Y$ to $M$ increases KL divergence by
$\mathsf I_1(M;Y)$. By data processing, the state update increases it by at most this much.

The likelihood ratio bound gives $|Q_*(Y_i=1\mid Y_i^-)-\pi_*|\lesssim\pi_*e^{-2h/3}$.
For $C_i=(Y_i^-,Y_i)$, column independence and conditional Pinsker bounds
give (Lemma~\ref{small:row-kl})
\[
 \mathsf I_1(M;Y)=\sum_i\mathsf I_1(M;Y_i\mid Y_{<i})
 \lesssim\pi_*e^{-4h/3}\min\!\Bigl\{g,\,
 \underbrace{\sum_i\mathsf I_1(M;C_i\mid C_{<i})}_{=H_1(M)\le S\log2}\Bigr\}.
\]
All columns share $S$ bits. We sum over rows and average to bound terminal KL by
\hyperref[small:terminal-kl]{$e^{-h}\min\{S,g\}$}. For $h$ a large enough multiple of $L_s$,
Pinsker's inequality gives TV at most \hyperref[small:terminal-tv]{$1/100$}.

\emph{Dilution.}
For $t=\varepsilon/\varepsilon_0$, the gap in $h_2(t)+tH(q)$ exceeds
$2\varepsilon$, so testing requires TV at least $2(39/40)(2/3)-1=3/10$.
Fixing the positions of the $T\sim\Bin(N,t)$ tail samples leaves
$T$ updates on $S$ bits, one per report. The TV bound allows these
updates to differ. Thus $3/10
\le1/100+\Pr(T>m_0)\le1/100+Nt/m_0$, giving $N\gtrsim m_0/t\asymp k/(\varepsilon L_s)$.

\paragraphhead{(ii) Within-pair correlations.}
For $\varepsilon\ge L_s/s$, part~(i) covers both terms. Otherwise $N\gtrsim k/(\varepsilon L_s)\ge ks/L_s^2\gtrsim k$.
Take $t=1$, $d=\lfloor k/2\rfloor$, and independent fair signs $Z_i$.
\citet[Appendix~D]{AMNW2022} vary the fraction of biased pairs.
We vary $a$ from $1/2-8\varepsilon$ to $1/2$.
For every $Z$, $H(q_{a,Z})=\log d+\varphi(a)$ changes by more than
$2\varepsilon$ since $-\varphi'(a)\ge1/3$.

\emph{Disclosing the orientations.}
Reveal $(I_{1:N},Z)$ to the decoder after the pass. Even one stored side
now carries information about $a$. For the augmented observation
$O=(M_N,I_{1:N},Z,\Xi)$, Lemma~\ref{app:pair-information} and $N\gtrsim k$ give
\begin{equation}\label{lower:disclosed-fi}
 \FI_a(O)\le CS(1+N/d)\lesssim SN/k .
\end{equation}
Thus~\eqref{lower:test-tv} gives $\tfrac13\le4\varepsilon\sqrt{CS(1+N/d)}\lesssim
\varepsilon\sqrt{SN/k}$, proving the second bound.

\emph{Orthogonal substitutes for the score.}
With $z_u=Z_{I_u}$, the observed score is
\[
 U_a(O)=\E_a\!\left[\sum_{u=1}^N\frac{z_uB_u}{1+az_uB_u}\,\middle|\,O\right],
 \qquad \FI_a(O)=\|U_a(O)\|_2^2 .
\]
Projecting the summands separately can destroy orthogonality. We construct
orthogonal substitutes with the same conditional means given $O$.
Mark samples independently with probability $1/2$, using fair sides on
marked samples and amplitude $2a$ otherwise. This preserves the law, and
$h_u=2z_uB_u\ind_{\{u\text{ marked}\}}$ has mean $z_uB_u/(1+az_uB_u)$
given all indices, signs, and sides.

Fix the tape and marks. In a block $[l,b]$ of length at most $d$, let $u$
be the last occurrence of index $i$ in $[l,t]$. If $u$ is marked, $B_u$ is
fair and no later side through $t$ uses $z_u$. Given
$Q_u=(M_{u-1},I_{1:t},Z_{\{I_{u+1},\ldots,I_t\}})$, the sides $B_{u:t}$
are independent of the past and remaining signs. Predict the sign by
$\mu_u=\E[z_u\mid Q_u]$ and the side by $\beta_u=\E[B_u\mid Q_u,M_t]$.
Subtracting the product of the errors leaves two terms, each proportional to a prediction.
\[
 \tfrac12 A_{t,i}=z_uB_u-(z_u-\mu_u)(B_u-\beta_u)
 =\mu_uB_u+(z_u-\mu_u)\beta_u .
\]
The subtracted product is centered given $(Z,I_{1:N},B_{<u},M_t,B_{t+1:N})$,
which determines $O$, and given $(Q_u,B_{u:t})$. Hence the substitution
preserves conditional means given $O$ and orthogonality across pairs.
Set unused terms to zero. Since $\E[z_u\mid Q_u,B_{u:t}]=\mu_u$, the
expansion gives $\E[A_{t,i}^2\mid Q_u,B_{u:t}]\le4(\mu_u^2+\beta_u^2)$.
The state bound gives $\sum_u\E\beta_u^2=O(S)$ and the uniform index
gives $\E\mu_u^2=O(S/d)$. Thus $A_t=\sum_i A_{t,i}$ satisfies
$\|A_t\|_2^2=\sum_i\|A_{t,i}\|_2^2\lesssim S$ (Lemma~\ref{app:orthogonal-visits}).

Count each sample just before its index recurs or at the block's end.
Since $O$ includes the indices, $W_{[l,b]}=A_b+\sum_{t=l}^{b-1}A_{t,I_{t+1}}$
has the same conditional mean given $O$ as the block sum of the $h_u$.
Since $I_{t+1}$ is uniform, $A_{t,I_{t+1}}-A_t/d$ are martingale
differences of variance $O(S/d)$. Also $\|\sum_{t=l}^{b-1}A_t/d\|_2\lesssim\sqrt S$,
so $\|W_{[l,b]}\|_2^2\lesssim S$. Each block sum is centered given
the indices, signs, and earlier blocks. Projecting their sum once gives
$\FI_a(O)\lesssim S\lceil N/d\rceil$ by $L^2$ contraction
(\hyperref[lower:terminal-score]{Appendix~\ref*{app:label-history}}).
\end{namedproof}

\subsection{Tightness for weighted prefix counts}\label{sec:weighted-tightness}
The three tests apply to arbitrary streaming algorithms. For fixed affine
estimates on independent dyadic blocks with at most $r$ hash tables per
block (Section~\ref{sec:estimator-resources}), uniform tails alone force all
three terms in~\eqref{discrete:bound}. For $k\ge3$, it suffices to require
absolute bias at most $\varepsilon$ on all uniform tails and standard
deviation $O(\varepsilon)$ on $p_{k-1,1/4}$ and $p_{k-1,48\varepsilon}$
before rounding (Corollary~\ref{lower:affine-blocks}).
Bias constrains the discovery weights, whose squares contribute to counting
variance without cancellation.

The distribution $p_{k-1,1/4}$ attains the variance bound at every scale.
For $2n\le K$, the mean base sum at scale $n$ has sensitivity $\Theta(1)$
to the tail mass near $1/4$. Its sensitivity to the pair amplitude near $1/2$
is $\Theta(n/k)\asymp\Pr(I_{n+1}\in\{I_1,\ldots,I_n\})$.
At $2n=K$, the Fisher information about the amplitude is
$\Theta(k)$ with exact counts and $\Theta(r)$ with $r$ tables, both for
the base sum and for the full count sequence (Appendix~\ref{app:prefix-information}).

For $r\asymp\min\{s,k\}$, we have $J\asymp h\asymp L_s$. The longest block
contains $48\varepsilon B\asymp m_0$ tail samples on average.
A symbol of mass $\Theta(\varepsilon/k)$ appears with probability $\Theta(1/J)$
by time $B$. At $\Delta=B/J$, this probability is $\Theta(J^{-2})$,
the order of the Chebyshev spacing near $1$ (Appendix~\ref{app:rare-prefix}).

\section{Memory requirements}\label{sec:consequences}

\subsection{Memory at the unrestricted sample rate}\label{sec:space-unrestricted}
\label{sec:frontier-proof}
For fixed small $\varepsilon$ or $\varepsilon=k^{-\beta}$ with fixed
$0<\beta<1$, the unrestricted rate is $\Theta(k/(\varepsilon L_k))$~\citep{WY2016}.
For $S\ge C_0\log(k/\varepsilon)$, Theorem~\ref{consequences:frontier} gives
\[
 \frac{N^*}{k/(\varepsilon L_k)}
 \asymp
 \underbrace{\frac{L_k}{L_s}}_{\text{rare symbols}}
 +\underbrace{\frac{L_k}{s\varepsilon}}_{\text{within-pair correlations}} .
\]
For any $S$, the unrestricted rate requires both ratios to stay bounded.
At fixed error, $L_s=\Omega(L_k)$ rules out polylogarithmic memory,
answering \citet[Section~4]{ABIS2019}. For fixed $0<u\le1$, the sample complexity
with $\lceil k^u\rceil$ bits is $\Theta(1/u)$ times the unrestricted rate. For $\varepsilon=k^{-\beta}$,
the paired test requires $s=\Omega(k^\beta\log k)$. Taking $s\asymp k^\beta\log k$
suffices since then $L_s\sim\beta\log k$ (Corollary~\ref{grid:optimal-space}).

\subsection{Minimum memory and the role of time}\label{sec:minimum-memory}
For $0<\varepsilon\le\varepsilon_0$, the minimum memory in Section~\ref{sec:model}
is $\Theta(\log(k/\varepsilon))$ bits even with arbitrarily many samples.
For a $d$-state algorithm, let $P_i$ be the transition matrix on symbol $i$.
By Carath\'eodory's theorem, $k^{-1}\sum_iP_i=\sum_i q_iP_i$ for some $q$
supported on at most $d^2$ symbols. The same update is used at every step,
so $q$ and the uniform law give identical output laws. Hence
$\log k-2\log d\le2\varepsilon$.

Allowing the update to depend on the sample index at no memory cost
(a \emph{free clock}) reduces the minimum to $\ell+O(1)$ bits, where
$\ell=\log_2(L_k/\varepsilon)$. Encoding the output alone requires
$\ell-O(1)$ bits (Corollary~\ref{tiny:minimum}). For suitably large $n$,
the clock enumerates all length-$n$ sequences twice. The algorithm uses
one bit to compare each sequence with a fresh block and stores the rounded
empirical entropy of the first match. This takes $2nk^n$ samples.

\paragraphhead{Reusing states across time.}
To reduce the sample cost, we also allow a read-only \emph{public seed}
$R$ independent of the samples and private coins. Write $\widetilde N^*$
for the sample complexity with both resources. The lower bounds of
Section~\ref{lower:section} still apply since the proofs allow different
updates at each step and reveal the algorithm's random tape to the decoder.

Algorithm~\ref{alg:clock} uses $R$ to query the same random sets within
a block without storing them. It waits for the interval indexed by the
long-block residue $z$, then discards $z$ and estimates the short-prefix
contribution. The clock identifies $z$ throughout the test, so the state
counts for waiting and testing add instead of multiplying. All waiting
samples count toward the budget.

\paragraphhead{Sublinear sampling.}
At fixed small error, $S=\lceil\ell\rceil+A$ bits suffice to achieve
$\widetilde N^*\asymp_\varepsilon k/\log\log\log k$ for an absolute $A$
(Theorem~\ref{tiny:samples}).
Thus the memory needed for sublinear sampling falls from $\Theta(\log k)$
to $\Theta(\log\log k)$ bits, while the unrestricted rate still requires
polynomially many bits. More generally, as $k\to\infty$ with
$S\ge\lceil\ell\rceil+A$ and $0<\varepsilon\le\varepsilon_0$,
$\widetilde N^*=o(k)$ if and only if $\varepsilon L_s\to\infty$
(Appendix~\ref{tiny:ranges}).

\clearpage
\pdfbookmark[1]{References}{references}
\begingroup
\hypersetup{urlcolor=black}
% Allow uneven line endings when an entire DOI moves to the next line.
\AddToHookNext{cmd/bibitem/before}{\rightskip=0pt plus 3em\relax}
\bibliography{references}

@article{Basharin1959,
  author  = {G. P. Basharin},
  title   = {On a Statistical Estimate for the Entropy of a Sequence of Independent Random Variables},
  journal = {Theory of Probability and Its Applications},
  year    = {1959},
  volume  = {4},
  number  = {3},
  pages   = {333--336},
  doi     = {10.1137/1104033}
}

@article{Hurlbert1971,
  author = {Stuart H. Hurlbert},
  title = {The Nonconcept of Species Diversity: A Critique and Alternative Parameters},
  journal = {Ecology},
  volume = {52},
  number = {4},
  pages = {577--586},
  year = {1971},
  doi = {10.2307/1934145}
}

@inproceedings{ABIS2019,
  author    = {Jayadev Acharya and Sourbh Bhadane and Piotr Indyk and Ziteng Sun},
  title     = {{\href{https://proceedings.neurips.cc/paper_files/paper/2019/hash/8e987cf1b2f1f6ffa6a43066798b4b7f-Abstract.html}{Estimating entropy of distributions in constant space}}},
  booktitle = {Advances in Neural Information Processing Systems},
  volume    = {32},
  year      = {2019},
  eprint    = {1911.07976},
  archivePrefix = {arXiv}
}

@inproceedings{AMNW2022,
  author    = {Maryam Aliakbarpour and Andrew McGregor and Jelani Nelson and Erik Waingarten},
  title     = {Estimation of Entropy in Constant Space with Improved Sample Complexity},
  booktitle = {Advances in Neural Information Processing Systems},
  volume    = {35},
  pages     = {32474--32486},
  year      = {2022},
  doi       = {10.52202/068431-2353},
  eprint    = {2205.09804},
  note      = {Supplementary material, \href{https://proceedings.neurips.cc/paper_files/paper/2022/file/d13a3eae72366e61dfdc7eea82eeb685-Supplemental-Conference.pdf\#page=3}{Appendix~D}. \href{https://arxiv.org/abs/2205.09804}{arXiv:2205.09804}},
  archivePrefix = {arXiv}
}

@inproceedings{BOS2022,
  author    = {Tomer Berg and Or Ordentlich and Ofer Shayevitz},
  title     = {{\href{https://proceedings.mlr.press/v178/berg22a.html}{On the memory complexity of uniformity testing}}},
  booktitle = {Proceedings of the 35th Conference on Learning Theory},
  series    = {Proceedings of Machine Learning Research},
  volume    = {178},
  pages     = {3506--3523},
  publisher = {PMLR},
  year      = {2022}
}

@article{BOS2025,
  author  = {Tomer Berg and Or Ordentlich and Ofer Shayevitz},
  title   = {Memory Complexity of Estimating Entropy and Mutual Information},
  journal = {IEEE Transactions on Information Theory},
  volume  = {71},
  number  = {5},
  pages   = {3334--3349},
  year    = {2025},
  doi     = {10.1109/TIT.2025.3547871},
  eprint  = {2406.06312},
  archivePrefix = {arXiv}
}

@article{CCM2010,
  author  = {Amit Chakrabarti and Graham Cormode and Andrew McGregor},
  title   = {A Near-Optimal Algorithm for Estimating the Entropy of a Stream},
  journal = {ACM Transactions on Algorithms},
  volume  = {6},
  number  = {3},
  pages   = {51:1--51:21},
  year    = {2010},
  doi     = {10.1145/1798596.1798604}
}

@inproceedings{CLM2010,
  author    = {Steve Chien and Katrina Ligett and Andrew McGregor},
  title     = {{\href{https://conference.iiis.tsinghua.edu.cn/ICS2010/content/paper/Paper_21.pdf}{Space-efficient estimation of robust statistics and distribution testing}}},
  booktitle = {Proceedings of the First Symposium on Innovations in Computer Science},
  pages     = {251--265},
  year      = {2010},
  publisher = {Tsinghua University Press}
}

@inproceedings{CMVW2016,
  author    = {Michael Crouch and Andrew McGregor and Gregory Valiant and David P. Woodruff},
  title     = {Stochastic Streams: Sample Complexity vs. Space Complexity},
  booktitle = {24th Annual European Symposium on Algorithms (ESA 2016)},
  editor    = {Piotr Sankowski and Christos Zaroliagis},
  series    = {Leibniz International Proceedings in Informatics (LIPIcs)},
  volume    = {57},
  pages     = {32:1--32:15},
  year      = {2016},
  publisher = {Schloss Dagstuhl -- Leibniz-Zentrum f{\"u}r Informatik},
  doi       = {10.4230/LIPIcs.ESA.2016.32}
}

@inproceedings{DGKR2019,
  author    = {Ilias Diakonikolas and Themis Gouleakis and Daniel M. Kane and Sankeerth Rao},
  title     = {{\href{https://proceedings.mlr.press/v99/diakonikolas19a.html}{Communication and memory efficient testing of discrete distributions}}},
  booktitle = {Proceedings of the Thirty-Second Conference on Learning Theory},
  editor    = {Alina Beygelzimer and Daniel Hsu},
  series    = {Proceedings of Machine Learning Research},
  volume    = {99},
  pages     = {1070--1106},
  year      = {2019},
  publisher = {PMLR},
  eprint    = {1906.04709},
  archivePrefix = {arXiv}
}

@article{Flajolet1990,
  author  = {Philippe Flajolet},
  title   = {On Adaptive Sampling},
  journal = {Computing},
  volume  = {43},
  number  = {4},
  pages   = {391--400},
  year    = {1990},
  doi     = {10.1007/BF02241657}
}

@article{BHO2020,
  author  = {Leighton Pate Barnes and Yanjun Han and Ayfer {\"O}zg{\"u}r},
  title   = {{\href{https://jmlr.org/papers/v21/19-737.html}{Lower bounds for learning distributions under communication constraints via {Fisher} information}}},
  journal = {Journal of Machine Learning Research},
  volume  = {21},
  number  = {236},
  pages   = {1--30},
  year    = {2020}
}

@inproceedings{HLPS2019,
  author    = {Uri Hadar and Jingbo Liu and Yury Polyanskiy and Ofer Shayevitz},
  title     = {Communication Complexity of Estimating Correlations},
  booktitle = {Proceedings of the 51st Annual ACM SIGACT Symposium on Theory of Computing},
  pages     = {792--803},
  year      = {2019},
  publisher = {Association for Computing Machinery},
  doi       = {10.1145/3313276.3316332},
  eprint    = {1901.09100},
  archivePrefix = {arXiv},
  note = {\href{https://arxiv.org/abs/1901.09100v2}{arXiv:1901.09100v2}}
}

@inproceedings{HNO2008,
  author    = {Nicholas J. A. Harvey and Jelani Nelson and Krzysztof Onak},
  title     = {Sketching and Streaming Entropy via Approximation Theory},
  booktitle = {Proceedings of the 49th Annual IEEE Symposium on Foundations of Computer Science},
  pages     = {489--498},
  year      = {2008},
  publisher = {IEEE Computer Society},
  doi       = {10.1109/FOCS.2008.76},
  eprint    = {0804.4138},
  archivePrefix = {arXiv},
  note = {\href{https://arxiv.org/abs/0804.4138}{arXiv:0804.4138}}
}

@article{JVHW2015,
  author  = {Jiantao Jiao and Kartik Venkat and Yanjun Han and Tsachy Weissman},
  title   = {Minimax Estimation of Functionals of Discrete Distributions},
  journal = {IEEE Transactions on Information Theory},
  volume  = {61},
  number  = {5},
  pages   = {2835--2885},
  year    = {2015},
  doi     = {10.1109/TIT.2015.2412945},
  eprint  = {1406.6956},
  archivePrefix = {arXiv},
  note = {\href{https://arxiv.org/abs/1406.6956}{arXiv:1406.6956}}
}

@inproceedings{KNW2010,
  author    = {Daniel M. Kane and Jelani Nelson and David P. Woodruff},
  title     = {An Optimal Algorithm for the Distinct Elements Problem},
  booktitle = {Proceedings of the 29th ACM SIGMOD-SIGACT-SIGART Symposium on Principles of Database Systems},
  pages     = {41--52},
  year      = {2010},
  publisher = {Association for Computing Machinery},
  doi       = {10.1145/1807085.1807094}
}

@misc{LiLyu2025,
  author = {Qian Li and Xin Lyu},
  title = {Multi-Pass Streaming Lower Bounds for Uniformity Testing},
  year = {2025},
  note = {\href{https://arxiv.org/abs/2511.03960v2}{arXiv:2511.03960v2}. Accepted for SODA 2027}
}

@article{OSW2016,
  author  = {Alon Orlitsky and Ananda Theertha Suresh and Yihong Wu},
  title   = {Optimal Prediction of the Number of Unseen Species},
  journal = {Proceedings of the National Academy of Sciences},
  volume  = {113},
  number  = {47},
  pages   = {13283--13288},
  year    = {2016},
  doi     = {10.1073/pnas.1607774113}
}

@article{Paninski2004,
  author  = {Liam Paninski},
  title   = {Estimating Entropy on {$m$} Bins Given Fewer Than {$m$} Samples},
  journal = {IEEE Transactions on Information Theory},
  volume  = {50},
  number  = {9},
  pages   = {2200--2203},
  year    = {2004},
  doi     = {10.1109/TIT.2004.833360}
}

@article{Paninski2008,
  author  = {Liam Paninski},
  title   = {A Coincidence-Based Test for Uniformity Given Very Sparsely Sampled Discrete Data},
  journal = {IEEE Transactions on Information Theory},
  volume  = {54},
  number  = {10},
  pages   = {4750--4755},
  year    = {2008},
  doi     = {10.1109/TIT.2008.928987}
}

@inproceedings{VV2011,
  author    = {Gregory Valiant and Paul Valiant},
  title     = {Estimating the Unseen: An {$n/\log(n)$}-Sample Estimator for Entropy and Support Size, Shown Optimal via New {CLTs}},
  booktitle = {Proceedings of the 43rd Annual ACM Symposium on Theory of Computing},
  pages     = {685--694},
  year      = {2011},
  publisher = {Association for Computing Machinery},
  doi       = {10.1145/1993636.1993727}
}

@article{Zhang2012,
  author  = {Zhiyi Zhang},
  title   = {Entropy Estimation in {Turing}'s Perspective},
  journal = {Neural Computation},
  volume  = {24},
  number  = {5},
  pages   = {1368--1389},
  year    = {2012},
  doi     = {10.1162/NECO_a_00266}
}

@article{CWJ2013,
  author  = {Anne Chao and Y. T. Wang and Lou Jost},
  title   = {Entropy and the Species Accumulation Curve: A Novel Entropy Estimator via Discovery Rates of New Species},
  journal = {Methods in Ecology and Evolution},
  volume  = {4},
  number  = {11},
  pages   = {1091--1100},
  year    = {2013},
  doi     = {10.1111/2041-210X.12108}
}

@article{ZG2013,
  author  = {Zhiyi Zhang and Michael Grabchak},
  title   = {Bias Adjustment for a Nonparametric Entropy Estimator},
  journal = {Entropy},
  volume  = {15},
  number  = {6},
  pages   = {1999--2011},
  year    = {2013},
  doi     = {10.3390/e15061999}
}

@article{WBS2014,
  author  = {Thomas P. Wihler and B{\"a}nz Bessire and Andr{\'e} Stefanov},
  title   = {Computing the Entropy of a Large Matrix},
  journal = {Journal of Physics A: Mathematical and Theoretical},
  volume  = {47},
  number  = {24},
  pages   = {245201},
  year    = {2014},
  doi     = {10.1088/1751-8113/47/24/245201},
  note = {\href{https://arxiv.org/abs/1209.2575}{arXiv:1209.2575}}
}

@inproceedings{Karayel2025,
  author = {Emin Karayel and Seng Joe Watt and Derek Khu and Kuldeep S. Meel and Yong Kiam Tan},
  title = {Verification of the {CVM} Algorithm with a Functional Probabilistic Invariant},
  booktitle = {16th International Conference on Interactive Theorem Proving},
  series = {Leibniz International Proceedings in Informatics},
  volume = {352},
  pages = {34:1--34:20},
  year = {2025},
  doi = {10.4230/LIPIcs.ITP.2025.34}
}

@book{PW2025,
  author    = {Yury Polyanskiy and Yihong Wu},
  title     = {Information Theory: From Coding to Learning},
  publisher = {Cambridge University Press},
  year      = {2025},
  doi       = {10.1017/9781108966351}
}

@article{Raginsky2016,
  author  = {Maxim Raginsky},
  title   = {Strong Data Processing Inequalities and {$\Phi$}-{Sobolev} Inequalities for Discrete Channels},
  journal = {IEEE Transactions on Information Theory},
  volume  = {62},
  number  = {6},
  pages   = {3355--3389},
  year    = {2016},
  doi     = {10.1109/TIT.2016.2549542},
  note = {\href{https://arxiv.org/abs/1411.3575}{arXiv:1411.3575}}
}

@article{WY2016,
  author  = {Yihong Wu and Pengkun Yang},
  title   = {Minimax Rates of Entropy Estimation on Large Alphabets via Best Polynomial Approximation},
  journal = {IEEE Transactions on Information Theory},
  volume  = {62},
  number  = {6},
  pages   = {3702--3720},
  year    = {2016},
  doi     = {10.1109/TIT.2016.2548468},
  eprint  = {1407.0381},
  archivePrefix = {arXiv},
  note = {\href{https://arxiv.org/abs/1407.0381v3}{arXiv:1407.0381v3}}
}
\endgroup
\clearpage
\appendix
% Section titles, result numbers and page numbers come from the shared labels.
\pdfbookmark[1]{Contents of the appendices}{appendix-contents}
\section*{Contents of the appendices}
\begingroup
\setlength{\parindent}{0pt}
\setlength{\parskip}{.32\baselineskip}
\newcommand{\appline}[2]{%
  \noindent\hyperref[#1]{#2}\nobreak\hspace{.65em}\dotfill
  \nobreak\hspace{.5em}\hyperref[#1]{\pageref*{#1}}\par}
\newcommand{\appgroup}[1]{%
  \par\bigskip\appline{#1}{\textbf{\makebox[2em][l]{\ref*{#1}}\nameref*{#1}}}}
\newcommand{\appsub}[2][]{%
  \appline{#2}{\hspace*{1em}\makebox[2.6em][l]{\ref*{#2}}\nameref*{#2}%
    \if\relax\detokenize{#1}\relax\else\ {\small(#1)}\fi}}

\appline{proof:main}{\textbf{Proof of Theorem~\ref*{consequences:frontier}}}

\appgroup{app:implementation}
\appline{proof:upper}{\hspace*{1em}Proof of Theorem~\ref*{discrete:main}}
\appsub[Fact~\ref*{fact:discovery}, Lemma~\ref*{uni:weights}]{app:chebyshev}
\appsub[Lemma~\ref*{uni:threshold-counter}]{app:counter-proof}
\appsub{app:integer-allocation}
\appsub[Lemmas~\ref*{uni:rounding} and~\ref*{uni:workspace}]{app:bit-budget}

\appgroup{app:lower-bounds}
\appline{proof:memory}{\hspace*{1em}Proof of Theorem~\ref*{lower:memory}}
\appsub[Lemma~\ref*{lower:mass-lemma}, Fact~\ref*{lower:two-point}, Lemma~\ref*{lower:fisher-path}]{app:tail-mass-proof}
\appsub[Lemmas~\ref*{small:tail-test}--\ref*{small:row-kl}]{app:rare-proof}
\appsub[Lemmas~\ref*{app:pair-information}--\ref*{app:orthogonal-visits}]{app:label-history}
\appsub[Corollary~\ref*{lower:affine-blocks}]{app:prefix-tests}

\appgroup{app:width-samples}
\appsub[Corollary~\ref*{grid:optimal-space}]{app:space-proofs}
\appsub[Theorem~\ref*{tiny:samples}, Lemmas~\ref*{tiny:subset}--\ref*{tiny:scan}, Corollary~\ref*{tiny:minimum}]{app:free-clock-estimation}
\endgroup
\clearpage

\pdfbookmark[1]{Proof of Theorem \ref*{consequences:frontier}}{main-theorem-proof}
\begin{namedproof}{Proof of Theorem~\ref{consequences:frontier}.}
\phantomsection\label{proof:main}\hypertarget{three-test-bound}{}Fix $0<\varepsilon\le\varepsilon_0=1/48$.

\paragraphhead{Lower bound.}
An estimator satisfying~\eqref{lower:guarantee} must handle both a change
in the total tail mass and a change in its distribution among symbols.
Lemma~\ref{lower:mass-lemma} and Theorem~\ref{lower:memory} give
\[
 N^*\gtrsim
 \max\!\left\{\frac{L_k^2}{\varepsilon^2},
              \frac{k}{s\varepsilon^2}+\frac{k}{\varepsilon L_s}\right\}
 \ge \frac12\left(\frac{L_k^2}{\varepsilon^2}+\frac{k}{s\varepsilon^2}
                    +\frac{k}{\varepsilon L_s}\right).
\]
This holds for every $S\ge0$, including budgets with $N^*=\infty$.

\paragraphhead{Upper bound.}
Let $C\ge1$ be the memory constant in~\eqref{discrete:space}.
For $S\ge C_0\log(k/\varepsilon)$ with $C_0$ sufficiently large, take
\[
 r=\min\{k,\lfloor S/(2C)\rfloor\}\asymp\min\{s,k\},\qquad
 C(r+\log(k/\varepsilon))\le S/2+S/2=S .
\]
By Theorem~\ref{discrete:main}, Algorithm~\ref{alg:weighted-counts}
satisfies~\eqref{lower:guarantee} within this budget and
\[
 N^*\le N\lesssim
 \frac{L_k^2+k/r}{\varepsilon^2}+\frac{k}{\varepsilon(1+\log r)}
 \lesssim
 \frac{L_k^2}{\varepsilon^2}+\frac{k}{s\varepsilon^2}
 +\frac{k}{\varepsilon L_s},
\]
since $1+\log r\asymp L_s$ and $k/r\lesssim 1+k/s$.
\end{namedproof}

\section{Entropy estimation by weighted distinct counts}\label{app:implementation}

\begin{namedproof}{Proof of Theorem~\ref{discrete:main}.}
\phantomsection\label{proof:upper}Fix $r\in[k]$ and $0<\varepsilon<1$. Write $K=2^{\lceil\log_2 k\rceil}$.
Use Appendix~\ref{app:integer-allocation} with working accuracy
$\varepsilon_{\mathrm w}=2^{\lfloor\log_2\varepsilon\rfloor}\in(\varepsilon/2,\varepsilon]$.
Then $J\asymp1+\log r$ and $B=32K/(\varepsilon_{\mathrm w}J)$ satisfy
the hypotheses of Lemma~\ref{uni:weights}.
For the unrounded estimate $H^\circ$ in~\eqref{uni:block-estimate},
\[
 \widehat H-H(p)
 =\underbrace{\E_p H^\circ-H(p)}_{\text{bias}}
  +\underbrace{H^\circ-\E_p H^\circ}_{\text{fluctuation}}
  +\underbrace{\widehat H-H^\circ}_{\text{rounding}} .
\]
At scale $a$, $D_t\le U_a=\min\{2a,K\}$ and $1\le b_a\le U_a$.
By Lemma~\ref{uni:threshold-counter}, each $\widehat D_t$ has conditional
mean $D_t$ on its prefix. Thus Lemma~\ref{uni:weights} gives
\[
 \E_pH^\circ=-1+\sum_{t=2}^B w_td_t,\qquad
 |\E_pH^\circ-H(p)|\le\frac{2k}{B(J+1)}\le\frac{\varepsilon_{\mathrm w}}4 .
\]
Each table has conditional variance at most $7U_a^2/3$.
Taking all scales and $v=7/3$ in~\eqref{uni:allocation} gives
$\operatorname{sd}_p(H^\circ)\le\sqrt{10/3}\,\varepsilon_{\mathrm w}/16\le\varepsilon_{\mathrm w}/8$.
Lemma~\ref{uni:rounding} gives $0\le H^\circ-\widehat H\le\varepsilon_{\mathrm w}/16$
on every run. Chebyshev's inequality now yields
\[
 \Pr_p(|\widehat H-H(p)|>\varepsilon)
 \le\Pr_p(|H^\circ-\E_pH^\circ|>\varepsilon_{\mathrm w}/2)
 \le\frac{(\varepsilon_{\mathrm w}/8)^2}{(\varepsilon_{\mathrm w}/2)^2}=\frac1{16}.
\]

The sample count follows from~\eqref{uni:repetitions} and~\eqref{uni:allocation},
\[
 N=\sum_a 2an_a
 \lesssim B+\frac{(1+\log_2 K)^2+K/r}{\varepsilon_{\mathrm w}^2}
 \lesssim \frac{L_k^2+k/r}{\varepsilon^2}
          +\frac{k}{\varepsilon(1+\log r)} .
\]
By~\eqref{uni:parameters}, $b_a\le r$. Lemma~\ref{uni:workspace} gives the
memory bound $O(r+\log(k/\varepsilon_{\mathrm w}))=O(r+\log(k/\varepsilon))$.
\end{namedproof}

\subsection{Approximating entropy from finite prefixes}\label{app:chebyshev}
\begin{namedproof}{Proof of Fact~\ref{fact:discovery}.}
The discovery probability is $d_{t+1}-d_t=\sum_i p_i(1-p_i)^t$.
Expanding $-\log p_i$ for $p_i>0$ gives the identity of
\citet[Eq.~(1.5)]{Zhang2012} and \citet[Eq.~(4a)]{CWJ2013},
\[
 H(p)=\sum_{i:p_i>0}p_i\sum_{t\ge1}\frac{(1-p_i)^t}{t}
     =\sum_{t\ge1}\frac{d_{t+1}-d_t}{t}.
\]
Summation by parts gives~\eqref{uni:curve} since $d_1=1$ and $d_{t+1}/t\le k/t\to0$.
\end{namedproof}

For uniform $p$, $d_t\ge d_k=k[1-(1-1/k)^k]\ge(1-e^{-1})k$ for $t\ge k$.
Thus truncation alone loses at least $(1-e^{-1})k/\max\{B,k\}$ by~\eqref{uni:curve}.

\begin{namedproof}{Proof of Lemma~\ref{uni:weights}.}
\phantomsection\label{proof:prefix}\hypertarget{proof.finite-weights}{}We approximate the tail in~\eqref{uni:curve} in two steps (Figure~\ref{fig:tail-endpoints}).
First we move the weight of each tail interval of width $\Delta=B/J$ to its right
endpoint. We then approximate the resulting sum using only $d_\Delta,d_{2\Delta},\ldots,d_B$.

\begin{figure}[!htb]
\centering
\begin{tikzpicture}[x=1cm,y=1cm,font=\small,inner sep=1pt,
    guide/.style={black!55,line width=.4pt},axis/.style={line width=.7pt},
    slot/.style={below,inner ysep=3.7pt}]
  % The break between 2\Delta and (J-1)\Delta suppresses intermediate prefixes.
  \draw[guide] (-.37,1.02) -- (-.37,1.14) -- (6.04,1.14) -- (6.04,1.02);
  \draw[guide] (6.27,1.02) -- (6.27,1.14) -- (12.20,1.14) -- (12.20,1.02);
  \node[above] at (2.85,1.18) {expected distinct counts up to $B$};
  \node[above] at (9.235,1.18) {tail intervals of width $\Delta$};
  \draw[axis] (-.37,0) -- (2.32,0) (3.12,0) -- (5.7,0);
  \node at (2.72,0) {$\cdots$};
  \draw[axis,black!65] (5.7,0) -- (11.84,0);
  \node at (12.12,0) {$\cdots$};
  \foreach \x/\lab/\idx in {0/\Delta/\Delta,1.76/{2\Delta}/{2\Delta},
        3.68/{(J-1)\Delta}/{(J-1)\Delta},5.7/{B=J\Delta}/B}{
    \node[anchor=base] at (\x,.425) {$d_{\idx}$};
    \fill (\x,0) circle (2.5pt);
    \node[slot] at (\x,-.03) {$\lab$};
  }
  % Schematic weights inside each interval, with the middle terms omitted.
  \foreach \x/\lab/\h in {7.6/{B+\Delta}/.41,9.5/{B+2\Delta}/.30,11.4/{B+3\Delta}/.22}{
    \begin{scope}[shift={(\x,0)}]
      \draw[black!55,line width=1.55pt] (-1.47,0) -- ++(0,\h)
        (-.44,0) -- ++(0,{.8*\h});
      \node[black!65,font=\scriptsize] at (-.955,{.44*\h}) {$\cdots$};
      \draw[->,>=stealth,black!80,line width=.52pt] (-1.43,.53)
        .. controls (-1.00,.99) and (-.22,.91) .. (-.025,.145);
      \draw[axis,fill=white] (0,0) circle (2.55pt);
      \node[slot] at (0,-.03) {$\lab$};
    \end{scope}
  }
  % Compare the two weighted sums, not individual prefixes.
  \draw[guide] (-.37,-.61) -- (-.37,-.74) -- (6.04,-.74) -- (6.04,-.61);
  \draw[guide] (7.08,-.61) -- (7.08,-.74) -- (12.2,-.74) -- (12.2,-.61);
  \node at (2.85,-1.46) {$\displaystyle\frac1B\sum_{\ell=1}^J c_\ell d_{\ell \Delta}$};
  \node at (6.565,-1.46) {$\displaystyle\approx$};
  \node at (9.64,-1.46) {$\displaystyle\sum_{n>J}\frac{d_{n\Delta}}{\Delta n(n-1)}$};
\end{tikzpicture}
\caption{The arrows move the weights in gray to the right endpoints.
The signed sum over $J$ prefixes approximates the resulting infinite sum.}
\label{fig:tail-endpoints}
\end{figure}
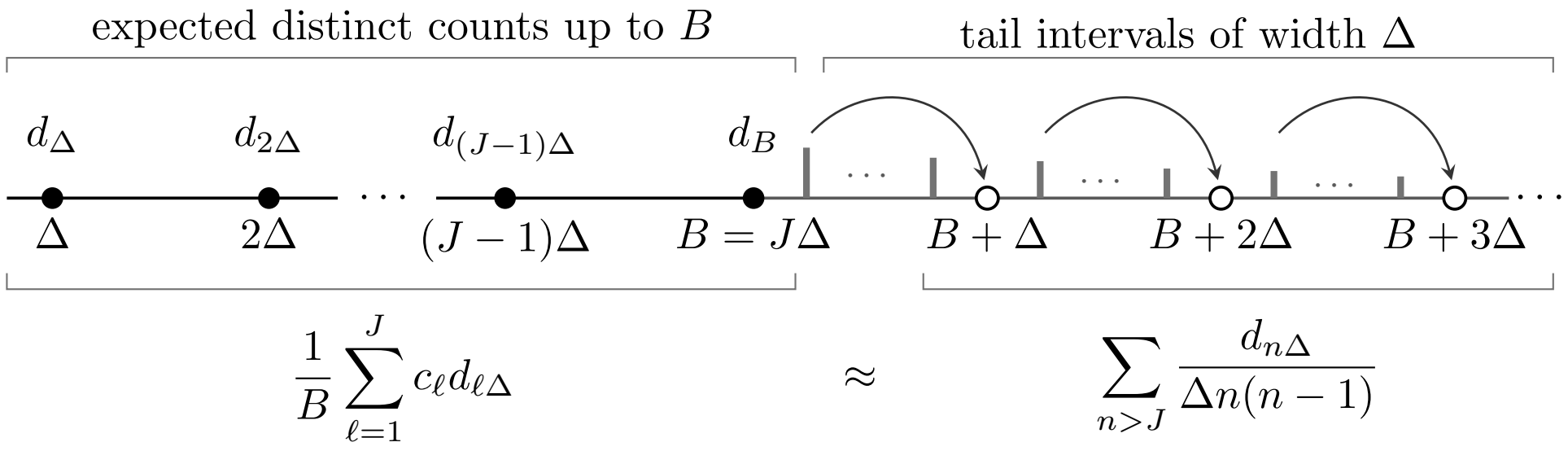

\paragraphhead{Error from using right endpoints.}
Put $y_i=(1-p_i)^\Delta$.
Symbol $i$ appears by time $n\Delta$ with probability $1-y_i^n$, so
$d_{n\Delta}=\sum_{i=1}^k(1-y_i^n)$. The weights in tail interval $(n-1)\Delta<t\le n\Delta$
telescope to $1/[(n-1)\Delta]-1/(n\Delta)=1/[\Delta n(n-1)]$.
Replacing $d_t$ by $d_{n\Delta}$ on each interval gives
\[
 \sum_{n>J}\frac{d_{n\Delta}}{\Delta n(n-1)}
 =\frac1B\sum_{i=1}^k\Psi_J(y_i),\qquad
 \Psi_J(y)=J\sum_{n>J}\frac{1-y^n}{n(n-1)} .
\]
Since $d_t$ is nondecreasing and $d_t\le k$, the excess satisfies
\[
 0\le \frac1B\sum_i\Psi_J(y_i)-\mathcal R(p,B)
 \le\sum_{n>J}\frac{d_{n\Delta}-d_{(n-1)\Delta}}{\Delta n(n-1)}
 \le\frac{k-d_B}{B(J+1)} .
\]

\paragraphhead{Polynomial approximation error for one symbol.}
For any integer $J\ge1$, set $f(x)=x\log x$. The identity
$\sum_{n\ge2}y^n/[n(n-1)]=y+f(1-y)$ gives
\[
 \Psi_J(y)=A_J(y)-Jf(1-y),\qquad
 A_J(y)=1-Jy+J\sum_{n=2}^J\frac{y^n}{n(n-1)} .
\]
Since $\deg A_J\le J$, it suffices to approximate $f(1-y)$.
We derive the Chebyshev expansion of \citet[Proposition~3.1]{WBS2014}
directly in the variable $y$. Write
\[
 2y-1=\cos\theta,\qquad
 \phi_m(y)=T_m(2y-1)=\cos(m\theta),\qquad 0\le\theta\le\pi ,
\]
where $T_m$ is the Chebyshev polynomial of the first kind.
In these coordinates, a cosine of frequency $m$ is a polynomial of
degree $m$ in $y$, with $\|\phi_m\|_\infty=1$.

For $0<\theta\le\pi$, we have $1-y=|1-e^{i\theta}|^2/4$. Taking real
parts in $-\log(1-z)=\sum_{j\ge1}z^j/j$ at $z=re^{i\theta}$ and letting
$r\uparrow1$ gives
\[
 \log(1-y)=-2\log2-2\sum_{j\ge1}\frac{\cos(j\theta)}j .
\]
The series converges by Dirichlet's test, so Abel's theorem justifies
the limit. Multiplication by $1-y=(1-\cos\theta)/2$ mixes neighboring
frequencies, since
$2\cos\theta\cos(j\theta)=\cos((j-1)\theta)+\cos((j+1)\theta)$.
Thus for $m\ge2$ the coefficient of $\cos(m\theta)$ in $f(1-y)$ is
\[
 a_m=\frac1{2(m-1)}-\frac1m+\frac1{2(m+1)}
     =\frac1{(m-1)m(m+1)} .
\]
The constant term and the first cosine term combine into an affine
function $u(y)$ since $\cos\theta=2y-1$. Thus
\[
 f(1-y)=u(y)+\sum_{m=2}^\infty a_m\phi_m(y).
\]
The series now converges uniformly since $\sum_{m\ge2}a_m<\infty$.
Continuity therefore extends the identity to $y=1$.

\hypertarget{prefix-mode-residual}{}To use the prefix basis with
$\sum_\ell c_\ell=1$, we need $P_J(1)=0$ and $P_J(0)=1$.
The polynomial $A_J$ already has these values. Thus the approximation
to $f(1-y)$ must vanish at both endpoints. Let
$(\mathcal Lg)(y)=(1-y)g(0)+yg(1)$ be the line through the endpoint
values of $g$. Applying $I-\mathcal L$ to the series leaves $f(1-y)$
unchanged and removes the affine term $u$. Truncating the corrected
series at $J$ gives, with $Q_J=\sum_{m=2}^J a_m\phi_m$,
\[
 \begin{aligned}
 P_J&=A_J-J(Q_J-\mathcal L Q_J),\\
 \Psi_J-P_J&=-J\sum_{m>J}a_m(\phi_m-\mathcal L\phi_m).
 \end{aligned}
\]
The tail sum telescopes.
\hypertarget{prefix-mode-sum}{}\[
 a_m=\frac12\left(\frac1{(m-1)m}-\frac1{m(m+1)}\right),\qquad
 \sum_{m>J}a_m=\frac1{2J(J+1)} .
\]
Both $\phi_m$ and its endpoint line are bounded by one in absolute
value. Hence
\[
 \|\Psi_J-P_J\|_\infty\le 2J\sum_{m>J}a_m
 =\frac1{J+1}.
\]

\paragraphhead{From the polynomial to prefix weights.}
Since $P_J(1)=0$ and $P_J(0)=1$, taking $c_\ell=-[y^\ell]P_J$ gives
$P_J(y)=\sum_{\ell=1}^Jc_\ell(1-y^\ell)$, including $P_1(y)=1-y$.
Here $[y^\ell]P_J$ denotes the coefficient of $y^\ell$ in $P_J$.

\paragraphhead{\hypertarget{monomial-norm}{Size and denominator of the correction coefficients.}}
The uniform error controls the bias, but the variance bound in
\eqref{uni:block-variance} uses $\sum_\ell|c_\ell|$. To pass from one norm
to the other, let $\ell_j$ be the Lagrange basis at the increasing Chebyshev extrema
$x_j=[u+v-(v-u)\cos(j\pi/J)]/2$ on $[u,v]$, $0\le j\le J$.
For $z<u$, the product formula gives $\operatorname{sgn}\ell_j(z)=(-1)^j$.
The polynomial $T_J((u+v-2x)/(v-u))$ takes these values at the nodes, so
interpolation gives
\hypertarget{exterior-interpolation}{}\[
 \sum_{j=0}^J|\ell_j(z)|=\sum_{j=0}^J(-1)^j\ell_j(z)
 =T_J\!\left(\frac{u+v-2z}{v-u}\right).
\]
On $[0,1]$ the roots of each $\ell_j$ are nonnegative, so its absolute
coefficients sum to $|\ell_j(-1)|$. Interpolating any polynomial $P$ of
degree at most $J$ and applying the identity at $z=-1$ gives
\begin{equation}\label{uni:monomial-norm}
 \sum_{m=0}^J|[y^m]P|\le T_J(3)\|P\|_{\infty,[0,1]} .
\end{equation}
The defining sum gives $0\le\Psi_J\le1$, so $\|P_J\|_\infty\le3/2$.
Since $2T_J(3)=(3+\sqrt8)^J+(3-\sqrt8)^J\le6^J$,
$\sum_\ell|c_\ell|\le6^J$.
The recurrence $T_{m+1}(x)=2xT_m(x)-T_{m-1}(x)$ gives integer
coefficients after substituting $x=2y-1$. Both $n(n-1)$ and
$(m-1)m(m+1)$ in the stated ranges divide $(J+1)!$. Hence
$(J+1)!P_J$ has integer coefficients, and $c_\ell\in\frac1{(J+1)!}\mathbb Z$.

\paragraphhead{Combining the two errors.}
By~\eqref{uni:curve} and~\eqref{uni:w},
\[
 \begin{aligned}
 \left|-1+\sum_{t=2}^B w_t d_t-H(p)\right|
 &=\left|\frac1B\sum_{\ell=1}^J c_\ell d_{\ell \Delta}-\mathcal R(p,B)\right|\\
 &\le\frac{k}{B}\|\Psi_J-P_J\|_\infty+\frac{k-d_B}{B(J+1)}
 \le\frac{2k}{B(J+1)} ,
 \end{aligned}
\]
where $\sum_\ell c_\ell d_{\ell \Delta}=\sum_iP_J(y_i)$ since
$d_{\ell \Delta}=\sum_i(1-y_i^\ell)$.
\end{namedproof}

\subsection{Counting distinct symbols with three-slot tables}\label{app:counter-proof}
\paragraphhead{Sampling at a fixed rate.}
Fix $X_{1:t}$ and take expectations over the hash seeds.
Let $K=2^{\lceil\log_2 k\rceil}$ and let $U$ be a power of two with
$D_t\le U\le K$. At scale $a$ in Section~\ref{sec:estimator-resources},
we use $U=U_a=\min\{2a,K\}$ and $b=b_a$ tables.
In one table, each symbol has a uniform rank in $\{0,\ldots,K-1\}$
that stays fixed throughout the block. Let $N_\tau$ count the distinct
symbols with rank below $K\tau$. Throughout this subsection, $\tau$
ranges over $1/U,1/(2U),\ldots,1/K$. At each fixed rate, uniformity
gives $\E[N_\tau/\tau]=D_t$.
The initial count at rate $1/U$ has mean $D_t/U\le1$.

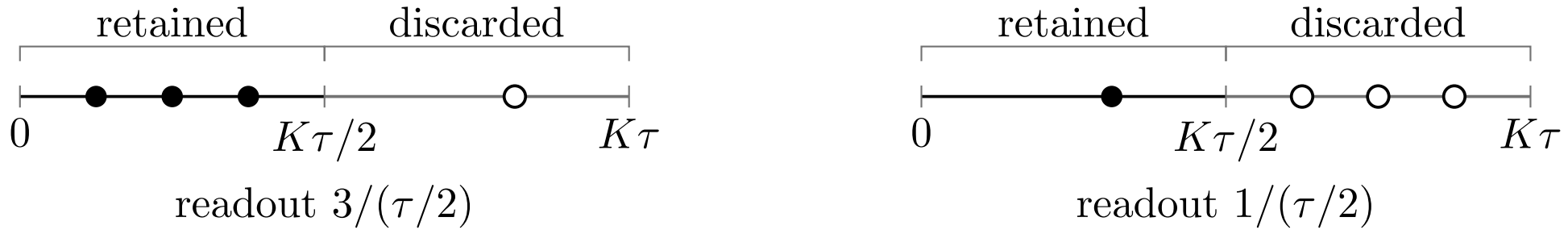
\begin{figure}[!htb]
\centering
\begin{tikzpicture}[x=1cm,y=1cm,font=\small,inner sep=1pt,
    guide/.style={black!55,line width=.4pt},
    axis/.style={line width=.7pt}]
  \foreach \offset/\numout in {0/3,7.4/1}{
    \begin{scope}[shift={(\offset,0)}]
      \foreach \x/\lab in {0/retained,2.5/discarded}{
        \draw[guide] (\x,.29) -- ++(0,.12) -- ++(2.5,0) -- ++(0,-.12);
        \node[above] at ({\x+1.25},.45) {\lab};
      }
      \draw[axis] (0,0) -- (2.5,0);
      \draw[axis,black!55] (2.5,0) -- (5,0);
      \foreach \x/\lab in {0/0,2.5/{K\tau/2},5/{K\tau}}{
        \draw[guide] (\x,-.09) -- (\x,.09);
        \node[below] at (\x,-.14) {$\lab$};
      }
      \node at (2.5,-.90) {readout $\numout/(\tau/2)$};
    \end{scope}
  }
  \foreach \x in {.625,1.25,1.875}{
    \fill (\x,0) circle (2.5pt);
    \draw[axis,fill=white] ({9.9+\x},0) circle (2.5pt);
  }
  \draw[axis,fill=white] (4.0625,0) circle (2.5pt);
  \fill (8.9625,0) circle (2.5pt);
\end{tikzpicture}
\caption{Halving the rate at $N_\tau=4$. Swapping halves preserves the law.
The retained counts (filled circles) give mean readout
$(6/\tau+2/\tau)/2=4/\tau$.}
\label{fig:table-halving}
\end{figure}

\paragraphhead{Adaptive sampling.}
The final rate depends on the ranks, so unbiasedness at fixed rates
alone is insufficient.
\citet[Proposition~1]{Flajolet1990} proved unbiasedness of Wegman's
adaptive sampling rule for independent hash strings.
By time $t$, the table has halved from $\tau$ to $\tau/2$ exactly when
$N_\tau\ge4$. Indeed, the count at a fixed rate never decreases, and
overflow at $\tau$ implies overflow at every larger rate up to $1/U$.
To preserve the mean on overflow, it therefore suffices that the two
halves of $[0,K\tau)$ have the same expected count given $N_\tau$
(Figure~\ref{fig:table-halving}).

\paragraphhead{Hash functions.}
\hypertarget{prefix-table-hashes}{}On overflow, $N_\tau^2\le4\binom{N_\tau}{3}$,
so three-wise independence suffices to control the second moment.
A uniform random polynomial of degree at most two gives this independence
by interpolation, but it can vanish identically. Adding $z^3$ preserves
three-wise independence and limits each rank to three preimages.
At rate $1/K$, only rank zero qualifies, so the table always fits.

Identify each integer in $\{0,\ldots,K-1\}$ with the element of
$\mathbb F_K$ whose coordinates in a fixed polynomial basis are its
binary digits. Use this encoding for ranks, table indices $u$, and
symbol indices $z=i-1$. To generate $1\le b\le U$ tables
from six field elements, draw independent uniform $\alpha,\beta\in\mathbb F_K^3$
once per block. Table $u\in\{0,\ldots,b-1\}$ uses
\[
 h_u(z)=z^3+\sum_{v=0}^2(\alpha_v+u\beta_v)z^v .
\]
Within a table, $\alpha+u\beta$ is uniform on $\mathbb F_K^3$.
For $1/K<\tau\le1/U$, flipping the bit of value $K\tau/2$ in the
constant coefficient preserves its law and flips the same bit in every
rank. This swaps the two halves of $[0,K\tau)$ and fixes $N_\tau$, so
\begin{equation}\label{uni:halving}
 \E[N_{\tau/2}\mid N_\tau]=N_\tau/2.
\end{equation}
For $u\ne u'$, the map
$(\alpha,\beta)\mapsto(\alpha+u\beta,\alpha+u'\beta)$ is a bijection.
Thus the readouts are pairwise independent on the fixed prefix.

\paragraphhead{First discoveries and changes of rate.}
Start $1\le b\le U$ tables at rate $1/U$ and use them throughout the
block. At time $t$, table $u$ has rate $\tau_u$. Its retained set and
the average readout are
\begin{equation}\label{uni:read}
 A_u=\{x\in\{X_1,\ldots,X_t\}: h_u(x-1)<K\tau_u\},\qquad
 \widehat D_t=\frac1b\sum_{u=0}^{b-1}\frac{|A_u|}{\tau_u}.
\end{equation}
To track the effect of sharing tables across prefixes, fix real weights
$w_1,\ldots,w_t$. Write $T_x$ for the first occurrence of $x$ in
$X=X_{1:t}$, or $\infty$ if absent. Its discovery weight is
$\lambda_{T_x}$, where $\lambda_i=\sum_{j=i}^t w_j$ and $\lambda_\infty=0$.
We include $\lambda_1$ because a table can miss the first symbol even though $D_1=1$.

For one table, let $N_\tau(j)$ count the symbols selected at fixed rate
$\tau$ by time $j$. Halving the rate changes the weighted sum by
\[
 Z_\tau=\sum_{j=1}^t w_j\ind_{\{N_\tau(j)\ge4\}}\Delta_\tau(j),
 \qquad
 \Delta_\tau(j)=\frac{2N_{\tau/2}(j)-N_\tau(j)}{\tau}.
\]
We sum only over rates $\tau>1/K$, since the table always fits at $1/K$.

\begin{lemma}[Variance of weighted prefix counts]\resultanchor\label{uni:threshold-counter}
For the tables above, on any fixed $X$ with $D_t\le U$,
$\E[\widehat D_t\mid X]=D_t$ and $\Var(\widehat D_t\mid X)\le7U^2/(3b)$.
For i.i.d.\ samples with $D_t\le U$ almost surely, $\Var_p D_t\le d_t\le U$ and
\begin{equation}\label{uni:counter}
 \Var_p\widehat D_t
 =\Var_p D_t+\E_p[\Var(\widehat D_t\mid X)]
 \le U+\frac{7U^2}{3b}\le\frac{4U^2}{b}.
\end{equation}
For arbitrary signed weights on the same block,
\begin{equation}\label{uni:weighted-table-variance}
 b\,\Var\!\left(\sum_{j=1}^t w_j\widehat D_j\,\middle|\,X\right)
 =(U-1)\sum_{x=1}^k\lambda_{T_x}^2
   +\sum_{1/K<\tau\le1/U}\E[Z_\tau^2\mid X].
\end{equation}
\end{lemma}
\begin{namedproof}{Proof of Lemma~\ref{uni:threshold-counter}.}
\paragraphhead{Orthogonality across rates.}
For one table with hash $h$ and readouts $V(j)$, the overflow criterion gives
\[
 \sum_{j=1}^t w_j V(j)
 = U\sum_{x=1}^k \lambda_{T_x}\ind_{\{h(x-1)<K/U\}}+\sum_\tau Z_\tau .
\]
The bit flip in~\eqref{uni:halving} reverses $\Delta_\tau(j)$ for every
$j$ and preserves each overflow indicator at $\tau$. It also fixes the
initial selection and all $Z_{\tau'}$ with $\tau'>\tau$. Thus each $Z_\tau$
is centered and orthogonal to the initial sum and all coarser increments.

The initial sum has mean $\sum_j w_jD_j$. Its selection indicators
are pairwise independent, each with variance $(U-1)/U^2$.
The seed-pair bijection gives pairwise independence of the entire
table trajectories given $X$. Averaging therefore preserves the mean
and divides the variance by $b$, proving~\eqref{uni:weighted-table-variance}.

\paragraphhead{One prefix.}
For $w_t=1$ and all other weights zero, the first term of~\eqref{uni:weighted-table-variance}
is $(U-1)D_t$.
Since $|\Delta_\tau(t)|\le N_\tau(t)/\tau$ and
$n^2\ind_{\{n\ge4\}}\le4\binom n3$, three-wise independence gives
\[
 \E[Z_\tau^2\mid X]\le4\tau^{-2}\E\!\left[\binom{N_\tau(t)}3\,\middle|\,X\right]
 =4\binom{D_t}3\tau .
\]
Summing the rates gives at most $2/U$, so
$b\,\Var(\widehat D_t\mid X)\le (U-1)D_t+8\binom{D_t}3/U\le7U^2/3$.

\paragraphhead{Sampling variance.}
For i.i.d.\ samples the presence indicators of distinct
symbols $i,j$ have covariance
$(1-p_i-p_j)^t-(1-p_i)^t(1-p_j)^t\le0$. Thus $\Var_p D_t\le d_t\le U$,
and total variance gives~\eqref{uni:counter}.
\end{namedproof}

For relative-error distinct counting, \citet{KNW2010} obtain optimal memory bounds.
\citet[Algorithm~3]{Karayel2025} give a fixed-capacity distinct counter with an unbiased estimate on every stream.

\subsection{Block allocation and sample complexity}\label{app:integer-allocation}
Fix $r\in[k]$ and let $\varepsilon_{\mathrm w}\in\{2^{-j}:j=1,2,\ldots\}$ denote
the working accuracy. Algorithm~\ref{alg:weighted-counts} uses all scales.
Algorithm~\ref{alg:clock} uses the same allocation on a subset of scales,
so we bound the variance and sample cost for every subset.

\paragraphhead{Tables per block.}
Recall $K=2^{\lceil\log_2 k\rceil}$ and $U_a=\min\{2a,K\}$. A rank below $K/U_a$
takes $\ell_a=\log_2(K/U_a)$ bits. The table count in
Section~\ref{sec:estimator-resources} satisfies
\begin{equation}\label{uni:parameters}
 b_a=\min\!\left\{U_a,\left\lceil r\sqrt{U_a/K}\right\rceil\right\},
 \qquad b_a(1+\ell_a)\le \tfrac32 r+1+\ell_a .
\end{equation}
Indeed, $\sqrt{U_a/K}=2^{-\ell_a/2}$ and $(1+\ell)2^{-\ell/2}\le3/2$
for every integer $\ell\ge0$. This choice gives $1\le b_a\le\min\{U_a,r\}$.
For the variance bound~\eqref{uni:counter}, the two cases in the minimum give
\[
 U_a^2/b_a\le\max\{U_a,\sqrt K\,U_a^{3/2}/r\}\le K^2/r .
\]

\paragraphhead{\hypertarget{exact-prefix-parameters}{}Degree and block length.}
Set $J=\max\{j\in\{1,2,4,\ldots\}:j\,6^j\le8\sqrt r\}$ and
$B=32K/(\varepsilon_{\mathrm w} J)$. Degree one is feasible and $2J$ fails the test, so
\[
 6^J\le8\sqrt r<2J\,6^{2J}\le12^{2J},\qquad
 J\asymp1+\log r,\qquad B\asymp\frac{k}{\varepsilon_{\mathrm w}(1+\log r)} .
\]
Both $J$ and $B$ are powers of two, and $J^2\le16r/9\le16K/9$ gives
$B\ge\max\{2J,\sqrt k\}$.
Lemma~\ref{uni:weights} bounds the bias by $2k/[B(J+1)]\le\varepsilon_{\mathrm w}/4$.
For $n_a\ge64$, the signed correction in~\eqref{uni:block-variance}
has standard deviation at most
\[
 \frac{K}{4B\sqrt r}\sum_{\ell=1}^J|c_\ell|
 \le\frac{\varepsilon_{\mathrm w} J\,6^J}{128\sqrt r}\le\frac{\varepsilon_{\mathrm w}}{16}.
\]
This bound holds for every subset of the scales since it uses absolute weights.

\paragraphhead{\hypertarget{real-block-allocation}{}Blocks per scale.}
It remains to make the standard deviation of the base sum at most $\varepsilon_{\mathrm w}/16$.
Recall $e_a=U_a/\sqrt{a b_a}$. For positive real block counts $x_a$,
Cauchy--Schwarz gives
\[
 \underbrace{\left(2\sum_a a x_a\right)}_{\text{sample cost}}
 \underbrace{\left(\sum_a\frac{e_a^2}{a x_a}\right)}_{\text{base variance bound}}
 \ge 2\left(\sum_a e_a\right)^2 .
\]
Equality holds exactly when the sample cost $2a x_a$ at each scale is
proportional to $e_a$. Setting the variance bound to $(\varepsilon_{\mathrm w}/16)^2$
then gives the least-cost choice
$x_a=(16/\varepsilon_{\mathrm w})^2(\sum_{a'}e_{a'})e_a/a$.

To avoid summing square roots, set $G=(1+\log_2 K)^2+K/r$.
For $a<K$, we have $U_a=2a$. For $a\ge K$, we have $U_a=K$ and $b_a=r$.
Since $a$ doubles, \eqref{uni:parameters} gives two geometric sums,
\[
 \begin{aligned}
 \sum_a e_a
 &\le \sqrt2\log_2 K+\sqrt{K/r}
 \left(2^{3/4}\sum_{a<K}(a/K)^{1/4}
                  +\sum_{a\ge K}(K/a)^{1/2}\right)\\
 &\le \sqrt2\log_2 K+\sqrt{K/r}
 \left(\frac{2^{3/4}}{2^{1/4}-1}+\frac1{1-2^{-1/2}}\right)
 \le16\sqrt G .
 \end{aligned}
\]
Replacing $\sum_a e_a$ in $x_a$ by $16\sqrt G$, we round up and add $64$
blocks per scale for the correction. The base sum uses all blocks. Set
\begin{equation}\label{uni:repetitions}
 n_a=64+\left\lceil\frac{2^{12}\sqrt G\,e_a}{a\varepsilon_{\mathrm w}^2}\right\rceil,\qquad
 M_\star=2^{17}(B+G/\varepsilon_{\mathrm w}^2),\qquad Q=8\lceil M_\star\rceil/\varepsilon_{\mathrm w} .
\end{equation}

\paragraphhead{Variance and sample cost on any set of scales.}
For any set $\mathcal I$ of scales, let $H^\circ_{\mathcal I}$ be the sum
in~\eqref{uni:block-estimate} restricted to $\mathcal I$, without the constant $-1$.
Use independent blocks. At scale $a$, fix the number of readouts per prefix
to be at least $b_a$ and let $\widehat D_t$ be their average. Suppose that, given the
prefix, these readouts are pairwise independent, each with mean $D_t$ and
variance at most $vU_a^2$. Then~\eqref{uni:repetitions} gives
\begin{equation}\label{uni:allocation}
 \operatorname{sd}_p(H^\circ_{\mathcal I})\le\frac{\sqrt{1+v}\,\varepsilon_{\mathrm w}}{16},
 \qquad \sum_{a\in\mathcal I}2a n_a\le M_\star .
\end{equation}
\begin{namedproof}{Proof of~\eqref{uni:allocation}.}
For both tables (Lemma~\ref{uni:threshold-counter}) and flags
(Lemma~\ref{tiny:subset}), averaging reduces only the conditional variance.
Since $\Var_p D_t\le U_a$ and $b_a\le U_a$, we have
$\Var_p\widehat D_t\le U_a+vU_a^2/b_a\le(1+v)U_a^2/b_a$.
Replacing $2U_a/\sqrt{b_a}$ by $\sqrt{1+v}\,U_a/\sqrt{b_a}$ in the proof
of~\eqref{uni:block-variance} scales both terms by $\sqrt{1+v}/2$.
Before rescaling, the correction contributes at most $\varepsilon_{\mathrm w}/16$.
For the squared base term and the sample cost, respectively, we have
\[
 \begin{aligned}
 \sum_{a\in\mathcal I}\frac{e_a^2}{a n_a}
 &\le\frac{\varepsilon_{\mathrm w}^2}{2^{12}\sqrt G}\sum_a e_a
 \le (\varepsilon_{\mathrm w}/16)^2,\\
 \sum_{a\in\mathcal I}2a n_a
 &\le130(B-1)+\frac{2^{13}\sqrt G}{\varepsilon_{\mathrm w}^2}\sum_a e_a\le M_\star ,
 \end{aligned}
\]
using $\sum_a e_a\le16\sqrt G$. Hence the standard deviation is at most
$(\sqrt{1+v}/2)(2\varepsilon_{\mathrm w}/16)$.
The factor $130$ accounts for $64$ extra blocks
and rounding at each scale, since $\sum_a a=B-1$.
\end{namedproof}

\subsection{Rounding error and working memory}\label{app:bit-budget}
Algorithm~\ref{alg:weighted-counts} implements~\eqref{uni:block-estimate} with
six independent uniform field elements per block ($6\log_2K$ fair bits).
In the next two lemmas, $r\in[k]$ and
$\varepsilon_{\mathrm w}=2^{\lfloor\log_2\varepsilon\rfloor}$.

\begin{algorithm2e}[H]
\DontPrintSemicolon
\caption{Weighted prefix estimator}\label{alg:weighted-counts}
\KwIn{Alphabet size $k$, memory parameter $r$, accuracy $\varepsilon$.}
Set $\varepsilon_{\mathrm w}\gets 2^{\lfloor\log_2\varepsilon\rfloor}$ and $K\gets 2^{\lceil\log_2 k\rceil}$.
Choose $J,B$ as in Appendix~\ref{app:integer-allocation} and $Q$ by~\eqref{uni:repetitions}.\;
Set $D=(J+1)!$. Compute and store the signed integers $Dc_1,\ldots,Dc_J$
as in Appendix~\ref{app:chebyshev}, with shared denominator $D$. Set $Z=-Q$.\;
\For{$a=1,2,4,\ldots,B/2$}{
 Set $U_a=\min(2a,K)$ and compute $b_a,n_a$ for this scale by~\eqref{uni:parameters} and~\eqref{uni:repetitions}.\;
 \For{$j=1,\ldots,n_a$}{
 Initialize $b_a$ empty tables at rate $1/U_a$ using fresh hash seeds as in Appendix~\ref{app:counter-proof}.\;
 \For{$t=1,\ldots,2a$}{
  Read one sample and update all the tables.\;
  \If{$t>a$}{Add $\lfloor Q w_t\widehat D_t/n_a\rfloor$ to $Z$ using~\eqref{uni:w} and~\eqref{uni:read}.\;}}}}
\KwRet{$\widehat H=Z/Q$.}
\end{algorithm2e}

\begin{samepage}
\begin{lemma}[Rounding error]\resultanchor\label{uni:rounding}
On every run of Algorithm~\ref{alg:weighted-counts}, the output $\widehat H$
and the unrounded estimate $H^\circ$ in~\eqref{uni:block-estimate} satisfy
$0\le H^\circ-\widehat H\le\varepsilon_{\mathrm w}/16$.
\end{lemma}
\end{samepage}
\begin{namedproof}{Proof of Lemma~\ref{uni:rounding}.}
\hypertarget{rounding-remark}{}The initial value $Z=-Q$ represents $-1$ exactly.
For $a<t\le2a$, the accumulator adds $\lfloor Qx\rfloor$ for
$x=w_t\widehat D_t/n_a$. Since $0\le x-\lfloor Qx\rfloor/Q<1/Q$
for either sign of $x$, the $a$ updates per block give
\[
 0\le H^\circ-\widehat H
 \le\frac{\sum_a a n_a}{Q}=\frac{N}{2Q}
 \le\frac{\varepsilon_{\mathrm w}}{16}
\]
by $N\le M_\star$ and $Q=8\lceil M_\star\rceil/\varepsilon_{\mathrm w}$
in~\eqref{uni:repetitions}--\eqref{uni:allocation}.
\end{namedproof}

\begin{samepage}
\begin{lemma}[Working memory]\resultanchor\label{uni:workspace}
Algorithm~\ref{alg:weighted-counts} uses $O(r+\log(k/\varepsilon_{\mathrm w}))$ bits
of working memory, including the hash seeds and temporary registers.
\end{lemma}
\end{samepage}
\begin{namedproof}{Proof of Lemma~\ref{uni:workspace}.}
Blocks run sequentially, so the table storage is the maximum over
scales. We store the coefficients once and reuse the registers across blocks. As in Section~\ref{sec:estimator-resources}, we show
\[
 S\lesssim
 \underbrace{\max_a b_a(1+\log(K/U_a))}_{\text{tables}}
 +\underbrace{J^2\log(J+1)}_{\text{coefficients}}
 +\underbrace{\log(k/\varepsilon_{\mathrm w})}_{\text{seeds and registers}}
 \lesssim r+\log(k/\varepsilon_{\mathrm w}).
\]

\paragraphhead{Tables.}
At scale $a$, every retained rank is below $K/U_a$ and takes
$\ell_a=\log_2(K/U_a)$ bits. Since the cubic hash function has at most three
preimages per rank, two more bits specify the preimage in increasing
order or mark the slot empty. Each table also stores the number of
halvings $\log_2(1/(U_a\tau_u))\in\{0,\ldots,\ell_a\}$. Thus
\[
 b_a\left[3(\ell_a+2)+\lceil\log_2(\ell_a+1)\rceil\right]
 \lesssim b_a(1+\ell_a)\lesssim r+\log K
\]
by~\eqref{uni:parameters}.

\paragraphhead{Correction coefficients.}
With $D=(J+1)!$, compute $DP_J$ once and store $Dc_\ell=-[y^\ell]DP_J$.
Appendix~\ref{app:chebyshev} gives integer coefficients throughout the computation
\[
 DP_J=DA_J-J(DQ_J-\mathcal L(DQ_J)),\qquad
 DQ_J=\sum_{m=2}^J(Da_m)\phi_m .
\]
By~\eqref{uni:monomial-norm}, the absolute coefficients of $\phi_m$ sum to at most
$T_m(3)\le6^m$. The recurrence $\phi_{m+1}=(4y-2)\phi_m-\phi_{m-1}$ needs
only two consecutive polynomials and a running sum. The
\hyperlink{prefix-mode-sum}{tail sum in Appendix~\ref*{app:chebyshev}}
at $J=1$ gives $\sum_{m\ge2}a_m=1/4$, so all intermediate coefficients
have magnitude $O(JD\,6^J)$. The bit cost is
\[
 O(J)\cdot O(\log D+J)=O(J^2\log(J+1))=O(r),
\]
where the last step uses $J\,6^J\le8\sqrt r$.

\paragraphhead{Seeds and registers.}
The six field elements shared by all tables, the current sample, and
a temporary slot for the fourth symbol take $O(\log K)$ bits in total.
The same memory suffices to compute the preimage index by scanning smaller
symbols, perform field arithmetic, and find an irreducible modulus by
trial division.

\emph{Integer parameters.}
Test successive powers of two $j$ until $j^2\,36^j>64r$. The last accepted value
is $J$. Squaring the expressions under the ceilings in~\eqref{uni:parameters}
and~\eqref{uni:repetitions} gives two integer comparisons. Choose the least
positive integers $b$ and $m$ satisfying the respective inequalities
\[
 Kb^2\ge r^2 U_a,\qquad
 a^3 b_a\varepsilon_{\mathrm w}^4 m^2\ge 2^{24}G U_a^2 ,
\]
setting $b_a=\min\{U_a,b\}$ before the second test and $n_a=64+m$ afterwards.
Since $2J=O(1+\log r)$ and $B,M_\star,Q$ are polynomial in $K/\varepsilon_{\mathrm w}$,
these tests and all loop counters use $O(\log(k/\varepsilon_{\mathrm w}))$ bits after clearing
the denominators of $G$ and $\varepsilon_{\mathrm w}$.

\emph{Accumulator updates.}
By~\eqref{uni:read}, $b_a\widehat D_t=\sum_u|A_u|/\tau_u$ is an integer in
$[0,3b_aK]$. By~\eqref{uni:w}, $DBt(t-1)w_t$ is also an integer. Thus
\[
 \left\lfloor\frac{Qw_t\widehat D_t}{n_a}\right\rfloor=
 \left\lfloor
 \frac{Q\,\bigl[DBt(t-1)w_t\bigr]\,\bigl[b_a\widehat D_t\bigr]}
      {DBt(t-1)n_a b_a}
 \right\rfloor .
\]
The division uses $O(\log D+\log(k/\varepsilon_{\mathrm w}))$ temporary bits.
The $O(\log D)$ bits fit in the memory freed by the polynomial recurrence.
Finally, $6^J/B\le\varepsilon_{\mathrm w}\sqrt r/(4K)$ gives $|w_t|\le1$, so
$|Z|\le Q+N(3QK+1)$ throughout. The accumulator and remaining registers
therefore use $O(\log(k/\varepsilon_{\mathrm w}))$ bits.
\end{namedproof}

\section{Sample lower bounds}\label{app:lower-bounds}

Fix $0<\varepsilon\le\varepsilon_0=1/48$ and $S\ge0$.
We prove the bounds for any sequence of updates on at most $2^S$ states.
Let $\Xi$ be a random tape independent of the experiment. For each tape,
the initial state, update maps and decoder are common to all input laws.
Each update depends only on the previous state and the current sample.
We include $\Xi$ in the final observation. This covers~\eqref{model:updates}
and allows us to compose different numbers of updates between successive
tail samples.

\begin{namedproof}{Proof of Theorem~\ref{lower:memory}.}
\phantomsection\label{proof:memory}For $S=0$, the output has the same law for a point mass
and the uniform distribution, yet their entropies differ by $\log k>2\varepsilon$.
Assume $S\ge1$. We prove the rare-symbol bound first. Whenever the paired
test is needed, this bound already implies $N\gtrsim k$.

\paragraphhead{(i) Rare symbols with matching moments.}
For large $k$, Lemma~\ref{small:tail-test} with $g=k-2$ gives two priors
on $q\in\Delta_{k-1}$. For any $S$-bit algorithm using at most $m_0\asymp k/L_s$
samples from $q$, the laws of the final state and tape under
these priors are within $1/100$ in TV.

\emph{Entropy separation after dilution.}
Set $t=\varepsilon/\varepsilon_0$.
Adding a new symbol $\star$ of mass $1-t$ gives $p=(1-t,tq)$ with
$H(p)=h_2(t)+tH(q)$ by Definition~\ref{def:uniform-tail}.
For $c_j=\E_j H(q)$ and $b_j=h_2(t)+tc_j$, Lemma~\ref{small:tail-test}
and $t\varepsilon_0=\varepsilon$ give
\[
 b_0-b_1>\tfrac94\varepsilon,\qquad
 \Pr_j(|H(p)-b_j|\le\varepsilon/10)\ge\tfrac{39}{40}.
\]
On the typical event for prior $j$, an $\varepsilon$-accurate estimate
lies within $11\varepsilon/10<(b_0-b_1)/2$ of $b_j$.
For $\widetilde{\mathsf P}_j=\mathcal L_j(M_N,\Xi)$ under the diluted prior,
Fact~\ref{lower:two-point} and~\eqref{lower:guarantee} therefore give
\[
 \hypertarget{prior-test-probability}{}
 \TV(\widetilde{\mathsf P}_0,\widetilde{\mathsf P}_1)
 \ge 2\cdot\tfrac{39}{40}\cdot\tfrac23-1=\tfrac3{10}.
\]

\emph{Counting the tail samples.}
The set $U$ of tail positions is independent of $q$ and $\Xi$, with
$T=|U|\sim\Bin(N,t)$. Fix $U$ of size $m$. For each tape $\Xi$,
simulate the estimator on $m$ reports from $q$. Compose the leading $\star$
updates with initialization and each subsequent run of $\star$ updates
with the preceding report update. This preserves all time indices,
uses at most $2^S$ states, and ends at $M_N$ even for $m=0$.
For $m\le m_0$, Lemma~\ref{small:tail-test} bounds the TV distance
between the two laws of $(M_N,\Xi)$ by $1/100$. Averaging over the
common law of $U$ gives
\[
 \begin{aligned}
 \TV(\widetilde{\mathsf P}_0,\widetilde{\mathsf P}_1)
 &\le \E_U\TV(\widetilde{\mathsf P}_0(\cdot\mid U),
               \widetilde{\mathsf P}_1(\cdot\mid U))\\
 &\le\tfrac1{100}+\Pr(T>m_0)
 \le\tfrac1{100}+\frac{Nt}{m_0}.
 \end{aligned}
\]
Comparing the bounds gives
\[
 \hypertarget{rare-sample-lower}{}
 N\ge\left(\tfrac3{10}-\tfrac1{100}\right)\frac{m_0}{t}
 \gtrsim\frac{k}{\varepsilon L_s}.
\]
For bounded $k$, Lemma~\ref{lower:mass-lemma} suffices since
$L_k^2/\varepsilon^2\gtrsim k/(\varepsilon L_s)$.

\paragraphhead{(ii) Within-pair correlations.}
If $\varepsilon\ge L_s/s$, then $k/(s\varepsilon^2)\le k/(\varepsilon L_s)$
and the proof is complete. Otherwise the first test gives
\[
 N\gtrsim\frac{k}{\varepsilon L_s}\ge\frac{ks}{L_s^2}\gtrsim k,
 \qquad
 \frac{L_s^2}{s}\le\sup_{x\ge1}\frac{(1+\log x)^2}{x}=\frac4e .
\]
Thus, for $d=\lfloor k/2\rfloor\ge k/3$, we have $1+N/d\lesssim N/k$.

\emph{Entropy separation.}
Take $t=1$ in Definition~\ref{def:uniform-tail}. Draw independent fair signs $Z_i$
once and sample $(I_u,B_u)$ i.i.d.\ from $q_{a,Z}$ given $Z$.
The signs merely permute the symbols, so $H(q_{a,Z})=\log d+\varphi(a)$.
Take $a_1=1/2$ and $a_0=a_1-8\varepsilon\ge1/3$.
Then
\[
 -\varphi'(a)=\tfrac12\log\frac{1+a}{1-a}\ge a\ge\tfrac13
 \quad(a_0\le a\le a_1),\qquad
 \varphi(a_0)-\varphi(a_1)\ge\tfrac83\varepsilon>2\varepsilon .
\]
\emph{Fisher information after disclosure.}
Let $P_a$ be the law of $O=(M_N,I_{1:N},Z,\Xi)$. We reveal the indices
and signs only to the decoder, which can ignore them. Averaging~\eqref{lower:guarantee}
over $Z$ preserves the success probability since the entropies are fixed.

With the signs hidden, $B_u$ is fair and
$\E_a[B_uB_v\mid I_u,I_v]=a^2\ind_{\{I_u=I_v\}}$ for $u\ne v$.
After disclosure, even a single retained side is informative since
$\E_a[Z_{I_u}B_u\mid I_{1:N},Z]=a$. Lemma~\ref{app:pair-information}
gives $\FI_a(O)\le CS(1+N/d)$. As $N\gtrsim k$,~\eqref{lower:test-tv} yields
\[
 \tfrac13\le\TV(P_{a_0},P_{a_1})
 \le\tfrac{a_1-a_0}2\sup_{a\in[a_0,a_1]}\sqrt{\FI_a(O)}
 \le4\varepsilon\sqrt{CS(1+N/d)}
 \lesssim\varepsilon\sqrt{SN/k}.
\]
Squaring gives $N\gtrsim k/(S\varepsilon^2)\ge k/(s\varepsilon^2)$.
The maximum of the two lower bounds is at least half their sum.
\end{namedproof}

\subsection{Tail mass and testing inequalities}\label{app:tail-mass-proof}

Theorem~\ref{lower:memory} fixes the total tail mass in each test.
For Lemma~\ref{lower:mass-lemma}, we fix the conditional tail law and
vary its mass.

\begin{namedproof}{Proof of Lemma~\ref{lower:mass-lemma}.}
\phantomsection\label{proof:mass}Use the uniform tail $p_{m,t}$ of
Definition~\ref{def:uniform-tail} with $m=k-1$.
Set $t_0=1/4$ and $t_1=t_0+6\varepsilon/L_k\le1/3$.
Since $2m\ge k$, throughout this interval
$\partial_t H(p_{m,t})=\log((1-t)m/t)\ge\log k\ge2L_k/5$.
Thus the entropy gap is at least $12\varepsilon/5>2\varepsilon$.

Let $C_i=\ind_{\{X_i\ne\star\}}$ and $C=\sum_{i=1}^N C_i$. The likelihood of the full
sequence is $(1-t)^{N-C}(t/m)^C$, so $C\sim\Bin(N,t)$ is sufficient for $t$.
The score and Fisher information of the full sample are
\[
 U_t=\frac{C}{t}-\frac{N-C}{1-t}=\frac{C-Nt}{t(1-t)},\qquad
 \E_t U_t^2=\frac{\Var_t C}{t^2(1-t)^2}
 =\frac{N}{t(1-t)}\le\frac{16N}{3}.
\]
Applying~\eqref{lower:test-tv} to the full sample yields
\[
 \frac13\le\TV(p_{m,t_0}^{\otimes N},p_{m,t_1}^{\otimes N})
 \le \frac{t_1-t_0}{2}\sqrt{\frac{16N}{3}}
 =\frac{\varepsilon\sqrt{48N}}{L_k}.
\]
Squaring gives $N\ge L_k^2/(432\varepsilon^2)$, independently of memory.
\end{namedproof}

The two tests with fixed entropy values use the following inequalities
together in~\eqref{lower:test-tv}. For the rare tail, we use the first
inequality with intervals that account for the randomness of the entropy.

\begin{fact}[Two-point testing]\resultanchor\label{lower:two-point}
Let $P_j$ be the law of $O$ under hypothesis $j\in\{0,1\}$. For any
common randomized decoder $\widehat F$ of $O$ and disjoint intervals $I_0,I_1$,
\[
 \TV(P_0,P_1)\ge\Pr_0(\widehat F\in I_0)+\Pr_1(\widehat F\in I_1)-1 .
\]
If each prior $j$ assigns mass at least $\alpha$ to inputs $p$ with
$\Pr_p(\widehat F\in I_j)\ge\rho$, then $\TV(P_0,P_1)\ge2\alpha\rho-1$.
\end{fact}
\begin{namedproof}{Proof of Fact~\ref{lower:two-point}.}
By data processing, $\TV(P_0,P_1)\ge
\Pr_0(\widehat F\in I_0)-\Pr_1(\widehat F\in I_0)$.
Use disjointness and average the conditional guarantee over each prior.
\end{namedproof}

For the fixed endpoint entropies in~\eqref{lower:test-tv}, take intervals
of radius $\varepsilon$ and $(\alpha,\rho)=(1,2/3)$.

\begin{lemma}[Total variation and Fisher information]\resultanchor\label{lower:fisher-path}
Suppose $O\sim P_a$ has density $f_a$ with respect to a fixed measure. Assume
the densities are positive on a common support and $a\mapsto f_a$ is continuously
differentiable in $L^1$ on $[a_0,a_1]$. With score $U_a=(\partial_a f_a)/f_a$
and Fisher information $\FI_a(O)=\E_a[U_a(O)^2]$,
\[
 \TV(P_{a_0},P_{a_1})\le\tfrac12\int_{a_0}^{a_1}\sqrt{\FI_a(O)}\,da .
\]
\end{lemma}
\begin{namedproof}{Proof of Lemma~\ref{lower:fisher-path}.}
Integration gives $2\TV(P_{a_0},P_{a_1})=\|f_{a_1}-f_{a_0}\|_1
\le\int_{a_0}^{a_1}\|\partial_a f_a\|_1\,da$.
By Cauchy--Schwarz, $\|\partial_a f_a\|_1=\E_a|U_a(O)|\le\sqrt{\FI_a(O)}$.
For the relation between total variation and Hellinger distance and the
representation of Fisher information in terms of square-root densities, see
\citet[Eqs.~(7.22), (7.65), and (7.67)]{PW2025}.
\end{namedproof}

\paragraphhead{\hypertarget{conditional-pinsker}{Conditional Pinsker bound.}}
We use this bound to predict hits
(Appendix~\ref{app:rare-proof}) and to predict signs and sides (Appendix~\ref{app:label-history}).
Let $X_1,\ldots,X_d$ be independent, and let $M$ be a state.
For centered $f_i(X_i)$ of range width at most $L$,
\begin{equation}\label{b:conditional-pinsker}
 \sum_i \E\!\left[\E(f_i(X_i)\mid M,X_{<i})^2\right]
 \le \tfrac{L^2}{2}\sum_i \mathsf{I}(X_i;M\mid X_{<i})
 =\tfrac{L^2}{2}\mathsf{I}(X_{1:d};M).
\end{equation}
For an $S$-bit state, $\mathsf I(X_{1:d};M)\le H(M)\le S\log2$.
We may condition on side information that preserves independence and centering.

\begin{namedproof}{Proof of~\eqref{b:conditional-pinsker}.}
Put $P_i=\mathcal L(X_i)$ and $P_i'=\mathcal L(X_i\mid M,X_{<i})$.
Centering and Pinsker's inequality give
\[
 |\E[f_i(X_i)\mid M,X_{<i}]|^2
 \le L^2\TV(P_i',P_i)^2\le\tfrac{L^2}{2}D_{\mathrm{KL}}(P_i'\|P_i).
\]
By independence, $\mathcal L(X_i\mid X_{<i})=P_i$. Take expectations, sum
over $i$, and apply the chain rule.
\end{namedproof}

\subsection{Moment matching in a rare tail}\label{app:rare-proof}

The priors in the \hyperref[proof:memory]{proof of Theorem~\ref*{lower:memory}}
agree on short sequences of reports. To control longer streams, we bound
the likelihood difference in a single column and then the information
that one state can retain across all columns.

\paragraphhead{The first-hit experiment.}
\hypertarget{dilution-parameters}{}Let $g$ be the number of columns
($g=k-2$ in Theorem~\ref{lower:memory}). Put
\[
 \eta=\frac1{4g},\qquad
 h=\lceil128\log(e+\min\{S,g\})\rceil,\qquad A=(32h)^2,\quad w_*=2A .
\]
Since $h=O(\log(g+1))$, we have $\pi_*=\eta w_*<1/2$ for large $g$.
Under prior $j\in\{0,1\}$, draw $W_1,\ldots,W_g$ once, independently
from $\mu_j$ on $[0,w_*]$. Given these weights, set $\pi_i=\eta W_i$
and generate the hits and first-hit reports as follows.
\[
 (Y_{iu})_{i,u}\mid W_{1:g}\sim\bigotimes_{i,u}\Ber(\pi_i),\qquad
 X_u=\begin{cases}
 \min\{i:Y_{iu}=1\} &\text{if there is a hit},\\
 0 &\text{otherwise}.
 \end{cases}
\]
Thus $X_{1:m}\mid W_{1:g}\sim q^{\otimes m}$ with $q$ as in~\eqref{lower:group-report}.
An algorithm reading rows can compute each report inside its update
without extra states. We compare the laws up to
\[
 m_0:=\left\lfloor\frac{h}{128\pi_*}\right\rfloor\asymp\frac{g}{h},
\]
which is of order $k/L_s$ for $g=k-2$.

\begin{lemma}[Entropy separation and indistinguishability]\resultanchor\label{small:tail-test}
For all sufficiently large $g$ and every $S\ge0$, there are mean-one
laws $\mu_0,\mu_1$ such that, with $c_j=\E_j H(q)$,
\[
 c_0-c_1>\tfrac94\varepsilon_0,
 \qquad
 \Pr_j\bigl(|H(q)-c_j|\le\varepsilon_0/10\bigr)\ge\tfrac{39}{40}
 \quad(j=0,1).
\]
Let $\mathsf P_j$ denote the law of $(M_m,\Xi)$ under prior $j$ for any
$S$-bit algorithm reading the rows. Then
\[
 \TV(\mathsf P_0,\mathsf P_1)\le\tfrac1{100}
 \qquad\text{whenever}\qquad
 m\le m_0 .
\]
\end{lemma}

\begin{namedproof}{Proof of Lemma~\ref{small:tail-test}.}
Use the \hyperref[proof:matched-priors]{priors constructed below}.
Both have mean one, are supported on $\{0\}\cup[1,A]\cup\{w_*\}$,
and put mass $\omega=1/(2w_*)$ at $w_*$. Their difference
$\sigma=\mu_1-\mu_0$ satisfies
\begin{equation}\label{small:gap}
 \int w^\ell\,d\sigma=0\quad(0\le\ell\le h+1),\qquad
 \int w\log w\,d\sigma>\frac14 .
\end{equation}

The gap in $\E_j[W\log W]$ separates the entropies. The matched moments
control the likelihood difference, which we measure relative to the
product law contributed by the shared atom.

\paragraphhead{\phantomsection\label{proof:report}\hypertarget{tail-entropy-concentration}{Entropy separation and concentration.}}
For fixed weights, let $F_i$ be the entropy of the report restricted to
columns $i,\ldots,g$, with outcome $0$ if all miss. A miss at $i$ leaves
the suffix law unchanged. Hence
\[
 F_1=H(q),\qquad F_{g+1}=0,\qquad
 F_i=h_2(\eta W_i)+(1-\eta W_i)F_{i+1}.
\]
Since $W_i$ is independent of $F_{i+1}$ and has mean one, iteration gives
\[
 \hypertarget{fixed-tail-accuracy}{}
 c_j=\E_j H(q)
 =\sum_{i=1}^g(1-\eta)^{i-1}\E_j h_2(\eta W)
 =[1-(1-\eta)^g]\frac{\E_j h_2(\eta W)}{\eta}.
\]
For $0\le x\le1/2$, put $r(x)=\sum_{n\ge2}x^n/[n(n-1)]\le x^2$.
Using $\E_j W^2\le w_*\E_jW=w_*$, we obtain
\[
 \begin{aligned}
 \frac{\E_j h_2(\eta W)}{\eta}
 &=\log(1/\eta)+1-\E_j[W\log W]-\frac{\E_j r(\eta W)}{\eta},\\
 0\le\frac{\E_j r(\eta W)}{\eta}&\le\eta w_*=O(\log^2(g+1)/g).
 \end{aligned}
\]
Uniformly in $S$, large $g$ gives $\eta w_*\le1/32$. By~\eqref{small:gap},
\[
 c_0-c_1>(1-e^{-1/4})(1/4-1/32)
 \ge(7/32)^2>9\varepsilon_0/4 .
\]

\emph{Concentration over the weights.}
Put $v_i=\Var_j F_i$. Conditioning on the hit probability $\pi_i=\eta W_i$ gives
\[
 v_i=\E_j[(1-\pi_i)^2]v_{i+1}
 +\Var_j\bigl(h_2(\pi_i)-\pi_i\,\E_j F_{i+1}\bigr).
\]
Since $\pi_i=0$ or $\pi_i\ge\eta$, both $h_2(\pi_i)$ and $\pi_i\,\E_j F_{i+1}$ lie in
$[0,\pi_i\log(e/\eta)]$. Using $\E_j\pi_i^2\le\eta^2w_*$ and $v_{g+1}=0$ gives
$v_1\le g\eta^2w_*\log^2(e/\eta)$. Hence
\[
 \Pr_j(|H(q)-c_j|>\varepsilon_0/10)
 \le\frac{100v_1}{\varepsilon_0^2}
 =O\!\left(\frac{\log^4(g+1)}g\right)\le\frac1{40}
\]
for sufficiently large $g$.

\paragraphhead{Indistinguishability of the final states.}
Even under prior $0$, a column's next bit can depend on its past
through the shared weight. We isolate a product law on a random subset
of columns. This lets us bound the KL increment by the dependence
between the next row and the current state.

\emph{A product reference law.}
Let $L_j$ be the law of one column under prior $j$, put
$P_*=\Ber(\pi_*)^{\otimes m}$ and write $\Delta_L=L_1-L_0$.
For $x\in[0,1]$, let $L_x=(1-x)L_0+xL_1$ and let $\mathsf P_x$ denote
the law of $(M_m,\Xi)$ for $g$ independent $L_x$-columns. We compare
arbitrary $u,v\in[0,1]$ to show how the terminal KL bound scales
with $(v-u)^2$. The test in Section~\ref{lower:within-groups} uses only
the endpoints $u=0$ and $v=1$.

Since $L_u\ge\omega P_*$ and $L_v-L_u=(v-u)\Delta_L$, we can write
\[
 L_u=(1-\omega)L_u^{\mathrm{com}}+\omega P_*,
 \qquad L_v=(1-\omega)L_u^{\mathrm{com}}+\omega Q_*,
\]
where
\[
 L_u^{\mathrm{com}}=\frac{L_u-\omega P_*}{1-\omega},\qquad
 Q_*=P_*(1+\xi),\qquad \xi=\frac{(v-u)\Delta_L}{\omega P_*}.
\]
The common component is $L_u^{\mathrm{com}}$. We call a column active when the
second component is selected. At $v$, its law is $Q_*$, whereas
conditioning on $W_i=w_*$ would give $P_*$.

We verify that $Q_*$ is a probability law. For $m\le m_0$, Lemma~\ref{small:column} applies since $m\pi_*\le h/128$.
Its bound~\eqref{small:envelope} and the common one-bit marginals give
\[
 \|\xi\|_\infty\le\tfrac12|v-u|e^{-2h/3},\qquad
 \E_*\xi=0,\qquad \E_*[\xi\mid Y_t]=0\quad(1\le t\le m),
\]
where $Y_t$ is bit $t$ of a column and $\E_*$ denotes expectation under
$P_*$. Thus $Q_*$ is nonnegative, has total mass one, and shares the one-bit
marginals of $P_*$.
For a column with history $Y^-$ and next bit $Y$,
\[
 \begin{aligned}
 |Q_*(Y=1\mid Y^-)-\pi_*|
 &=\frac{|\E_*[(Y-\pi_*)\xi\mid Y^-]|}{1+\E_*[\xi\mid Y^-]}\\
 &\le2\|\xi\|_\infty\,\E_*[|Y-\pi_*|\mid Y^-]
 =4\pi_*(1-\pi_*)\|\xi\|_\infty .
 \end{aligned}
\]

\emph{Conditioning on the component labels.}
Choose the labels independently across columns.
Let $\mathcal A$ consist of all labels and the inactive columns.
If $d$ denotes the number of active columns, then
\[
 \begin{gathered}
 \mathcal L_u(\mathcal A)=\mathcal L_v(\mathcal A),\qquad
 d\sim\Bin(g,\omega),\\
 \mathcal L_x(\text{active columns}\mid\mathcal A)=
 \begin{cases}
 P_*^{\otimes d} & x=u,\\
 Q_*^{\otimes d} & x=v .
 \end{cases}
 \end{gathered}
\]
The inactive entries are now fixed inputs to the updates. Under $u$ the
next active row is independent of the state. Under $v$ its dependence on
the state is the only source of new evidence.

\emph{KL divergence along the mixture path.}
\phantomsection\label{proof:mixture}The one-bit marginals agree, and the
conditional hit probability differs from $\pi_*$ by at most
$4\pi_*(1-\pi_*)\|\xi\|_\infty$. Apply Lemma~\ref{small:row-kl} below with
\[
 P=P_*^{\otimes d},\qquad Q=Q_*^{\otimes d},\qquad
 \pi_t=\pi_*,\qquad a_t=4\pi_*(1-\pi_*)\|\xi\|_\infty.
\]
The conditional divergence vanishes for $d=0$. Using $\E d=\omega g$
gives $\E\min\{d,2S\log2\}\le2\min\{\omega g,S\}$. The chain rule yields
\begin{equation}\label{small:terminal-kl}
 \begin{aligned}
 D_{\mathrm{KL}}(\mathsf P_v\|\mathsf P_u)
 &\le \E_{\mathcal A}D_{\mathrm{KL}}(\mathsf P_v^{\mathcal A}\|\mathsf P_u^{\mathcal A})\\
 &\le 16m\pi_*\|\xi\|_\infty^2\,\E\min\{d,2S\log2\}\\
 &\le (v-u)^2\,\tfrac h{16}e^{-4h/3}\min\{S,\omega g\}\\
 &\le (v-u)^2 e^{-h}\min\{S,\omega g\}.
 \end{aligned}
\end{equation}
Here $\mathsf P_x^{\mathcal A}$ is the conditional law of $(M_m,\Xi)$ given $\mathcal A$.
We used $m\pi_*\le h/128$, $\|\xi\|_\infty\le|v-u|e^{-2h/3}/2$
and $h/16\le e^{h/3}$. At $u=0,v=1$, Pinsker's inequality gives
\begin{equation}\label{small:terminal-tv}
 \TV(\mathsf P_0,\mathsf P_1)
 \le\sqrt{\tfrac12 e^{-h}\min\{S,\omega g\}}
 \le\sqrt{\tfrac12 e^{-127h/128}}<1/100 ,
\end{equation}
since $h\ge128\log(e+\min\{S,g\})$.
\end{namedproof}

\paragraphhead{\phantomsection\label{proof:matched-priors}Construction of the moment-matched priors.}
\hypertarget{scalar-sharpness}{}The gap in~\eqref{small:gap} determines
the scale of the weights. For any integer $h\ge1$, let $\sigma$ be the
difference of two laws matching moments through degree $h$, with
$\operatorname{supp}(\sigma)\subseteq[0,A]$ and $A>0$.
For $f(x)=x\log x$ and $\deg Q\le h$, moment matching gives
\[
 \int w\log w\,d\sigma
 = A\int(f-Q)(w/A)\,d\sigma,\qquad
 \left|\int w\log w\,d\sigma\right|\le 2A E_h(f),
\]
where the bound follows by minimizing over $Q$ and using $|\sigma|([0,A])\le2$.
By Appendix~\ref{app:chebyshev}, $\Psi_h(y)=A_h(y)-hf(1-y)$ with
$\deg A_h\le h$, so $h E_h(f)=E_h(\Psi_h)\le1/(h+1)$ for every integer $h\ge1$.
A gap greater than $1/4$ requires $A>h(h+1)/8$. We attain this order
with $A=(32h)^2$ and reserve the point $w_*=2A$ for the product reference law.

\emph{Interpolation at zero.}
For $x\ge1$, use the inverse size-bias law of
\citet[Eq.~(32) and Lemma~4]{WY2016},
\[
 \nu_x=(1-x^{-1})\delta_0+x^{-1}\delta_x,\qquad
 \int\phi\,d\nu_x=\frac{\phi(x)}x\quad\text{if }\phi(0)=0 .
\]
All these laws have mean one. Doubling $x$ changes the two quantities of
interest by
\[
 \int\phi\,d(\nu_{2x}-\nu_x)
 =\begin{cases}
 (2^{\ell-1}-1)x^{\ell-1} & \phi(w)=w^\ell,\quad\ell\ge1,\\
 \log2 & \phi(w)=w\log w .
 \end{cases}
\]
The right-hand sides are polynomials in $x$. At $x=0$, they vanish for
the moments and equal $\log2$ for $w\log w$. We evaluate these polynomials
at zero by interpolation using only nodes $x_i\ge1$.

For any $0<u<v$ with $v/u=1+256h^2$, take the Chebyshev extrema
\[
 x_i=u+\frac{v-u}{2}(1-\cos(i\pi/h)),\qquad
 \gamma_i=\prod_{\ell\ne i}\frac{-x_\ell}{x_i-x_\ell},
 \qquad 0\le i\le h .
\]
These weights are invariant under rescaling and have sign $(-1)^i$.
By the \hyperlink{exterior-interpolation}{interpolation identity}
in Appendix~\ref{app:chebyshev},
\begin{equation}\label{lower:interpolation}
 \begin{aligned}
 \sum_{i=0}^h\gamma_i P(x_i)&=P(0)\qquad(\deg P\le h),\\
 C_h:=\sum_{i=0}^h|\gamma_i|
 &=T_h\!\left(1+\frac1{128h^2}\right)\le\cosh(1/8)<12/11 .
 \end{aligned}
\end{equation}
Here $T_h(\cosh x)=\cosh(hx)$ and $\cosh x\ge1+x^2/2$.
For the priors take $[u,v]=[1,1+A/4]$, which has the required ratio.
Reserve half of each prior for $\nu_{w_*}$, where $w_*=2A$.
Its atom at $w_*$ provides a product reference law for a column.
The sign of $\gamma_i$ determines which prior receives $\nu_{2x_i}$, so
\[
 (\mu_0,\mu_1)=\tfrac12(\nu_{w_*},\nu_{w_*})
 +\frac1{2C_h}\sum_{i=0}^h|\gamma_i|
 \begin{cases}
  (\nu_{x_i},\nu_{2x_i}) & i\text{ even},\\
  (\nu_{2x_i},\nu_{x_i}) & i\text{ odd}.
 \end{cases}
\]
Thus $\mu_j(\{w_*\})=\omega:=1/(2w_*)$. Since $2x_h\le A$, the
difference $\sigma=\mu_1-\mu_0$ satisfies
\[
 2C_h\sigma=\sum_{i=0}^h\gamma_i(\nu_{2x_i}-\nu_{x_i}),\qquad
 \operatorname{supp}(\sigma)\subseteq[0,A].
\]
For $1\le\ell\le h+1$, the moment difference has degree at most $h$,
while the difference in the expectations of $W\log W$ is constant.
Evaluating at zero via~\eqref{lower:interpolation} gives~\eqref{small:gap}.
In particular, $\int w\log w\,d\sigma=(\log 2)/(2C_h)>1/4$.

\paragraphhead{Likelihood and information bounds.}
We first compare the two laws of an entire column. We then bound
the information gained by reading the columns one row at a time.

\begin{lemma}[Likelihood bound for one column]\resultanchor\label{small:column}
For any integer $h\ge1$, take the preceding priors. For an integer
$m\ge0$ and any $\eta>0$ with $\pi_*=\eta w_*\le1/2$, write
\[
 L_j=\int\Ber(\eta w)^{\otimes m}\,d\mu_j(w)\quad(j=0,1),\qquad
 P_*=\Ber(\pi_*)^{\otimes m}.
\]
The laws $L_0,L_1$ agree on any set of at most $h+1$ coordinates.
If $m\pi_*\le h/128$, then
\begin{equation}\label{small:envelope}
 |L_1(y)-L_0(y)|\le \tfrac12 e^{-2h/3}\omega P_*(y)
 \qquad (y\in\{0,1\}^m).
\end{equation}
\end{lemma}
\begin{namedproof}{Proof of Lemma~\ref{small:column}.}
\phantomsection\label{proof:one-column}For a column $y\in\{0,1\}^m$ with $r$ hits, its likelihood given
$W=w$ is $P(w)=(\eta w)^r(1-\eta w)^{m-r}$. On a subset $U$ of
coordinates the likelihood has degree at most $|U|$. Hence the two laws
agree on $U$ when $|U|\le h+1$. By independence across columns, the
first-hit reports $X_U$ also have the same joint law under the two priors.

For longer columns, we bound the unmatched moments directly.
Removing the common atom $\omega\delta_{w_*}$ leaves two nonnegative
measures on $[0,A]$, each with first moment $1-\omega w_*=1/2$.
Their $n$th moments both lie in $[0,A^{n-1}/2]$. Thus for $n>h+1$,
\[
 \left|\int w^n\,d\sigma\right|
 \le A^{n-1}/2=2^{1-n}\omega w_*^n\le2^{-h-1}\omega w_*^n .
\]
Writing $P(w)=\sum_n b_nw^n$ and $\Delta_L=L_1-L_0$, we obtain
\[
 |\Delta_L(y)|=\left|\int P\,d\sigma\right|
 \le2^{-h-1}\omega\sum_{n>h+1}|b_n|w_*^n
 \le2^{-h-1}\omega\pi_*^r(1+\pi_*)^{m-r}.
\]
Since $\log[(1+\pi_*)/(1-\pi_*)]\le3\pi_*$,
\[
 \frac{|\Delta_L(y)|}{\omega P_*(y)}
 \le2^{-h-1}\left(\frac{1+\pi_*}{1-\pi_*}\right)^{m-r}
 \le\tfrac12 e^{-h(\log2-3/128)}
 \le\tfrac12 e^{-2h/3}.
\]
\end{namedproof}

The following bound specializes contraction for product channels to
Bernoulli observations~\citep[arXiv version, Theorem~3.9]{Raginsky2016}.

\begin{lemma}[Information retained from independent columns]\resultanchor\label{small:row-kl}
Let $Q$ be a law on $d$ independent binary columns of length $m$ with
$Q(Y_{it}=1)=\pi_t\in(0,1)$, and put $P=\bigotimes_{i,t}\Ber(\pi_t)$.
Assume for each $i,t$ that
\[
 |Q(Y_{it}=1\mid Y_{i,1:t-1})-\pi_t|\le a_t
 \qquad Q\text{-almost surely}.
\]
Any $S$-bit algorithm reading one row at a time satisfies
\[
 D_{\mathrm{KL}}(Q_{M_m,\Xi}\|P_{M_m,\Xi})
 \le \min\{d,2S\log2\}\sum_{t=1}^m\frac{a_t^2}{\pi_t(1-\pi_t)} .
\]
\end{lemma}
\begin{namedproof}{Proof of Lemma~\ref{small:row-kl}.}
Fix the random tape $\Xi$ and put $M=M_{t-1}$. Let $Y^-$ and $Y$ collect
the histories $Y_i^-=Y_{i,1:t-1}$ and next bits $Y_i=Y_{it}$, respectively.
Since $P_{M,Y}=P_M\otimes Q_Y$, data processing through the update
at step $t$ gives
\[
 \begin{aligned}
 \mathcal K_t&:=D_{\mathrm{KL}}(Q_{M_t}\|P_{M_t})
 \le D_{\mathrm{KL}}(Q_{M,Y}\|P_M\otimes Q_Y)\\
 &=\mathcal K_{t-1}+\mathsf I_Q(M;Y),\qquad \mathcal K_0=0 .
 \end{aligned}
\]

\emph{A single memory budget.}
Under $Q$, the columns $C_i=(Y_i^-,Y_i)$ are independent. Put
$f_i=Q(Y_i=1\mid Y_i^-)-\pi_t$, so $\E_Q f_i=0$ and $|f_i|\le a_t$.
By independence, $Q(Y_i=1\mid Y^-,Y_{<i})=\pi_t+f_i$.
Since $M$ is a function of $Y^-$,
\[
 Q(Y_i=1\mid M,Y_{<i})-\pi_t=\E_Q[f_i\mid M,Y_{<i}].
\]
Since $Q_Y$ is a product law, the chain rule expresses $\mathsf I_Q(M;Y)$
as a sum of expected Bernoulli divergences. Apply
$D_{\mathrm{KL}}(\Ber(p)\|\Ber(q))\le(p-q)^2/[q(1-q)]$ and then
condition on the full preceding columns to get
\[
 \begin{aligned}
 \pi_t(1-\pi_t)\mathsf I_Q(M;Y)
 &\le\sum_i\|\E_Q[f_i\mid M,Y_{<i}]\|_2^2
 \le\sum_i\|\E_Q[f_i\mid M,C_{<i}]\|_2^2\\
 &\le a_t^2\min\{d,2\mathsf I_Q(M;C_{1:d})\}
 \le a_t^2\min\{d,2S\log2\}.
 \end{aligned}
\]
The second inequality is Jensen's. The two bounds in the minimum follow
from $|f_i|\le a_t$ and~\eqref{b:conditional-pinsker} with range width
$2a_t$. All columns share the same state, so
$\mathsf I_Q(M;C_{1:d})=\mathsf I_Q(M;Y^-)=H_Q(M)\le S\log2$.
Summing over $t$ bounds $\mathcal K_m$ for each tape. Since the tape has
the same law under $P$ and $Q$, the chain rule gives
$D_{\mathrm{KL}}(Q_{M_m,\Xi}\|P_{M_m,\Xi})=\E_\Xi\mathcal K_m$.
\end{namedproof}

\subsection{Fisher information in the paired test}\label{app:label-history}

In the paired test, the algorithm sees $(I_u,B_u)$ at step $u$.
Only after the pass does the decoder learn all indices and signs.
We replace the score of each block of at most $d$ samples by a variable
with the same conditional mean given the final observation and second
moment $O(S)$.

\begin{lemma}[Fisher information after disclosure]\resultanchor\label{app:pair-information}
Let $Z$ be uniform on $\{-1,1\}^d$ and, given $Z$, let the $N$ samples
be i.i.d.\ from $q_{a,Z}$ in Definition~\ref{def:uniform-tail}.
For every $S$-bit streaming algorithm, the law of $O=(M_N,I_{1:N},Z,\Xi)$
satisfies the hypotheses of Lemma~\ref{lower:fisher-path} and
\begin{equation}\label{app:full-index}
 \FI_a(O)\le CS(1+N/d)\qquad (|a|\le1/2).
\end{equation}
\end{lemma}

\begin{namedproof}{Proof of Lemma~\ref{app:pair-information}.}
Put $z_u=Z_{I_u}$. Relative to the law at $a=0$, the density of $O$ is
$\E_0[\prod_u(1+az_uB_u)\mid O]$. This polynomial is bounded below
by $2^{-N}$ for $|a|\le1/2$, which gives regularity.
Differentiating the likelihood and
conditioning on $O$ gives the observed score
\[
 U_a(O)=\E_a\!\left[\sum_{u=1}^N\frac{z_uB_u}{1+az_uB_u}\,\middle|\,O\right].
\]

\paragraphhead{Fair sides at fixed amplitude.}
To separate information about the sign from information about the side,
fix $a$ and mark each sample independently with probability $1/2$.
The marks $\mathcal U$ are independent of the signs, indices, and random tape
$\Xi$, and hidden from the algorithm. Given them and $(Z,I_{1:N})$,
generate the sides independently, using a fair side on marked samples
and amplitude $2a$ otherwise. This gives the original law since
\[
 \Pr_a(B_u=x\mid Z,I_{1:N})=\tfrac12\cdot\tfrac12+
     \tfrac12\cdot\tfrac{1+2az_ux}{2}=\tfrac{1+az_ux}{2}.
\]
For $h_u=2z_uB_u\ind_{\{u\in\mathcal U\}}$, Bayes' rule gives
$\E_a[h_u\mid Z,I_{1:N},B_{1:N},\Xi]=z_uB_u/(1+az_uB_u)$.
Thus $U_a(O)=\E_a[\sum_u h_u\mid O]$, including at $|a|=1/2$.

\paragraphhead{Accounting for each sample once.}
Fix $\Xi$ and $\mathcal U$ for the next two steps. Partition $[N]$ into consecutive
blocks of length $d$, possibly shorter at the end. In a block $[l,b]$ let $\ell_{t,i}$ be $h_u$ at the last occurrence $u$ of index $i$
in $[l,t]$, or zero if there was none. Count $h_u$ when its index next occurs
in the block, or at the end of the block if it never recurs. Thus
\begin{equation}\label{lower:last-visit-sum}
 \sum_{u=l}^b h_u=\sum_i\ell_{b,i}+\sum_{t=l}^{b-1}\ell_{t,I_{t+1}} .
\end{equation}
The $\ell_{t,i}$ at fixed $t$ are orthogonal, but their squared norms
can sum to order $d$. Conditioning them separately on the same state
can destroy orthogonality. For instance, two independent fair signs
have identical conditional means given their sum.

Lemma~\ref{app:orthogonal-visits} constructs orthogonal $A_{t,i}$ using
only $\mathcal F_t=\sigma(Z,I_{1:t},B_{1:t})$. They have the same
conditional means given $O$ as $\ell_{t,i}$, and for $A_t=\sum_i A_{t,i}$,
\[
 \|A_t\|_2^2=\sum_i\|A_{t,i}\|_2^2\lesssim S .
\]
Since $I_{t+1}$ is in $O$, the replacements in~\eqref{lower:last-visit-sum}
preserve the conditional mean even for the selected terms. Thus
\[
 W_{[l,b]}=A_b+\sum_{t=l}^{b-1}A_{t,I_{t+1}},\qquad
 \E[W_{[l,b]}\mid O]=\E\!\left[\sum_{u=l}^b h_u\,\middle|\,O\right].
\]

\paragraphhead{A uniform index selects one past contribution.}
The next index is uniform and independent of $\mathcal F_t$. Hence
$\Delta_{t+1}=A_{t,I_{t+1}}-A_t/d$ is a martingale difference, and
\[
 \left\|\sum_{t=l}^{b-1}\Delta_{t+1}\right\|_2^2
 \le\frac1d\sum_{t=l}^{b-1}\sum_i\|A_{t,i}\|_2^2\lesssim S,\qquad
 \left\|\frac1d\sum_{t=l}^{b-1}A_t\right\|_2
 \le\frac1d\sum_{t=l}^{b-1}\|A_t\|_2\lesssim\sqrt S .
\]
Together with $\|A_b\|_2\lesssim\sqrt S$, this gives
$\|W_{[l,b]}\|_2^2\lesssim S$.

For the comparison across blocks, we may now condition on all indices.
By Lemma~\ref{app:orthogonal-visits}, each $A_{t,i}$ in this block is centered
given $(Z,I_{1:N},B_{<l})$. This fixes the selected indices and all earlier block
sums, so distinct blocks have zero inner product even after averaging
over $\Xi,\mathcal U$. By the tower property,
$\E_a[W_{[l,b]}\mid O]=\E_a[\sum_{u=l}^b h_u\mid O]$.
Projecting the sum once gives
\begin{equation}\label{lower:terminal-score}
 \FI_a(O)=\left\|\E_a\!\left[\sum_{[l,b]} W_{[l,b]}\,\middle|\,O\right]\right\|_2^2
 \le\sum_{[l,b]}\|W_{[l,b]}\|_2^2\lesssim S\lceil N/d\rceil .
\end{equation}
Since $\lceil N/d\rceil\le1+N/d$, this proves~\eqref{app:full-index}.
\end{namedproof}

\begin{lemma}[Orthogonal substitutes for last occurrences]\resultanchor\label{app:orthogonal-visits}
Fix the tape and marks in the preceding experiment. For $l\le t\le b$
there are pairwise orthogonal $\mathcal F_t$-measurable variables $A_{t,i}$
such that
\[
 \E[A_{t,i}\mid O]=\E[\ell_{t,i}\mid O],\qquad
 \E[A_{t,i}\mid Z,I_{1:N},B_{<l}]=0,\qquad
 \sum_i\|A_{t,i}\|_2^2\le16S\log2 .
\]
\end{lemma}
\begin{namedproof}{Proof of Lemma~\ref{app:orthogonal-visits}.}
Write $I=I_{1:N}$. For $l\le u\le t$ let
$\mathcal C_u=\{I_{u+1},\ldots,I_t\}$ and
$\mathcal W=\{u\in[l,t]\cap\mathcal U:I_u\notin\mathcal C_u\}$.
Only these marked last occurrences contribute. For $u\in\mathcal W$ put
$Y_u=z_uB_u$ and
\[
 F_u=(Z,I,B_{<u}),\qquad Q_u=(M_{u-1},I_{1:t},Z_{\mathcal C_u}),\qquad
 G_u=(Q_u,B_{u:t}).
\]
For the construction and orthogonality calculation fix $I$.
The marked side is fair given $F_u$, so $\E[Y_u\mid F_u]=0$.
The state $M_{u-1}$ and the signs used after $u$ through $t$ suffice
to generate the suffix and compute $M_t$. No side in $B_{u+1:t}$ uses $z_u$.
Thus $F_u$ and $G_u$ are conditionally independent given $Q_u$.

\paragraphhead{Removing the product of prediction errors.}
We predict the sign from the past and the side from the state at $t$.
Since $F_u$ determines $Q_u$ and $G_u$ determines $M_t$, conditional
independence gives
\[
 \mu_u:=\E[z_u\mid Q_u]=\E[z_u\mid G_u],\qquad
 \beta_u:=\E[B_u\mid Q_u,M_t]=\E[B_u\mid F_u,M_t].
\]
The residual $R_u=(z_u-\mu_u)(B_u-\beta_u)$ therefore satisfies
\[
 \E[R_u\mid F_u,M_t]=\E[R_u\mid G_u]=0 .
\]
Set $A_{t,I_u}=2(Y_u-R_u)$ for $u\in\mathcal W$ and all other $A_{t,i}=0$.
The laws through $t$ depend on $I$ only through $I_{1:t}$, so the
substitutes are $\mathcal F_t$-measurable. Both $Y_u$ and $R_u$ are
centered given $F_u$, which includes $Z,I,B_{<l}$. Given $F_u$, the sides
after $t$ are independent of $(R_u,M_t)$. Thus
\[
 \E[R_u\mid F_u,M_t,B_{t+1:N}]=0 .
\]
These conditioning variables determine $O$. Since the indices identify
the last occurrences, this proves the terminal conditional mean identity.

For $u<v$ in $\mathcal W$, $(F_v,M_t)$ determines $A_{t,I_u}$ and $G_u$
determines $Y_v$. Applying the two residual identities at $v$ and $u$ gives
\[
 \E[A_{t,I_u}A_{t,I_v}\mid I]
 =2\E[A_{t,I_u}Y_v\mid I]=4\E[Y_uY_v\mid I]=0.
\]
Expanding the product gives $A_{t,I_u}/2=\mu_uB_u+(z_u-\mu_u)\beta_u$, so
\[
 \tfrac14\E[A_{t,I_u}^2\mid G_u]
 =\mu_u^2+(1-\mu_u^2)\beta_u^2\le\mu_u^2+\beta_u^2 .
\]

\paragraphhead{Two uses of the memory bound.}
Set $\mu_u,\beta_u$ to zero outside $\mathcal W$. Given $(Z,I)$, the
sides are independent. Apply~\eqref{b:conditional-pinsker} to $M_t$
and the centered variables $\ind_{\{u\in\mathcal W\}}B_u$, conditioning
on the preceding sides. The identity for $\beta_u$ gives
$\sum_{u=l}^t\E\beta_u^2\le2S\log2$.

For the signs, we average over the indices and the preceding
samples. In particular, we do not condition on the block's entry state,
which may correlate the signs. Given $\mathcal D_u=(I_{\ne u},Z_{\mathcal C_u})$, the
remaining signs are independent and fair. The index $I_u$ is uniform
and independent of $(M_{u-1},(Z_i)_{i\notin\mathcal C_u})$ given $\mathcal D_u$.
For marked $u$, averaging over $I_u$ gives
\[
 \E[\mu_u^2\mid\mathcal D_u]
 =\frac1d\sum_{i\notin\mathcal C_u}
 \E\!\left[\E[Z_i\mid M_{u-1},\mathcal D_u]^2\mid\mathcal D_u\right]
 \le\frac{2S\log2}{d}
\]
by Jensen's inequality and~\eqref{b:conditional-pinsker} applied to the
remaining signs. Since $t-l+1\le d$, summing and averaging over the
indices gives $\sum_i\|A_{t,i}\|_2^2\le4\sum_{u=l}^t\E(\mu_u^2+\beta_u^2)
\le16S\log2$.
\end{namedproof}

\paragraphhead{The cost of disclosure.}
The additive $O(S)$ in~\eqref{app:full-index} is necessary for the
disclosed observation. For $N=S\ge1$, store all sides in $M_N=B_{1:N}$.
Given $(I_{1:N},Z)$, the aligned sides $Z_{I_u}B_u$ are
independent with probabilities $(1+ax)/2$ for $x=\pm1$. Hence
\[
 \FI_a(M_N,I_{1:N},Z)=N\sum_{x=\pm1}\frac{1+ax}{2}
 \left(\frac{x}{1+ax}\right)^2=\frac{S}{1-a^2}.
\]

\paragraphhead{Remark (Bayes error estimation).}
Under $q_{a,z}$, regard $I$ as the feature and $B$ as the binary label.
For fixed $z$ and $0\le a\le1/2$, the Bayes classifier $i\mapsto z_i$
has error $(1-a)/2$. The amplitudes $1/2-8\varepsilon$ and $1/2$
in the proof of Theorem~\ref{lower:memory} thus give a gap of $4\varepsilon$
for every $z$. Suppose an $S$-bit streaming algorithm estimates the Bayes
error to within $\varepsilon$ with probability at least $2/3$ for every
$z$ at both amplitudes. Choosing the nearer value succeeds with the same
guarantee after averaging over $Z$. By~\eqref{lower:test-tv} and Lemma~\ref{app:pair-information},
\[
 \tfrac13\le4\varepsilon\sqrt{CS(1+N/d)},\qquad
 S+\frac{NS}{d}\gtrsim\frac1{\varepsilon^2}.
\]
Hence $NS\gtrsim d/\varepsilon^2$ whenever $S\varepsilon^2$ is
sufficiently small.

\subsection{Statistical properties of weighted prefix counts}\label{app:prefix-tests}

For exact counts, the time of a symbol's first appearance determines
its contribution to the weighted sum. On a short block, small bias
forces large discovery weights. With the tables of
Section~\ref{sec:estimator-resources}, these weights amplify counting noise.
Combining the two constraints across blocks gives all three sample costs
for affine estimators (Corollary~\ref{lower:affine-blocks}).
We then examine what the same prefix counts reveal on each of the
three families used for the lower bounds in Section~\ref{lower:section}.

\subsubsection{The cost of shortening a block}\label{app:single-block-cost}

\paragraphhead{Single-block lower bound.}
Let $k\ge3$, $B\ge2$, and $0<\varepsilon\le1/48$. Suppose a fixed affine
estimate $F=\alpha+\sum_{n=2}^B w_nD_n$ using exact counts on one block
has absolute bias at most $\varepsilon$ on all uniform tails $p_{m,t}$
of Definition~\ref{def:uniform-tail}. For $2\le i\le B$, a discovery at time $i$ has
weight $\lambda_i=\sum_{n=i}^B w_n$. Write $M_-=B\sum_{n=2}^B(-w_n)_+$ for the normalized negative weight. Set
\[
 m_*=\min\{k-1,B\},\qquad z=\frac1{4B},\qquad V=\Var_{p_{m_*,m_*z}}F .
\]
If all $\lambda_i\ge0$ for $2\le i\le B$, then $B>k/(1536\varepsilon)$.
More generally,
\[
 B\min\{B,\log(2+M_-),\log(2+B\sqrt{V/m_*})\}\gtrsim k/\varepsilon .
\]
Thus, if $B\asymp k/(\varepsilon J)$ and $J$ grows, both $M_-$ and the standard deviation in units of $\sqrt{m_*}/B$
grow at least exponentially in $J$.

\begin{namedproof}{Proof of the single-block bound.}
A symbol of mass $x$ first appears at time $j+1$ with probability
$x(1-x)^j$. Per unit mass, splitting $2x$ in half increases entropy by
$\log2$ and changes $\E_pF$ by
\[
 R(x)=\sum_{j=1}^{B-1}\lambda_{j+1}K_j(x),\qquad
 K_j(x)=(1-x)^j-(1-2x)^j .
\]
For $0<x\le1/8$, take $\ell=\min\{\lfloor(k-1)/2\rfloor,\lfloor1/(2x)\rfloor\}
\ge\min\{k/4,1/(4x)\}$. Comparing $p_{\ell,2\ell x}$ with its split
$p_{2\ell,2\ell x}$ cancels the contribution of $\star$ and the intercept. The two bias bounds give
\begin{equation}\label{uni:split-accuracy}
 |R(x)-\log2|\le\frac{\varepsilon}{\ell x}
 \le\frac{4\varepsilon}{kx}+\frac1{12}.
\end{equation}

\paragraphhead{The sign constraint.}
For $0<x\le z$, integrating $j(1-y)^{j-1}$ over $[x,2x]$ gives
$jx/2\le K_j(x)\le jx$. Thus $K_j(z/16)\le K_j(z)/8$.
If $B\varepsilon\le k/1536$, \eqref{uni:split-accuracy} gives
$R(z)<1$ and $R(z/16)>1/4$, impossible when all $\lambda_i\ge0$.

\paragraphhead{The size of the discovery weights.}
Put $G=B^{-1}\sum_{j=1}^{B-1}j|\lambda_{j+1}|$. The split increases
entropy by $\log2$ per unit mass, yet $R(0)=0$. To compare these values,
use the nodes $x_i$ and weights $\gamma_i$ of~\eqref{lower:interpolation}
on the rescaled interval $[u,v]$ with
\[
 h=\min\{B,\lceil4\log_2(2+G)\rceil\},\qquad
 v=\frac h{512B},\qquad u=\frac v{1+256h^2}.
\]
Taking $Bv$ to be a small multiple of $h$ controls the interpolation remainder
while keeping the smallest node at $u\asymp1/(Bh)$.
If $h=B$, then $\deg R\le B-1$ and $\sum_i\gamma_i R(x_i)=R(0)=0$.
For $h<B$, we have $G\le2^{h/4}$.
On $[0,v]$ the derivatives of order
$h+1$ of the two powers in $K_j$ have the same sign for $j>h$ and vanish
for $j\le h$. Thus $\|K_j^{(h+1)}\|_\infty\le(2j)^{h+1}$.
The Lagrange remainder at zero gives
\[
 \left|\sum_{i=0}^h\gamma_i R(x_i)\right|
 \le\frac{v^{h+1}\|R^{(h+1)}\|_\infty}{(h+1)!}
 \le G\frac{(2Bv)^{h+1}}{(h+1)!}
 \le 2^{h/4}(e/256)^{h+1}<1/64 .
\]
Since $\sum_i\gamma_i=1$, in both cases
\[
 C_h\max_i|R(x_i)-\log2|\ge
 \left|\sum_i\gamma_i R(x_i)-\log2\right|\ge\log2-1/64 .
\]
Thus~\eqref{lower:interpolation} gives a node $x$ with $|R(x)-\log2|>1/2$.
By~\eqref{uni:split-accuracy}, $1/(Bh)\lesssim u\le x\lesssim\varepsilon/k$.
The bias constraint alone therefore implies
\begin{equation}\label{uni:discovery-cost}
 B\min\{B,\log(2+G)\}\gtrsim k/\varepsilon .
\end{equation}

\paragraphhead{Negative weights and variance.}
To bound $G$ in terms of $M_-$ and $V$, we may assume $B\varepsilon\le k$,
since otherwise the claimed lower bound is immediate. Then $R(z)\le17$
by~\eqref{uni:split-accuracy}. Since $(-\lambda_{j+1})_+\le\sum_{n>j}(-w_n)_+$,
\[
 G/8\le\sum_j|\lambda_{j+1}|K_j(z)
 \le R(z)+2z\sum_{n=2}^B(-w_n)_+\sum_{j<n}j
 \le17+M_-/4 .
\]
Finally, $(B-2)z\le1/4$ and $m_*z\le1/4$. The variance bound
\eqref{lower:discovery-variance} below with $m=m_*$ and $t=m_*z$
gives $V\asymp(m_*/B)\sum_{i=2}^B\lambda_i^2$.
Cauchy--Schwarz now gives
\[
 G^2\le B^{-2}\Big(\sum_{j=1}^{B-1}j^2\Big)
 \sum_{i=2}^B\lambda_i^2\lesssim B^2V/m_* .
\]
Substituting both bounds on $G$ proves the claim.
\end{namedproof}

\paragraphhead{Variance in terms of discovery weights.}
Under $p_{m,t}$, discovering a tail symbol reduces the probability of
another tail discovery on the next sample by exactly $x=t/m$.
The resulting linear recursion lets us control cancellation even when
the discovery weights have opposite signs. For any real weights, if $0<t\le1/3$ and
$(B-2)x\le1/3$, then
\begin{equation}\label{lower:discovery-variance}
 \frac t6\sum_{i=2}^B\lambda_i^2
 \le\Var_t F\le 4t\sum_{i=2}^B\lambda_i^2 .
\end{equation}
\begin{namedproof}{Proof of~\eqref{lower:discovery-variance}.}
Let $A_i$ indicate that sample $i$ reveals a new tail symbol and let
$T_\star$ be the first occurrence of $\star$, or $\infty$ if absent.
Set $\lambda_1=\lambda_\infty=0$. Since $D_1=1$,
\[
 F=\alpha+\sum_{n=2}^B w_n+\sum_{i=1}^B\lambda_i A_i+\lambda_{T_\star}.
\]
For a fresh block of length $n$, write $A=(A_1,\ldots,A_n)^\top$ and put
\[
 P_i=\Pr_t(A_i=1\mid X_{<i})=t-x\sum_{j<i}A_j,\qquad
 \xi_i=A_i-P_i .
\]
With $L_{ij}=\ind_{\{j<i\}}$ and $M=I+xL$, we have $\xi=M(A-\E_t A)$.
The $\xi_i$ are orthogonal martingale differences and $M$ is unit
lower triangular. Thus
\[
 \operatorname{Cov}_t(A)=M^{-1}\operatorname{diag}(v_1,\ldots,v_n)M^{-\top},
 \qquad v_i=\E_t[P_i(1-P_i)] .
\]

For $n=B$, we have $v_1=t(1-t)\le t(1-x)$ and
$v_i\le\E_t A_i=t(1-x)^{i-1}\le t(1-x)$ for $i\ge2$. Using
$L+L^\top=\mathbf1\mathbf1^\top-I$ gives
\[
 M^\top M=(1-x)I+x\mathbf1\mathbf1^\top+x^2L^\top L\succeq(1-x)I,
 \qquad \operatorname{Cov}_t(A)\preceq t(1-x)(M^\top M)^{-1}\preceq tI .
\]
Thus the tail contribution has variance at most $t\sum_{i=2}^B\lambda_i^2$.
The same bound holds for the head since
$\E_t\lambda_{T_\star}^2=(1-t)\sum_{i=2}^B t^{i-1}\lambda_i^2
\le t\sum_{i=2}^B\lambda_i^2$. The triangle inequality for standard
deviations gives the upper bound.

Condition on $X_1=\star$. No tail symbol has appeared and the head
contributes zero. The remaining $n=B-1$ samples form a fresh block with weights
$\lambda_2,\ldots,\lambda_B$. Now $v_i\ge(1-t)\E_t A_i\ge
t(1-t)(1-x)^{B-2}$ and $\|M\|_{\mathrm{op}}\le1+(B-2)x$ by the row
and column sums. Thus
\[
 \Var_t F\ge(1-t)\Var_t(F\mid X_1=\star)
 \ge\frac{t(1-t)^2(1-x)^{B-2}}{(1+(B-2)x)^2}\sum_{i=2}^B\lambda_i^2 .
\]
The bound follows from $1-t\ge2/3$ and $(1-x)^{B-2}\ge1-(B-2)x\ge2/3$.
\end{namedproof}

\subsubsection{Optimality of affine prefix estimators}\label{app:affine-estimates}

Splitting the estimate across independent blocks allows the same
prefix length to receive different weights in different blocks.
Consider independent blocks of dyadic lengths $L_\nu\ge2$ with $N=\sum_\nu L_\nu$.
In block $\nu$ use $U_\nu=\min\{L_\nu,K\}$ and
$1\le b_\nu\le\min\{r,U_\nu\}$ tables as in Appendix~\ref{app:counter-proof}.
Share the tables across prefixes and use fresh seeds across blocks.
Consider unrounded estimates
\[
 \widehat F=\alpha+\sum_\nu\sum_{i=1}^{L_\nu}w_{\nu i}\widehat D_{\nu i},
\]
with lengths, table counts, and real coefficients fixed in advance.

\begin{corollary}[Affine estimates with at most $r$ tables]\resultanchor\label{lower:affine-blocks}
Let $k\ge3$, $r\in[k]$, $0<\varepsilon\le1/48$, and $C>0$.
Require absolute bias at most $\varepsilon$ on every uniform tail
$p_{m,t}$ of Definition~\ref{def:uniform-tail}, and suppose
\[
 \max_{t\in\{1/4,\,48\varepsilon\}}
 \operatorname{sd}_{p_{k-1,t}}(\widehat F)\le C\varepsilon .
\]
The minimum sample count among these estimates is
\[
 \Theta_C\!\left(\frac{L_k^2+k/r}{\varepsilon^2}
                +\frac{k}{\varepsilon(1+\log r)}\right).
\]
\end{corollary}
\begin{namedproof}{Proof of Corollary~\ref{lower:affine-blocks}.}
For the upper bound use $H^\circ$ in~\eqref{uni:block-estimate} at
accuracy $\delta=\varepsilon\min\{1,8C\}$. A block at scale $a$ has
$L_\nu=2a$ and $w_{\nu i}=w_i/n_a$ for $i>a$, zero otherwise.
The \hyperref[proof:upper]{proof of Theorem~\ref*{discrete:main}} bounds
the bias by $\delta/4$ and the standard deviation by $\delta/8$
on all of $\Delta_k$, with the claimed sample bound.

\paragraphhead{A variance bound for all three terms.}
Let $F$ use exact counts in place of the table readouts.
A discovery at position $i$ in block $\nu$ has weight
$\lambda_{\nu i}=\sum_{j=i}^{L_\nu}w_{\nu j}$ and occurs with probability
$d_i-d_{i-1}$, with $d_0=0$. We keep $i=1$ since $\widehat D_{\nu 1}$
can fluctuate even though $D_{\nu 1}=1$. Keeping only the initial selection term
in~\eqref{uni:weighted-table-variance}, total variance and independence
across blocks give, for every $p$,
\begin{equation}\label{lower:affine-variance}
 \Var_p\widehat F\ge\Var_p F+
 \sum_\nu\frac{U_\nu-1}{b_\nu}\sum_{i=1}^{L_\nu}
       \lambda_{\nu i}^2(d_i-d_{i-1}).
\end{equation}
Opposite signs can cancel within a discovery weight $\lambda_{\nu i}$.
Once these weights are fixed, their contributions to the initial
selection variance add even on a shared block.

Fix $m=k-1$. Under $p_{m,t}$ the probability of discovering a new tail
symbol at position $j+1$ is $t y_j$, where $y_j=(1-t/m)^j$.
Write $\sum_{\nu,j}$ for the sum over $1\le j<L_\nu$ in each block.
Since $U_\nu-1\ge U_\nu/2$ and there are at most $N$ summands,
Cauchy--Schwarz gives, for $t\in\{1/4,48\varepsilon\}$,
\begin{equation}\label{lower:discovery-budget}
 \sum_{\nu,j}|\lambda_{\nu,j+1}|\sqrt{\frac{U_\nu y_j}{b_\nu}}
 \le\sqrt{\frac{2N}{t}\Var_{p_{m,t}}\widehat F}
 \le C\varepsilon\sqrt{\frac{2N}{t}} .
\end{equation}

\paragraphhead{Changing the number of tail symbols.}
Fix $t=1/4$. Increasing the tail size from $\ell$ to $m$ for $1\le\ell<m$
raises entropy by $t\log(m/\ell)$. The contribution of $\star$ cancels.
At position $j+1$, the increase in discovery probability is $t\Delta_j$, where
\[
 0\le\Delta_j=y_j-(1-t/\ell)^j
 \le\min\{y_j,jt/\ell\}
 \le\sqrt{y_j\min\{1,U_\nu/\ell\}} .
\]
The last inequality uses $j<L_\nu$ and $\ell<K$. Since
$b_\nu\le\min\{U_\nu,r\}$, the bias bounds, unbiased counting
and~\eqref{lower:discovery-budget} give
\[
 \begin{aligned}
 t\log(m/\ell)-2\varepsilon
 &\le \E_{p_{m,t}}\widehat F-\E_{p_{\ell,t}}\widehat F
 =t\sum_{\nu,j}\lambda_{\nu,j+1}\Delta_j\\
 &\le C\varepsilon\sqrt{2Nt}\min\{1,\sqrt{r/\ell}\}.
 \end{aligned}
\]
Taking $\ell=1$ gives an entropy gap of order $L_k$. Taking
$\ell=\lfloor m/2\rfloor$ gives a gap of at least $t\log2$, while the
change in discovery probability is small on short prefixes. Thus
$N\gtrsim_C L_k^2/\varepsilon^2$ and $N\gtrsim_C k/(r\varepsilon^2)$,
respectively.

\paragraphhead{Extrapolation across blocks.}
Extend each block's weights by zero to length $N$. By linearity,
$\E_p\widehat F=\alpha+\sum_{i=1}^N(\sum_\nu w_{\nu i})d_i$.
Thus the mean is that of a single affine estimate with exact counts
and discovery weights $\lambda_i=\sum_\nu\lambda_{\nu i}$ for $i\ge2$.
Absorb $d_1=1$ into the intercept. The single-block bound
\eqref{uni:discovery-cost} uses only the bias on uniform tails.
Applying it with $B=N$ gives
\[
 N\log(2+G_N)\gtrsim k/\varepsilon,\qquad
 G_N=\sum_{j=1}^{N-1}\frac jN|\lambda_{j+1}|.
\]
Take $t=48\varepsilon$ as in the rare-symbol test, now with a uniform
tail. If $Nt>m/2$, we already have $N\gtrsim k/\varepsilon$. Otherwise
$y_j\ge1-jt/m\ge1/2$, so even late samples have probability at least
$t/2$ of revealing a new tail symbol. Since $jt\le U_\nu$,
$(j/N)^2\le j/N\le 2rU_\nu y_j/(Ntb_\nu)$. Thus~\eqref{lower:discovery-budget} gives
\[
 G_N\le\sum_{\nu,j}\frac jN|\lambda_{\nu,j+1}|
 \le\sqrt{\frac{2r}{Nt}}\,C\varepsilon\sqrt{\frac{2N}{t}}
 =\frac{C\sqrt r}{24}.
\]
Substitution gives $N\gtrsim_C k/[\varepsilon(1+\log r)]$.
\end{namedproof}

\subsubsection{Variance and Fisher information}\label{app:prefix-information}

Corollary~\ref{lower:affine-blocks} uses only uniform tails. We now compare
the information in a weighted sum with that in all prefix counts, both
when the tail mass varies and when the split within each pair varies.
Consider a block of $2n$ samples at any dyadic scale $n$, even if
$2n>B$. Use $b_n$ tables as in~\eqref{uni:parameters}.
For fixed $\alpha_j\ge0$ with $\sum_{j=n+1}^{2n}\alpha_j=1$, put
\[
 V_n=\frac1{2n}\sum_{j=n+1}^{2n}\alpha_j D_j,\qquad
 \widehat V_n=\frac1{2n}\sum_{j=n+1}^{2n}\alpha_j\widehat D_j .
\]
Taking $\alpha_j=2n/[j(j-1)]$ gives the base sums of
Section~\ref{sec:estimator-resources}. Taking $\alpha_{2n}=1$ gives
the normalized final counts. All comparisons below are uniform over
these convex combinations and precede rounding.

\paragraphhead{Sensitivity of the mean.}
For $p_{k-1,t}$ with $1/4\le t\le1/3$, put $m=k-1$.
For $q_{a,Z}$ with $1/3\le a\le1/2$, put $d=\lfloor k/2\rfloor$
and $p_\pm=(1\pm a)/(2d)$. The signs only permute the masses.
For $2\le j\le K$, differentiation gives
\[
 \begin{aligned}
 d_j'(t)&=j[(1-t/m)^{j-1}-t^{j-1}]\asymp j,\\
 -d_j'(a)&=\frac j2[(1-p_-)^{j-1}-(1-p_+)^{j-1}]
 =\frac{a j(j-1)}{2d}(1-\xi)^{j-2}\asymp\frac{j(j-1)}k .
 \end{aligned}
\]
Indeed, $K\le2m$, so the first bracket is at least $(1-t)^2-t\ge1/9$.
The mean value theorem gives $\xi\in[p_-,p_+]$, where $p_+\le3/(4d)$
and $K\le4d$. On $n<j\le2n\le K$, all derivatives along each path have
the same sign and order. Hence
\begin{equation}\label{lower:scale-response}
 \partial_t\E_t V_n\asymp1,\qquad
 -\partial_a\E_a V_n\asymp n/k\asymp 1-(1-1/d)^n .
\end{equation}
The derivatives for $\widehat V_n$ are identical by unbiasedness.
Every such scale responds to the tail mass. The response to the split
within pairs grows with $\Pr(I_{n+1}\in\{I_1,\ldots,I_n\})$.

\paragraphhead{\hypertarget{pair-readout}{Information in a weighted sum.}}
Take $\theta=t$ and $2n\le K$, or $\theta=a$ and $2n=K$.
In both cases~\eqref{lower:scale-response} gives sensitivity of constant order.
We compare each sum with its full sequence of counts, including the
hash seeds $R$ for the tables. We obtain
\begin{equation}\label{lower:weighted-info}
 \begin{aligned}
 \FI_\theta(V_n)&\asymp\FI_\theta(D_{1:2n})\asymp n,
 &\Var_\theta V_n&\asymp1/n,\\
 \FI_\theta(\widehat V_n)&\asymp\FI_\theta(\widehat D_{1:2n},R)\asymp b_n,
 &\Var_\theta\widehat V_n&\asymp1/b_n .
 \end{aligned}
\end{equation}

\emph{Information in the sequence.}
Condition on $R$. On the paired path, also condition on $Z$.
Their joint law is independent of $\theta$. Let $A_R$ contain all symbols for exact counts. For the tables,
let $A_R$ be the union of the sets selected at the initial rate $1/U_n$.
Since rates only decrease, replacing every sample outside $A_R$ by
a common blank preserves the entire sequence of readouts.

Write $p$ for the conditional sample law. The score $u$ of one sample
satisfies $|u|\le4$ on both paths. The score $v$ after replacement
is the conditional mean of $u$ given the resulting symbol. Write $c$
for its value on the blank, taking $c=0$ if the blank has probability zero.
Since $\E_p v=0$,
\[
 \E_p v^2=\E_p[v(v-c)\ind_{\{X\in A_R\}}]\le32p(A_R).
\]
The samples are conditionally independent. By data processing, the
information in the sequence is at most $64n\,\E[p(A_R)]$.
This is $O(n)$ for exact counts and $O(b_n)$ for the tables, since
each symbol is selected with probability at most $b_n/U_n=b_n/(2n)$.

\emph{Matching bounds from the mean.}
Lemma~\ref{uni:threshold-counter} and the $L^2$ triangle inequality give
$\Var_\theta V_n\le1/(2n)$ and $\Var_\theta\widehat V_n\le4/b_n$.
On the paired path both means are independent of $Z$, so averaging over
the signs adds no variance. For either sum $T$ and its corresponding
observation $O$ in~\eqref{lower:weighted-info}, differentiation of the
mean and score projection give
\[
 1\asymp(\partial_\theta\E_\theta T)^2
 =\bigl(\E_\theta[(T-\E_\theta T)U_\theta(T)]\bigr)^2
 \le\Var_\theta(T)\,\FI_\theta(T)
 \le\Var_\theta(T)\,\FI_\theta(O)\lesssim1 .
\]
This proves both comparisons in~\eqref{lower:weighted-info}.

At $2n=K$, we have $b_n=r$. The exact final count $D_K$ fits in
$O(\log k)$ bits, yet computing it exactly in a stream requires
$\Omega(k)$ bits by~\eqref{app:full-index} and $\FI_a(D_K)\asymp k$.
For $\widehat D_K$, three bits per table suffice to record which
rank-zero symbols have appeared, given $R$.

\paragraphhead{Tightness of the variance bound at every scale.}
A symbol discovered by time $n+1$ contributes $1/(2n)$ to $V_n$
for every choice of the weights above. Keeping these discoveries
in~\eqref{lower:affine-variance} and applying~\eqref{uni:counter} for
the upper bound gives, even when $2n>K$,
\begin{equation}\label{lower:scale-variance}
 \Var_p V_n+\frac{(U_n-1)d_{n+1}}{4n^2 b_n}
 \le\Var_p\widehat V_n\le\frac{U_n^2}{n^2 b_n}.
\end{equation}
On $p=p_{k-1,1/4}$, the tail contributes at least
$(k-1)(1-e^{-n/[4(k-1)]})\gtrsim U_n$ to $d_{n+1}$.
Thus $\sqrt{n\Var_p\widehat V_n}\asymp U_n/\sqrt{nb_n}=e_n$
simultaneously at every scale.

Before the first correction at $\Delta=B/J\gtrsim k/L_k^2$, there are
$\Theta(L_k)$ scales with $2n\le K$ for large $k$.
For the base weights, \eqref{lower:weighted-info} and~\eqref{lower:scale-variance} give
\[
 \sum_{\substack{2n\le K\\2n<\Delta}}\sqrt{n\Var_p V_n}\asymp L_k,\qquad
 \sum_{2n<\Delta}\sqrt{n\Var_p\widehat V_n}\asymp L_k+\sqrt{k/r}
 \quad(\Delta>K).
\]
For the second sum use $e_n\ge\sqrt2$ for $2n\le K$,
$e_{K/2}=\sqrt{2K/r}$ and the upper bound in Appendix~\ref{app:integer-allocation}.
The continuous allocation there gives the corresponding sample costs
$\Theta(L_k^2/\varepsilon^2)$ and $\Theta((L_k^2+k/r)/\varepsilon^2)$
at variance $\varepsilon^2$.

When the paired test is needed, $\varepsilon<L_s/s$. For $r\le s$,
$J6^J\le8\sqrt r$ and $L_s\le2\sqrt s$ give
$\varepsilon_{\mathrm w}J^2\le8(J/6^J)L_s/\sqrt s<32$ at working accuracy
$\varepsilon_{\mathrm w}\le\varepsilon$. Hence $\Delta=32K/(\varepsilon_{\mathrm w}J^2)>K$.
On the paired path, blocks are independent given $Z$ with means
independent of $Z$. At scale $K/2$, averaging the $n_{K/2}$ blocks of
Section~\ref{sec:estimator-resources} gives variance $\asymp1/(r n_{K/2})$
by~\eqref{lower:weighted-info}. This scale alone requires
$\Omega(k/(r\varepsilon^2))$ samples to reach variance $O(\varepsilon^2)$.

\subsubsection{Rare-symbol probabilities and polynomial approximation}\label{app:rare-prefix}

\hypertarget{rare-prefix-scale}{}Take $g=k-2$, $\eta=1/(4g)$, and $t=48\varepsilon$ as in
Theorem~\ref{lower:memory}. Under either prior, the independent hit
probabilities $\pi_i=\eta W_i$ satisfy $\E\sum_i\pi_i=1/4$ and
$\Var(\sum_i\pi_i)\le g\eta^2 w_*=o(1)$ since
$\E W_i^2\le w_*\E W_i=w_*=O(\log^2 k)$.
With probability $1-o(1)$ over the weights, $\sum_i\pi_i\le1/2$.
Every column is then reached with probability at least $1/2$, so
\eqref{lower:group-report} gives $p_i\asymp\varepsilon W_i/k$
simultaneously for all $i\in[g]$.

Fix such weights. For $S\ge C_0\log(k/\varepsilon)$,
$r\asymp\min\{s,k\}$ gives $J\asymp h\asymp L_s$ and $Bt\asymp m_0$.
For $y_i=(1-p_i)^{B/J}$ in Lemma~\ref{uni:weights}, the estimate
$1-(1-p)^n\asymp\min\{1,np\}$ gives the appearance probabilities
\[
 \underbrace{1-y_i}_{B/J\ \mathrm{samples}}
 \asymp\min\{1,W_i/J^2\},\qquad
 \underbrace{1-y_i^J}_{B\ \mathrm{samples}}
 \asymp\min\{1,W_i/J\}.
\]
For $W_i\asymp1$, $1-y_i\asymp J^{-2}$ matches the distance
$\sin^2(\pi/(2J))$ from $1$ to the next Chebyshev extremum on $[0,1]$.
Even in the full block the symbol appears with probability only
$\Theta(1/J)$. For $W_i=w_*\asymp J^2$, the appearance probability
is already of constant order at the first correction prefix.

\section{Memory requirements}\label{app:width-samples}\label{tiny:sample-section}

We first determine the memory needed to attain the unrestricted sample
rate under~\eqref{model:updates}. We then examine how the minimum memory
changes when the update can depend on time.

\subsection{Memory at the unrestricted sample rate}\label{app:space-proofs}

Write $R_\infty=L_k^2/\varepsilon^2+k/(\varepsilon L_k)$ for the
unrestricted sample rate~\citep[Eq.~(4)]{WY2016}.

\begin{corollary}[Memory at the unrestricted rate]\resultanchor\label{grid:optimal-space}
\textup{(i) Fixed small error.} Fix $0<\varepsilon\le\varepsilon_0$.
For every $C>0$, attaining $N^*\le Ck/\log k$ requires
$S\ge k^{c(C,\varepsilon)}$ for some $c(C,\varepsilon)>0$ and all large $k$.
For every fixed $0<u\le1$,
\[
 N^*(k,\varepsilon,\lceil k^u\rceil)\asymp
 \frac{k}{\varepsilon u\log k}\qquad(k\to\infty)
\]
with absolute comparison constants.

\smallskip\noindent\textup{(ii) Polynomially small error.}
Fix $\beta_0>0$. For all sufficiently large $k$ and
$0<\varepsilon\le\min\{\varepsilon_0,k^{-\beta_0}\}$,
\begin{equation}\label{consequences:polynomial-rate}
 N^*\asymp_{\beta_0} R_\infty+\frac{k}{s\varepsilon^2}
 \qquad\bigl(S\ge C_0\log(k/\varepsilon)\bigr).
\end{equation}
The memory needed to attain $R_\infty$ up to a constant factor is
\[
 \Theta_{\beta_0}\!\left(
 \min\!\left\{\frac{k}{L_k^2},\frac{L_k}{\varepsilon}\right\}
 +\log(k/\varepsilon)\right) \quad\text{bits}.
\]
For a fixed sample multiplier $C$, the lower-bound constant may also
depend on $C$. The upper bound uses a multiplier depending only on $\beta_0$.
\end{corollary}
\begin{namedproof}{Proof of Corollary~\ref{grid:optimal-space}.}
\textup{(i)} By~\eqref{consequences:envelope}, $N^*\le Ck/\log k$ requires
$1+\log(S+1)\ge L_s\gtrsim_{C,\varepsilon}L_k$, hence $S\ge k^{c(C,\varepsilon)}$.
For $S=\lceil k^u\rceil$, we have $L_s\sim u\log k$ and
$(L_k^2+k/s)/\varepsilon^2=o(k/(\varepsilon L_s))$.
Only the threshold on $k$ depends on $u,\varepsilon$.

\smallskip\noindent\textup{(ii)} If $s\le1/\varepsilon$, then $k/(\varepsilon L_s)\le k/(s\varepsilon^2)$. Otherwise $s>1/\varepsilon\ge k^{\beta_0}$
and $L_s\ge\min\{\beta_0,1\}L_k$. Thus
\[
 \frac{k}{\varepsilon L_k}\le\frac{k}{\varepsilon L_s}
 \le\begin{cases}
 k/(s\varepsilon^2) & s\le1/\varepsilon,\\
 k/(\varepsilon L_k\min\{\beta_0,1\}) & s>1/\varepsilon .
 \end{cases}
\]
This proves~\eqref{consequences:polynomial-rate} by Theorem~\ref{consequences:frontier},
with the lower bound valid for every $S$. To attain $N^*\le C R_\infty$, we need
\[
 s\gtrsim_C\frac{k}{\varepsilon^2R_\infty}
 \asymp\min\{k/L_k^2,L_k/\varepsilon\},\qquad
 S\ge\log_2(L_k/\varepsilon)-O(1)\gtrsim_{\beta_0}\log(k/\varepsilon).
\]
The second bound follows from the \hyperlink{output-packing}{output encoding bound}
in Corollary~\ref{tiny:minimum}
and $\log(1/\varepsilon)\ge\beta_0\log k$.
For the upper bound, apply~\eqref{consequences:polynomial-rate}
with $S=\lceil C_0\log(k/\varepsilon)+k/(\varepsilon^2R_\infty)\rceil$.
\end{namedproof}

\subsection{Minimum memory and the role of time}\label{app:free-clock-estimation}

In the extension of Section~\ref{sec:minimum-memory}, a free clock permits
an update $f_t$ at step $t$. A read-only public seed $R$ has the same law
for all $p$ and is independent of $(X_{1:N},\Xi)$. With both resources,
replace~\eqref{model:updates} by
\begin{equation}\label{tiny:updates}
 M_0=f_0(R,\zeta_0),\quad M_t=f_t(M_{t-1},X_t,R,\zeta_t),\quad
 \widehat H=f_{\mathrm{out}}(M_N,R,\zeta_{\mathrm{out}}).
\end{equation}
As before, the maps are common to all $p$. At each step $|\mathcal M_t|\le2^S$,
and all samples through the fixed horizon count toward $N$.
Write $\widetilde N^*=\widetilde N^*(k,\varepsilon,S)$ for the resulting
sample complexity. Taking $R$ constant gives the model with a free clock alone.

\subsubsection{Attaining the optimal sample rate}\label{app:clock-rate}

\begin{theorem}[Sample complexity with a free clock and a public seed]\resultanchor\label{tiny:samples}
Let $0<\varepsilon\le\varepsilon_0$
and $\ell=\log_2(L_k/\varepsilon)$.
There is an absolute integer $A$ with the following property.
For each fixed $0<\gamma<1$, there is a threshold $S_\gamma$ such that
\[
 \widetilde N^*\asymp_\gamma
 \frac{L_k^2}{\varepsilon^2}+\frac{k}{s\varepsilon^2}+\frac{k}{\varepsilon L_s}
\]
whenever
\begin{equation}\label{tiny:clock-range}
 S\ge\max\{S_\gamma,\lceil\ell\rceil+A\},\qquad
 2\log_2(1/\varepsilon)\le(1-\gamma)S .
\end{equation}
\end{theorem}

\begin{namedproof}{Proof of Theorem~\ref{tiny:samples}.}
For the lower bound, include $R$ in the tape revealed to the decoder
in Appendix~\ref{app:lower-bounds}. Fixing $(R,\Xi)$ leaves one
deterministic map per step, exactly as allowed there. Hence
Lemma~\ref{lower:mass-lemma} and Theorem~\ref{lower:memory} give the
same lower bound for $\widetilde N^*$ for every $S$.
For the upper bound, the residue from the long blocks (Lemma~\ref{tiny:subset})
selects the time interval in which we estimate the short-block mean
(Lemma~\ref{tiny:scan}). We prove both lemmas in Appendix~\ref{app:clock-procedures}.

\paragraphhead{Choosing the cutoff.}
Put $m=2^{\lceil\ell\rceil}$, so $L_k/\varepsilon\le m<2L_k/\varepsilon$ and $m\le2^{S-A}$.
For $D=64m$, the \hyperref[proof:scan]{procedure in Lemma~\ref*{tiny:scan}}
estimates a mean to accuracy $1/D$ in $cD^3$ slots, $c=2^{20}$.
There are at most $2^S$ residues, hence
$O(2^{4S})$ slots including waits. To spend at most $O(K/2^S)$ samples
on these slots whenever short blocks are needed, choose
\[
 K=2^{\lceil\log_2 k\rceil},\qquad a_0=\max\{1,K/2^{5S}\},\qquad
 r=\min\{k,\lfloor\gamma S/6\rfloor\}.
\]
We take $S_\gamma$ large enough that $r\ge1$.

\phantomsection\label{proof:clock-i}Apply Appendix~\ref{app:integer-allocation} at working accuracy
$\varepsilon_{\mathrm w}=2^{\lfloor\log_2\varepsilon\rfloor-6}
\in(\varepsilon/128,\varepsilon/64]$, a factor of $64$ smaller than in
Algorithm~\ref{alg:weighted-counts}. Put $\Delta=B/J$.
For any subset $\mathcal I$ of the scales $\{1,2,4,\ldots,B/2\}$, write
\[
 F_{\mathcal I}=\sum_{a\in\mathcal I}\sum_{a<t\le2a}w_t d_t,\qquad
 L=1+\min\{|\mathcal I|,L_k\}+\frac{K\,6^J}{B}.
\]
Take $\mathcal I$ to consist of the scales $a\ge a_0$. If $a_0=1$,
these are all the scales. Otherwise
\[
 \frac{a_0}{\Delta}=\frac{\varepsilon_{\mathrm w}J^2}{32\cdot2^{5S}}<1
 \qquad\text{since } J^2\le16r/9 .
\]
The first correction is at $\Delta>a_0$. Since $a_0$ is dyadic, the
omitted scales cover exactly $2\le t\le a_0$, giving
$F_{\mathcal I^c}=\sum_{t=2}^{a_0}d_t/[t(t-1)]$.
This sum is empty when $a_0=1$.

\paragraphhead{Long blocks and the memory budget.}
By~\eqref{tiny:clock-range}, $|\mathcal I|=\log_2(B/a_0)
\le 5S+\log_2(32/\varepsilon_{\mathrm w})=O(S)$.
Since $K\,6^J/B\le\varepsilon_{\mathrm w}\sqrt r/4$, we get $L=O(S)$.
Lemma~\ref{tiny:subset} uses $3r$ flags and a residue modulo
$P_{\mathrm{long}}=O((S/\varepsilon)^2)$. The second condition in~\eqref{tiny:clock-range}
leaves room for the flags. For sufficiently large $S_\gamma$,
\[
 3r+\lceil\log_2 P_{\mathrm{long}}\rceil
 \le\gamma S/2+(1-\gamma)S+2\log_2 S+O(1)\le S .
\]
In particular $P_{\mathrm{long}}\le2^S/8$. Since
$r\asymp_\gamma\min\{s,k\}$, the same substitution as in the
\hyperref[proof:main]{proof of Theorem~\ref*{consequences:frontier}}
gives $N_{\mathcal I}\lesssim_\gamma (L_k^2+k/s)/\varepsilon^2+
k/(\varepsilon L_s)$ by Lemma~\ref{tiny:subset}.
Use the residue $z\in\{0,\ldots,P_{\mathrm{long}}-1\}$ to index the
time interval. Its centered representative $\widetilde z$ gives
$e=e(z)=\widehat F_{\mathcal I}-1=\delta\widetilde z-1$, where
$\delta=\varepsilon^2/(1024L)$ as in Lemma~\ref{tiny:subset}.
With probability at least $1-5/64$, Lemmas~\ref{tiny:subset}
and~\ref{uni:weights} give
\[
 |e+F_{\mathcal I^c}-H(p)|
 \le\underbrace{|\widehat F_{\mathcal I}-F_{\mathcal I}|}_{\le\varepsilon/8}
     +\underbrace{|F_{\mathcal I}+F_{\mathcal I^c}-1-H(p)|}_{\le\varepsilon_{\mathrm w}/4}
 <\varepsilon/4 .
\]
If $a_0=1$, we can return $e(z)$ immediately.

\paragraphhead{Short blocks and the random prefix estimate.}
\phantomsection\label{proof:clock-ii}We estimate a sum with base weights
by sampling a single prefix in each slot of $n\ge2$ samples. This also
handles the truncated sum in Corollary~\ref{tiny:minimum}. Put
\[
 u_t=\min\{t,k\},\qquad h_n=\sum_{t=2}^n\frac{u_t}{t(t-1)},\qquad
 \Pr(T=t)=\frac{u_t}{h_n t(t-1)}\quad(2\le t\le n).
\]
Weighting each prefix by the upper bound $u_t$ on $D_t$ keeps
the normalized count $D_T/u_T$ in $[0,1]$. In each slot use fresh
coordinates of the public seed to draw $T$ and an independent $\Lambda$.
Given $T,\Lambda$, generate the three sets in Lemma~\ref{tiny:subset}
with $U=u_T$. Update their flags on the first $T$ samples and hold
them until the slot ends. By~\eqref{tiny:hit-moments}, the flags and
seed give i.i.d.\ readouts $V$ satisfying
\[
 \E[V\mid T,X_{1:T}]=D_T/u_T,\qquad
 h_n\E_p V=\sum_{t=2}^n\frac{d_t}{t(t-1)},\qquad
 \E_p V^2<225 .
\]
Thus Lemma~\ref{tiny:scan} applies with $\mu=\E_pV\in[0,1]$.
For $a_0>1$, take $n=a_0<k$. Then $h_{a_0}=\sum_{t=2}^{a_0}1/(t-1)\le L_k$ and
$F_{\mathcal I^c}=h_{a_0}\mu$.

\begin{algorithm2e}[!htb]
\DontPrintSemicolon
\caption{Entropy estimation with a free clock and a public seed}\label{alg:clock}
\KwIn{$k,\varepsilon,S,\gamma$ as in Theorem~\ref{tiny:samples}.}
\textbf{Long blocks.} Compute the residue $z$ for scales $a\ge a_0$
by Lemma~\ref{tiny:subset}.\;
\lIf{$a_0=1$}{\KwRet{$e(z)$}}
\textbf{Short blocks.} Enter $\mathsf{wait}(z)$.
Reserve $cD^3$ slots of $a_0$ samples per interval.\;
\For{interval $j=0,\ldots,P_{\mathrm{long}}-1$}{
  \eIf{the state is $\mathsf{wait}(j)$}{
    Discard $z$. The clock identifies $j=z$ throughout this interval.\;
    Compute $v_D$ from one fresh \hyperref[proof:clock-ii]{random prefix readout} $V$
    per slot (Lemma~\ref{tiny:scan}).\;
    In the last slot, round $e(j)+h_{a_0}v_D$ to the nearest multiple of
    $\varepsilon/8$ and clip to $[0,\log k]$.\;
    Enter $\mathsf{done}(\widehat H)$ with the resulting estimate $\widehat H$.\;
  }{
    Consume all samples in the interval without changing the state.\;
  }
}
\KwRet{$\widehat H$.}
\end{algorithm2e}

\paragraphhead{Accuracy in the selected interval.}
Suppose $a_0>1$. Condition on the samples and randomness used by the
long blocks. The interval $z$ is now fixed. Its slots use fresh
samples and randomness, so the readouts remain i.i.d.\ with mean $\mu$.
Lemma~\ref{tiny:scan} gives
\[
 |h_{a_0}v_D-F_{\mathcal I^c}|=h_{a_0}|v_D-\mu|\le L_k/D\le\varepsilon/64
\]
except with conditional probability below $1/100$.
Rounding to the nearest multiple of $\varepsilon/8$ costs at most $\varepsilon/16$,
and clipping cannot increase the error. With probability at least $1-5/64-1/100>2/3$,
\[
 |\widehat H-H(p)|\le\varepsilon/4+\varepsilon/64+\varepsilon/16
 =21\varepsilon/64 .
\]

\paragraphhead{States and samples.}
Only one interval is active on any run. All intervals reuse the same
testing states, but each contributes its full length to the sample count.
For $a_0>1$, we obtain
\[
 \begin{aligned}
 \max_{N_{\mathcal I}<t\le N}|\mathcal M_t|
 &\le\underbrace{P_{\mathrm{long}}}_{\text{waiting}}
   +\underbrace{O(D)}_{\text{active}}
   +\underbrace{2+8\log k/\varepsilon}_{\text{finished}}
 \le 2^S/8+Cm\le 2^S,\\
 N-N_{\mathcal I}
 &=P_{\mathrm{long}}\,cD^3 a_0
 \lesssim 2^S m^3 K/2^{5S}\le K/2^S
 \lesssim k/(\varepsilon L_s).
 \end{aligned}
\]
Here $L_s\le s\le2^S$. Since $C$ is absolute, $C2^{-A}\le7/8$
suffices for all $\gamma$.
\end{namedproof}

\subsubsection{Counting and averaging with a free clock}\label{app:clock-procedures}

The long blocks contribute a weighted sum of counts. The short blocks
yield independent estimates of a single mean. Both procedures use the
same rounding rule. The first keeps a residue and the second a bounded sum.

\paragraphhead{Stochastic rounding.}
For each long-block update and each short-block test increment, use a
fresh uniform coin $\zeta$. For $x\in\mathbb R$ and $v=x-\lfloor x\rfloor$,
\begin{equation}\label{tiny:rounding}
 \begin{aligned}
 \operatorname{rnd}(x)&=\lfloor x\rfloor+\ind_{\{\zeta<v\}},\qquad
 \E\operatorname{rnd}(x)=x,\\
 \Var(\operatorname{rnd}(x))&=v(1-v)\le\min\{|x|,1/4\}.
 \end{aligned}
\end{equation}
The transition in~\eqref{tiny:updates} uses the rounded value directly,
so even an unbounded readout needs no separate register. The final
output in the short-block case uses deterministic rounding.

\begin{lemma}[Estimating a set of scales]\resultanchor\label{tiny:subset}
For $r\in[k]$ and any set of scales $\mathcal I$, let
$F_{\mathcal I}$, $L$, and $\varepsilon_{\mathrm w}$ be as in the
\hyperref[proof:clock-i]{proof of Theorem~\ref*{tiny:samples}}.
Use the allocation of Appendix~\ref{app:integer-allocation} at working accuracy
$\varepsilon_{\mathrm w}$.
There is an estimate $\widehat F_{\mathcal I}$ under~\eqref{tiny:updates} with
\[
 \begin{aligned}
 \Pr_p\bigl(|\widehat F_{\mathcal I}-F_{\mathcal I}|>\varepsilon/8\bigr)
 &\le 5/64,\\
 N_{\mathcal I}=\sum_{a\in\mathcal I}2an_a
 &\le M_\star\lesssim
 \frac{L_k^2+k/r}{\varepsilon^2}+\frac{k}{\varepsilon(1+\log r)} .
 \end{aligned}
\]
It uses $3r$ flags and one residue taking $O((L/\varepsilon)^2)$ values.
The estimate is a deterministic function of the final residue alone.
\end{lemma}
\begin{namedproof}{Proof of Lemma~\ref{tiny:subset}.}
The clock specifies the block and prefix. The public seed supplies
the random sets used below.

\paragraphhead{Three flags for one prefix.}
Fix the prefix $X_{1:t}$, let $D_t\le U$, and put $x=D_t/U$.
Given $\Lambda=\lambda>0$, generate three independent sets, each
including every symbol independently with probability $1-e^{-\lambda/U}$.
One flag per set records whether the prefix hits it. Each set misses
all $D_t$ symbols with probability $e^{-\lambda x}$, so the event
$\mathcal H$ that all three flags are set has conditional probability
$(1-e^{-\lambda x})^3$.
The substitution $u=\lambda x$ gives an integral linear in $x$,
\[
 c_3=\int_0^\infty\frac{(1-e^{-u})^3}{u^2}\,du,\qquad
 \int_0^\infty\frac{(1-e^{-\lambda x})^3}{\lambda^2}\,d\lambda=c_3 x .
\]
The identity also holds for $x=0$. For any positive density $f$ of
$\Lambda$, the readout $V=\ind_{\mathcal H}/[c_3\Lambda^2 f(\Lambda)]$
therefore has mean $x$ on this fixed prefix.

To control the second moment uniformly in $x\le1$, put
$\rho(\lambda)=\min\{1,\lambda\}$. Then
\[
 \E[V^2\mid\Lambda=\lambda]
 \le\left(\frac{\rho(\lambda)^{3/2}}{c_3\lambda^2 f(\lambda)}\right)^2,
 \qquad
 \int_0^\infty\frac{\rho(\lambda)^{3/2}}{\lambda^2}\,d\lambda=2+1=3 .
\]
Choose $f(\lambda)=\rho(\lambda)^{3/2}/(3\lambda^2)$. Since
$c_3\ge(1-e^{-1})^3$, restoring the conditioning on the prefix gives
\begin{equation}\label{tiny:hit-moments}
 V=\frac{3\ind_{\mathcal H}}{c_3\rho(\Lambda)^{3/2}},\qquad
 \E[V\mid X_{1:t}]=\frac{D_t}{U},\qquad
 \E[V^2\mid X_{1:t},\Lambda]\le\frac9{c_3^2}<225 .
\end{equation}
For $x>0$, one flag gives a divergent normalizing integral at zero.
With two flags, Cauchy--Schwarz bounds the second moment below, up to
normalization, by $\bigl(\int_0^1 (1-e^{-\lambda x})\lambda^{-2}\,d\lambda\bigr)^2=\infty$.

\paragraphhead{Variance on a shared prefix.}
For each block, draw $r$ independent copies of $\Lambda$ and its three
sets in~\eqref{tiny:hit-moments} with $U=U_a$. Reuse them across all prefixes of the block. Set $\widehat D_t=(U_a/r)\sum_{u=1}^r V_u$.
Conditional on the prefix, the $r\ge b_a$ readouts $U_aV_u$ are independent
with mean $D_t$ and variance at most $225U_a^2$.
For update $j$ at prefix $t$ of a block at scale $a$, put
$x_j=w_t\widehat D_t/n_a$. Applying~\eqref{uni:allocation} with $v=225$
at working accuracy $\varepsilon_{\mathrm w}$ gives the claimed sample bound and
\[
 \E_p\sum_j x_j=F_{\mathcal I},\qquad
 \operatorname{sd}_p\!\left(\sum_j x_j\right)
 \le\frac{\sqrt{226}}{16}\varepsilon_{\mathrm w}<\varepsilon_{\mathrm w}.
\]

\paragraphhead{Accumulating the rounded updates.}
Use~\eqref{tiny:rounding} with mesh $\delta$ and keep only the residue
\[
 z_0=0,\qquad
 z_j=\bigl(z_{j-1}+\operatorname{rnd}(x_j/\delta)\bigr)\bmod P_{\mathrm{long}} .
\]
Write $Z_{\mathcal I}=\sum_j\operatorname{rnd}(x_j/\delta)$ for the
integer sum before reduction modulo $P_{\mathrm{long}}$.
Conditional on $(x_j)_j$, the rounding errors are independent and centered.
Since $d_t\le t$, the base sum on $(a,2a]$ is at most
$\sum_{t=a+1}^{2a}1/(t-1)\le1$. Over all scales it is at most
$1+H(p)\le L_k$ by Fact~\ref{fact:discovery}. Thus $\widehat D_t\ge0$
and~\eqref{uni:w} give
\begin{equation}\label{tiny:absolute-weights}
 \sum_j\E_p|x_j|
 =\sum_{a\in\mathcal I}\sum_{a<t\le2a}|w_t|d_t
 \le\min\{|\mathcal I|,L_k\}+\frac K B\sum_{\ell=1}^J|c_\ell|\le L .
\end{equation}
With $\delta=\varepsilon^2/(1024L)$, total variance gives
\[
 \begin{aligned}
 \E_p[\delta Z_{\mathcal I}]&=F_{\mathcal I},\\
 \Var_p(\delta Z_{\mathcal I})
 &\le\Var_p\!\left(\sum_jx_j\right)+\delta\sum_j\E_p|x_j|\\
 &\le\varepsilon_{\mathrm w}^2+\delta L\le5\varepsilon^2/4096 .
 \end{aligned}
\]

\paragraphhead{Decoding.}
Set $P_{\mathrm{long}}=2\lceil2L/\delta\rceil+1$.
Let $\widehat F_{\mathcal I}$ be $\delta$ times the representative of
the final residue in $(-P_{\mathrm{long}}/2,P_{\mathrm{long}}/2)$.
On the event $|\delta Z_{\mathcal I}-F_{\mathcal I}|\le\varepsilon/8$,
\eqref{tiny:absolute-weights} gives
\[
 |\delta Z_{\mathcal I}|\le L+\varepsilon/8<2L<P_{\mathrm{long}}\delta/2 .
\]
Thus the representative equals $Z_{\mathcal I}$, regardless of any
earlier reductions modulo $P_{\mathrm{long}}$. Chebyshev's inequality
and $L/\delta=1024(L/\varepsilon)^2$ give
\[
 \begin{aligned}
 \Pr_p\bigl(|\widehat F_{\mathcal I}-F_{\mathcal I}|>\varepsilon/8\bigr)
 &\le\frac{5\varepsilon^2/4096}{(\varepsilon/8)^2}=\frac5{64},\\
 \underbrace{3r}_{\text{flags}}+
 \underbrace{\lceil\log_2 P_{\mathrm{long}}\rceil}_{\text{residue}}
 &=3r+2\log_2(L/\varepsilon)+O(1)\quad\text{bits}.
 \end{aligned}
\]
\end{namedproof}

\begin{lemma}[Mean estimation with a free clock]\resultanchor\label{tiny:scan}
Let $D\ge2$ be an integer. Suppose the slots yield i.i.d.\ copies of
a real random variable $V$ with $\mu=\E V\in[0,1]$ and $\Var V\le226$.
With a free clock, $O(D)$ states and $2^{20}D^3$ slots suffice to obtain
$v_D$ with $\Pr(|v_D-\mu|>1/D)<1/100$.
\end{lemma}
\begin{namedproof}{Proof of Lemma~\ref{tiny:scan}.}
\phantomsection\label{proof:scan}Partition $[0,1]$ into $D$ intervals of length $1/D$.
Test their midpoints $\theta_j=(j-1/2)/D$ in increasing order with
$n=cD^2$ slots per batch, $c=2^{20}$. To test $\theta_j$, subtract it
before rounding each readout. The resulting integer sum has small drift
when $\theta_j$ is close to $\mu$. Set
\[
 Y_{j,\ell}=\operatorname{rnd}(V_{j,\ell}-\theta_j),\qquad
 Z_{j,u}=\sum_{\ell=1}^u Y_{j,\ell}.
\]
Within batch $j$ the increments are independent. By~\eqref{tiny:rounding}
and total variance,
\[
 \E Y_{j,\ell}=\mu-\theta_j,\qquad
 \Var Y_{j,\ell}\le\Var V+1/4\le227.
\]
Accept if $|Z_{j,u}|\le cD$ for every $u\le n$. Return the right endpoint
$v_D=j/D$ of the first accepted interval, or $1$ if none is accepted.

\paragraphhead{States and slots.}
The clock specifies the batch and slot. Store only $Z_{j,u}\in[-cD,cD]$
until rejection, then wait for the next batch. After acceptance, hold
the output until the fixed horizon. This uses $2cD+1$ active states,
one rejection state and $D$ output states, with $Dn=cD^3$ slots including
waits. For the \hyperref[proof:clock-ii]{random prefix procedure}, the three
flags multiply the number of active states by at most eight.

\paragraphhead{Error probability.}
Assign readouts and rounding coins to all batches in advance, including
those never reached. Put $j_*=\max\{1,\lceil D\mu\rceil\}$. Both $j_*/D$
and $(j_*-1)/D$ are within $1/D$ of $\mu$. Thus failure requires
rejection at $j_*$ or acceptance at some $j\le j_*-2$.
Since $\max_{u\le n}|\E Z_{j_*,u}|\le n/(2D)=cD/2$,
Kolmogorov's maximal inequality gives
\[
 \Pr(j_*\text{ fails its test})
 \le\Pr\!\left(\max_{u\le n}|Z_{j_*,u}-\E Z_{j_*,u}|>cD/2\right)
 \le\frac{227n}{(cD/2)^2}=\frac{908}{c}.
\]
For $j=j_*-1-i\ge1$ with $i\ge1$, we have
$\mu-\theta_j\ge(i+1/2)/D$. Acceptance implies
\[
 |Z_{j,n}-\E Z_{j,n}|\ge n(\mu-\theta_j)-cD
 \ge(i-1/2)cD\ge icD/2 .
\]
By Chebyshev's inequality, this has probability at most $908/(ci^2)$.
A union bound gives
\[
 \Pr(|v_D-\mu|>1/D)
 \le\frac{908}{c}\left(1+\sum_{i\ge1}\frac1{i^2}\right)
 <\frac1{100}.
\]
\end{namedproof}

\subsubsection{Finite sample complexity}\label{app:clock-feasibility}

The output must distinguish entropies throughout $[0,\log k]$. With a
fixed update rule, the state must also distinguish the uniform law from
laws on much smaller supports.

\begin{corollary}[Minimum memory for finite sample complexity]\resultanchor\label{tiny:minimum}
For $k\ge2$ and $0<\varepsilon\le\varepsilon_0$,
\[
 \begin{aligned}
 \min\{S:N^*(k,\varepsilon,S)<\infty\}
    &=\Theta(\log(k/\varepsilon)),\\
 \min\{S:\widetilde N^*(k,\varepsilon,S)<\infty\}
    &=\log_2(L_k/\varepsilon)+O(1).
 \end{aligned}
\]
The second bound also holds for deterministic algorithms with a free
clock and no public seed.
\end{corollary}
\begin{namedproof}{Proof of Corollary~\ref{tiny:minimum}.}
\paragraphhead{\hypertarget{output-packing}{}Encoding the output.}
We adapt the covering argument of \citet[Theorem~2]{BOS2025} to randomized
decoders. Let $\mathcal O_{R,\Xi}$ contain the outputs over all final states
for the given seed and tape, including the decoder's coins. Thus
$|\mathcal O_{R,\Xi}|\le2^S$. In~\eqref{model:updates}, take $R$ constant.
As $t$ ranges from $0$ to $(k-1)/k$, $H(p_{k-1,t})$ in
Definition~\ref{def:uniform-tail} takes every value $h\in[0,\log k]$ by continuity.
For that input, success requires an output within $\varepsilon$ of $h$.
Thus~\eqref{lower:guarantee} gives
$\Pr_{R,\Xi}(\operatorname{dist}(h,\mathcal O_{R,\Xi})\le\varepsilon)\ge2/3$.
Integrating over $h$ and using the common tape law gives
\[
 \frac23\log k
 \le \E_{R,\Xi}\left|\,[0,\log k]\cap
      \bigcup_{y\in\mathcal O_{R,\Xi}}[y-\varepsilon,y+\varepsilon]\,\right|
 \le 2\varepsilon\,2^S ,
\]
where the middle term is the expected length covered.
Hence $S\ge\log_2((\log k)/(3\varepsilon))=\log_2(L_k/\varepsilon)-O(1)$.

\paragraphhead{A fixed update rule.}
Fix any horizon $N$ and an algorithm with $d\le2^S$ states.
Following the transition matrix argument of \citet[Lemma~6]{BOS2022},
let $P_i$ be its stochastic matrix on input $i$, averaging over the fresh
private randomness. With initial law $\nu$, the final state has law
$\nu(\sum_i p_iP_i)^N$. The matrices lie in an affine space of dimension
at most $d(d-1)$. By Carath\'eodory's theorem there is a $q\in\Delta_k$ with
\[
 \sum_i q_iP_i=\frac1k\sum_i P_i,\qquad
 |\operatorname{supp}(q)|\le d(d-1)+1\le d^2 .
\]
Thus $q$ and the uniform law have identical output laws. By~\eqref{lower:guarantee},
$\log k-2\log d\le\log k-H(q)\le2\varepsilon$.
Combining $S\ge\tfrac12\log_2 k-\varepsilon/\log 2$ with the output bound
gives $S\gtrsim\log(k/\varepsilon)$. Theorem~\ref{discrete:main} with $r=1$
gives the upper bound.

\paragraphhead{A free clock alone.}
Let $\widehat p_n$ be the empirical law of $n$ samples. Since $H$ is
uniformly continuous on $\Delta_k$ and
$\sup_p\E_p\|\widehat p_n-p\|_1\le\sqrt{k/n}$, we can choose $n$ so that
\[
 \sup_{p\in\Delta_k}\Pr_p\bigl(|H(\widehat p_n)-H(p)|>\varepsilon/2\bigr)
 \le 1/100 .
\]

Enumerate all words $w\in[k]^n$ twice in a fixed order. For each word,
test a fresh block of $n$ samples for equality with $w$. The clock specifies
the word and position, so one bit records agreement so far. At the first
match, enter an absorbing state encoding the empirical entropy of $w$
rounded to the nearest multiple of $\varepsilon$. Read all $2nk^n$ samples
and return the encoded value, or zero if there was no match.

Let $r_w=p^{\otimes n}(w)$ and let $\mathcal B_p$ contain the words whose
empirical entropy differs from $H(p)$ by more than $\varepsilon/2$.
Failure requires either no match or a match in $\mathcal B_p$. Independence
of the blocks and a union bound give
\[
 \Pr_p(\text{failure})
 \le\prod_w(1-r_w)^2+2\sum_{w\in\mathcal B_p}r_w
 \le e^{-2}+2/100<1/3 .
\]
The two comparison states and at most $1+\lceil(\log k)/\varepsilon\rceil$
output states fit in $\log_2(L_k/\varepsilon)+O(1)$ bits.

\paragraphhead{A polynomial sample bound with a public seed.}
Apply the \hyperref[proof:clock-ii]{random prefix estimate} with
$B=\lceil2k/\varepsilon\rceil$ samples per slot. Since $u_t=\min\{t,k\}$,
$h_B=\sum_{j=1}^{k-1}1/j+1-k/B\le L_k+1$. For $D=\lceil2h_B/\varepsilon\rceil$,
Lemma~\ref{tiny:scan} and~\eqref{uni:curve} give, with probability at least $99/100$,
\[
 |-1+h_B v_D-H(p)|\le h_B|v_D-\mu|+\mathcal R(p,B)
 \le h_B/D+k/B\le\varepsilon .
\]
Including all waits and the three flags, this uses $2^{20}BD^3$ samples
and $O(D)$ states.
\end{namedproof}

\subsubsection{Sublinear sampling and the dominant term}\label{tiny:ranges}

With both resources and near-minimum memory, increasing the precision first raises
the sample complexity to order $k$. The term $k/(s\varepsilon^2)$ dominates only at higher precision. To locate both thresholds, assume~\eqref{tiny:clock-range}
and write $b=1/\varepsilon\le L_k$. Dividing the rate in Theorem~\ref{tiny:samples}
by $k$ gives
\begin{equation}\label{tiny:two-costs}
 \frac{\widetilde N^*}{k}\asymp_\gamma
 \frac b{L_s}\left(1+\frac{bL_s}{s}\right),
 \qquad
 \frac{b^2L_k^2/k}{b/L_s}
 =\frac{bL_k^2L_s}{k}\le\frac{L_k^4}{k}=o(1).
\end{equation}

\paragraphhead{\hypertarget{sublinear-sample-criterion}{}Sublinear sampling.}
\phantomsection\label{proof:sublinear}Consider any sequence with $k\to\infty$,
$0<\varepsilon\le\varepsilon_0$ and $S\ge\lceil\ell\rceil+A$.
The rare-symbol bound in Appendix~\ref{app:lower-bounds} gives $\widetilde N^*/k\gtrsim b/L_s$.
Conversely, if $b/L_s\to0$, then eventually $b\le L_s\le L_k$.
Since $S\to\infty$ and $\log_2 b\le\log_2 s=o(S)$,
condition~\eqref{tiny:clock-range} holds with $\gamma=1/3$.
Hence~\eqref{tiny:two-costs} gives
$\widetilde N^*/k\asymp b/L_s$ since $bL_s/s\le L_s^2/s=o(1)$.
Thus $\widetilde N^*=o(k)$ if and only if $\varepsilon L_s\to\infty$.
At $S=\lceil\ell\rceil+A$, either $\varepsilon L_s\to\infty$ or
$\varepsilon\log\log\log k\to\infty$ implies $b\le L_k$ eventually.
Then $s\asymp\log L_k$ and $L_s=\log\log\log k+O(1)$, so the two
conditions are equivalent.

\begin{table}[!ht]
\centering
\small
\setlength{\tabcolsep}{5pt}
\setlength{\aboverulesep}{.55ex}
\setlength{\belowrulesep}{.65ex}
\begin{tabular*}{.95\linewidth}{@{\extracolsep{\fill}\hspace{1em}}ccc@{\hspace{1em}}}
\toprule
Error $\varepsilon$ & Dominant term in Theorem~\ref{tiny:samples}
 & Optimal sample complexity $\widetilde N^*$\\
\midrule
\addlinespace[.45ex]
Fixed in $(0,\varepsilon_0]$ & $\dfrac{k}{\varepsilon L_s}$
 & $\Theta_\varepsilon\!\left(\dfrac{k}{\log\log\log k}\right)$\\
\addlinespace[1.6ex]
$L_k^{-1/2}$ & $\dfrac{k}{s\varepsilon^2}$
 & $\Theta\!\left(\dfrac{kL_k}{\log L_k}\right)$\\
\addlinespace[.45ex]
\bottomrule
\end{tabular*}
\caption{Sample complexity with a free clock, a public seed and $S=\lceil\ell\rceil+A$ bits as $k\to\infty$.}
\label{tab:minimum-memory}
\end{table}

\paragraphhead{Two accuracy thresholds.}
Fix $0<\eta<1$. If $b\le L_k^{1-\eta}$ and $S\ge\lceil\ell\rceil+A$, then
\[
 b^{2-\eta}\le(bL_k)^{1-\eta}\le2^{(1-\eta)S}.
\]
Thus Theorem~\ref{tiny:samples} and~\eqref{tiny:two-costs} apply for large $k$ with
$\gamma=\eta/(2-\eta)$. Only the threshold on $k$ and the comparison
constants depend on $\eta$.

At $S=\lceil\ell\rceil+A$, we have $\widetilde N^*\asymp k$ when
$b\asymp L_s$, while the two terms balance at $b\asymp s/L_s$.
Since $L_s^2=o(s)$, the rare-symbol term still dominates when
$L_s=o(b)$ and $b=o(s/L_s)$, even though $\widetilde N^*/k\to\infty$.
These two conditions imply the required bound on $b$. Indeed,
$b\le s=O(\log b+\log L_k)$ eventually, whence $b=O(\log L_k)$
and $b\le L_k^{1/2}$ for large $k$.

Table~\ref{tab:minimum-memory} illustrates both regimes for $\eta=1/2$.

\end{document}